\pdfoutput=1
\documentclass[a4paper,fleqn]{cas-sc}

\usepackage[numbers,sort&compress]{natbib}
\usepackage{placeins}
\usepackage{xurl}
\hypersetup{
  pdftitle={When Do Gradient Subspaces Help? Step Scale, Geometry, and Transfer in Visual Adaptation},
  pdfauthor={Seongmin Hwang}
}
\ExplSyntaxOn
\keys_set:nn { stm / mktitle } { nologo }
\cs_set:Npn \__first_footerline:
{
  \group_begin:
  \small
  \sffamily
  \ifnum\theblind>0\relax
  \else
    \__short_authors: :~
  \fi
  { \rmfamily \itshape Preprint }
  \group_end:
}
\ExplSyntaxOff

\newcommand{\methodmean}{Mean-Gradient}
\newcommand{\methodsecond}{Second-Moment}
\newcommand{\methodcentered}{Centered}
\newcommand{\methodrandom}{Random}
\newcommand{\methodweight}{Weight-SVD}
\newcommand{\methodmaxmin}{MaxMin-Robust}

\newcommand{\pp}{\ifmmode\,\mathrm{pp}\else\,pp\fi}

\begin{document}
\let\WriteBookmarks\relax
\def\floatpagepagefraction{1}
\def\textpagefraction{.001}

\shorttitle{When Do Gradient Subspaces Help? Step Scale, Geometry, and Transfer in Visual Adaptation}
\shortauthors{S. Hwang}

\title[mode = title]{When Do Gradient Subspaces Help? Step Scale, Geometry, and Transfer in Visual Adaptation}

\author[1]{Seongmin Hwang}
\cormark[1]
\ead{sm.hwang@gm.gist.ac.kr}

\affiliation[1]{organization={Artificial Intelligence Graduate School, Gwangju Institute of Science and Technology (GIST)},
                city={Gwangju},
                postcode={61005},
                country={Republic of Korea}}

\cortext[cor1]{Corresponding author.}

\begin{abstract}
Selecting low-rank adaptation subspaces from task gradients changes both the directions and magnitudes of weight updates. Under SGD, subspaces that capture more gradient energy can produce larger updates at the same learning rate, making it difficult to attribute gains over random subspaces to the choice of directions alone. We examine this problem in visual domain generalization using fixed-output adapters with frozen orthonormal bases on DINOv3 and \mbox{C-RADIOv3-B}. On DINOv3 PACS, extending the learning-rate search using source validation reduces the advantage of mean-gradient subspaces over random ones from $1.91$ percentage points (pp) at a shared learning rate to $0.77\pp$. On OfficeHome, a $0.67\pp$ gain remains, driven largely by the Art domain, where the advantage persists under AdamW and shared classifier initialization. Neither dataset exhibits a consistent benefit on \mbox{C-RADIOv3-B}. Paired in-distribution and out-of-distribution evaluations on DINOv3 further show that the gap between out-of-distribution and in-distribution gains is sensitive to the learning rate of random adapters and can shrink even when target accuracy deteriorates. Geometric analysis shows that source-gradient subspaces capture far more of the updates learned by Standard LoRA than random subspaces, yet higher retention does not guarantee larger transfer gains. For fused query, key, and value projections, sharing update coordinates introduces a reconstruction penalty that whole-matrix retention conceals, including poor reconstruction of value updates. Evaluating gradient-informed adaptation therefore requires tuning optimization jointly with subspace selection and separating weight-space alignment from downstream transfer performance.
\end{abstract}


\maketitle

\section{Introduction}
\label{sec:intro}

Low-rank adaptation (LoRA) reduces the cost of fine-tuning pretrained models by restricting weight updates to a low-rank parameterization \citep{hu2022lora}. Task gradients offer a natural way to select or initialize low-rank factors \citep{wang2024loraga}, but the choice of subspace also affects the scale of optimization. Under plain SGD, a fixed orthonormal basis that captures more of a given weight gradient produces a larger update at the same learning rate and adapter scaling. Consequently, an improvement over a random subspace at a shared learning rate does not necessarily indicate that the selected directions are better suited to the downstream task.

This distinction is particularly relevant under domain shift, where more effective adaptation to source domains need not improve performance on unseen domains. If gradient-informed subspaces benefit from larger projected gradients, part of their apparent advantage may stem from the learning rate used for comparison rather than from better transfer. We therefore ask when gradient-informed subspaces improve transfer, how sensitive these gains are to learning-rate selection and other optimization choices, and whether they are larger under domain shift than within the source domains. We also examine whether geometric alignment with weight updates learned on source domains provides reliable evidence about downstream transfer.

To study these questions, we use fixed-output low-rank adapters of the form $W=W_0+(\alpha/r)UA$, where $U$ is a frozen orthonormal basis and $A$ contains the trainable coordinates. This parameterization varies the output subspace while holding the adapted layers, rank, and trainable adapter parameter count fixed across basis choices. We compare gradient-informed and random bases on DINOv3 and \mbox{C-RADIOv3-B}, with Standard LoRA and PiCa as additional reference methods. Comparing shared learning rates against method-specific rates selected via source validation reveals how sensitive the observed gains are to the optimization setting. Paired evaluations on source in-distribution (IID) and held-out out-of-distribution (OOD) test sets separate general adaptation gains from transfer gains, while projections of learned Standard LoRA updates provide a reference for studying weight-space geometry.

Three main findings emerge from our experiments:
\begin{itemize}
    \item \textbf{Learning-rate selection strongly affects the measured benefit of gradient-informed subspaces.} Extending the learning-rate search narrows the advantage over random subspaces on DINOv3 and leaves no consistent benefit on \mbox{C-RADIOv3-B}. Positive differences remain on DINOv3 PACS and OfficeHome; on OfficeHome Art, the advantage persists in follow-up experiments with AdamW and with a shared source-trained classifier initialization, despite differences in measured update magnitudes (Sections~\ref{sec:calibration} and~\ref{sec:directional}).

    \item \textbf{Transfer gains are not consistently larger under domain shift.} Paired IID and OOD evaluations on DINOv3 reveal wide variation across target domains. In selected settings, increasing the learning rate of random adapters markedly reduces the discrepancy between IID and OOD gains, yet this reduction can accompany either improved or degraded target accuracy (Section~\ref{sec:domain_shift}).

    \item \textbf{Weight-space alignment does not guarantee larger transfer gains.} Source-gradient subspaces retain far more of the updates learned by Standard LoRA than random or pretrained-weight subspaces, but higher retention need not translate into better transfer. For fused query, key, and value projections, component-level decomposition separates the alignment available within each component from the reconstruction cost of sharing update coordinates, exposing poor reconstruction of individual components such as value updates (Section~\ref{sec:geometry}).
\end{itemize}

Together, these results identify when gradient-informed subspaces help and clarify the limits of shared-learning-rate comparisons and weight-space alignment as evidence for downstream transfer.
\section{Related Work}
\label{sec:related}

\paragraph{Fixed-factor low-rank adapters}
LoRA fine-tunes pretrained models by optimizing two low-rank factors \citep{hu2022lora}. Several extensions further reduce trainable parameters by fixing one or both factors: LoRA-FA freezes the input factor \citep{zhang2026lorafa}, whereas SBoRA restricts weight updates to subspaces spanned by standard basis vectors \citep{po2024sbora}. Other approaches construct adaptation subspaces from the singular vectors of pretrained weights. PiCa shares trainable coefficients over these vectors \citep{hwang2026pica}, LoRA-XS learns a small matrix between two frozen factors \citep{balazy2024loraxs}, and SVFT learns sparse combinations of singular vectors \citep{lingam2024svft}. Beyond parameter efficiency, fixed-factor adapters provide a controlled setting for studying subspace selection: within a fixed parameterization, the admissible weight updates can be varied without changing the number of trainable coordinates.

\paragraph{Gradient-informed low-rank adaptation}
Task gradients offer an alternative to weight-based and randomly selected subspaces. LoRA-GA, LoRA-SB, LoRA-One, and GiVA use gradient information to initialize or construct low-rank adapters \citep{wang2024loraga,ponkshe2024lorasb,zhang2025loraone,gangwar2026giva}, while related work examines the asymmetric roles of the two low-rank factors \citep{zhu2024asymmetry}. Gradient-derived subspaces also appear in low-rank optimization methods such as GaLore and LoQT, which update their projections during training \citep{zhao2024galore,loeschcke2024loqt}, and SOAP uses gradient statistics for adaptive preconditioning \citep{vyas2025soap}. \citet{torroba2025duality} establish a connection between fixed-factor adapters and projected optimization. Rather than proposing another gradient-based construction method, we use fixed subspaces to examine how projected-gradient magnitudes affect comparisons across learning rates and whether alignment with source-trained updates translates into better transfer.

\paragraph{Domain generalization and classifier initialization}
Domain generalization studies transfer to domains excluded from training. DomainBed establishes a common evaluation framework with source-only model selection \citep{gulrajani2021domainbed}, while PEGO and Fishr address generalization through regularization \citep{hu2024pego,rame2022fishr}. The adaptation procedure itself can also influence transfer: \citet{kumar2022finetuning} show that fine-tuning with a randomly initialized classifier can distort pretrained representations, and that linear probing followed by fine-tuning (LP-FT) can mitigate this effect. These observations motivate our paired evaluation of source-domain and held-out-domain performance, as well as our comparison of gradient-informed and random subspaces under a shared source-trained classifier initialization.

\section{Experimental Setup}
\label{sec:framework}

\subsection{Fixed-output low-rank adapters}
\label{sec:problem}

Let $\mathcal{D}_1,\ldots,\mathcal{D}_K$ denote labeled source domains and $\mathcal{D}_t$ a held-out target domain. Basis construction, adapter training, and model selection use only source data. The pretrained backbone weights remain frozen, and adaptation is restricted to additive low-rank updates and a trainable classifier. For a pretrained linear layer $W_0\in\mathbb{R}^{d_{\mathrm{out}}\times d_{\mathrm{in}}}$, we parameterize the adapted weight matrix as
\begin{equation}
    W = W_0 + sUA,\qquad
    U\in\mathbb{R}^{d_{\mathrm{out}}\times r},\quad
    U^\top U=I_r,\quad
    A\in\mathbb{R}^{r\times d_{\mathrm{in}}},\quad
    s=\alpha/r,
    \label{eq:fixed_update}
\end{equation}
where $U$ is a frozen orthonormal basis and $A$ is a trainable matrix initialized to zero. We optimize $A$ and the classifier $H$ by minimizing the source cross-entropy loss $\mathcal{L}_{\mathrm{source}}(W_0+sUA,H)$. For each run, we select the checkpoint with the highest domain-macro accuracy on the source validation sets and evaluate it on $\mathcal{D}_t$. Changing $U$ varies the output subspace while holding the adapted layers, rank, and trainable adapter parameter count fixed across basis choices.

\subsection{Subspace selection}

\paragraph{Random subspaces}
For \methodrandom{}, we obtain an orthonormal basis by applying thin QR decomposition to a Gaussian random matrix. Random provides a baseline with the same parameterization and trainable parameter count as the gradient-informed adapters.

\paragraph{Gradient-informed subspaces}
We first train a linear-probe classifier on the frozen backbone for three epochs and then freeze it during gradient collection. Without updating the pretrained weights, we collect gradients $G_b=\nabla_{W_0}\ell_b$ over $M=50$ domain-balanced source minibatches and compute
\begin{equation}
\begin{aligned}
    \bar{G} &= \frac{1}{M}\sum_{b=1}^{M}G_b,
    & C_M &= \bar{G}\bar{G}^{\top}, \\
    C_S &= \frac{1}{M}\sum_{b=1}^{M}G_bG_b^{\top},
    & C_C &= C_S-C_M,
\end{aligned}
\label{eq:moments}
\end{equation}
where $C_M$ is the output-side Gram matrix of the mean gradient, $C_S$ is the uncentered output-side second moment, and $C_C$ is its centered counterpart.

The three gradient-informed methods, \methodmean{} (Mean), \methodsecond{} (Second), and \methodcentered{}, construct $U=\operatorname{TopEig}_r(C)$ from the leading $r$ eigenvectors of $C_M$, $C_S$, and $C_C$, respectively. Mean captures dominant output-side directions in the average gradient, Centered captures variation among minibatch gradients around their mean, and Second incorporates both through $C_S=C_M+C_C$. Mean and Second are evaluated in the main comparisons, while \methodcentered{} is examined in the supplementary estimator decomposition (Appendix~\ref{app:robust}).

After basis construction, we discard the probe classifier and initialize a new classifier using matched random initialization across methods. Section~\ref{sec:directional} separately examines the effect of retaining the shared source-trained linear-probe classifier (LP-FT).

\paragraph{Effect of subspace selection on SGD}
Under Equation~\ref{eq:fixed_update}, the gradient with respect to the trainable coordinates is $\nabla_A\ell=sU^\top\nabla_W\ell$. A plain SGD step with learning rate $\eta$ therefore induces the weight update
\begin{equation}
    \Delta W_{\mathrm{step}}
    = -\eta s^2 U U^\top \nabla_W \ell,
    \label{eq:proj_sgd}
\end{equation}
with Frobenius norm $\|\Delta W_{\mathrm{step}}\|_F =\eta s^2\|U^\top\nabla_W\ell\|_F$, since $U^\top U=I_r$. Thus, for a given weight gradient and fixed $\eta$ and $s$, a subspace that captures more gradient energy produces a larger weight-update step. Changing the basis can therefore affect both the direction and magnitude of the update, even at a shared nominal learning rate.

Equation~\ref{eq:proj_sgd} describes a plain SGD step. With momentum SGD, the update also depends on previously accumulated projected gradients, while adaptive optimizers such as AdamW rescale individual coordinates. The relationship between basis selection and update magnitude should therefore be examined directly during training instead of being inferred solely from basis-construction gradients.

\paragraph{Additional baselines}
Standard LoRA uses a trainable factorization $BA$, with Kaiming initialization for $A$ and zero initialization for $B$. PiCa parameterizes layer $l$ as $\Delta W_l=(\alpha/r)B_{g(l)}V_{W,l,r}^\top$, where the columns of $V_{W,l,r}$ are the leading right-singular vectors of $W_{0,l}$ and $B_{g(l)}$ is shared by projection role. This sharing matches the trainable adapter parameter count of fixed-output adapters in our experimental configuration.

Further comparisons with \methodweight{}, SBoRA-FB, trainable gradient initialization, and LoRA-SB are reported in Appendix~\ref{app:historical}, and the domain-aware criterion \methodmaxmin{} is examined in Appendix~\ref{app:robust}.

\subsection{Experimental design}
\label{sec:design}

Our main comparison evaluates Standard LoRA, PiCa, Random, Mean, and Second on PACS and OfficeHome using three candidate learning rates. We then extend the learning-rate search for Mean and Random on the same data splits to test whether their performance differences persist over a wider search range.

To compare adaptation gains within and outside the source domains, we conduct a separate paired IID/OOD evaluation on DINOv3, testing each selected checkpoint on both source IID test splits and the held-out target domain. Follow-up experiments examine update magnitudes, optimizer choice, classifier initialization, and learning-rate selection criteria, alongside an analysis of how fixed subspaces align with learned Standard LoRA updates. Table~\ref{tab:studymap} summarizes the experimental settings; results obtained under different data splits or learning-rate search budgets are reported separately. Appendices A--F, Tables S1--S43, and Figures S1--S5 are provided in the Appendix.

\begin{table}[pos=!htbp]
    \centering
    \small
    \caption{Overview of the experimental settings.
    Training comparisons use seeds 0--2, with
    seed-specific profiling indicated where applicable.}
    \label{tab:studymap}
    \setlength{\tabcolsep}{3pt}
    \renewcommand{\arraystretch}{1.02}
    \begin{tabular}{p{.24\linewidth}p{.54\linewidth}p{.16\linewidth}}
        \toprule
        Experiment & Setting & Details \tabularnewline
        \midrule
        \raggedright Five-method comparison &
        \raggedright Two backbones; PACS and OfficeHome (80/20 splits);
        five methods; $\eta\in\{0.003,0.01,0.03\}$ &
        \raggedright App.~\ref{app:study2a},
        \ref{app:estimator} \tabularnewline
        \addlinespace[2pt]
        \raggedright Extended learning-rate search &
        \raggedright Mean vs.\ Random on the same 80/20 splits;
        five-rate grid with two conditional endpoints &
        \raggedright App.~\ref{app:study2b} \tabularnewline
        \addlinespace[2pt]
        \raggedright Paired IID/OOD evaluation &
        \raggedright DINOv3; four datasets (70/15/15 splits);
        Mean vs.\ Random at $\eta=0.01$, each checkpoint
        evaluated on IID and OOD splits &
        \raggedright App.~\ref{app:p1a} \tabularnewline
        \addlinespace[2pt]
        \raggedright Follow-up experiments and analyses &
        \raggedright Higher learning rates, update norms,
        GPU memory, AdamW, LP-FT, IID/OOD sensitivity,
        NLL, and QKV geometry &
        \raggedright App.~\ref{app:p1b}--\ref{app:estimator}
        \tabularnewline
        \addlinespace[2pt]
        \raggedright Supplementary ablations &
        \raggedright Fixed $\eta=0.01$ (separate splits); Weight-SVD,
        SBoRA, LoRA-SB, MaxMin, and rank sensitivity
        ($r\in\{4,8,16\}$) &
        \raggedright App.~\ref{app:historical} \tabularnewline
        \bottomrule
    \end{tabular}
\end{table}

\paragraph{Backbones and adapter configuration}
We use DINOv3 ViT-S/16 \citep{simeoni2025dinov3} and \mbox{C-RADIOv3-B} \citep{nvidia2026cradiov3b}, retaining their respective preprocessing pipelines and feature representations. Adapters are applied to the fused query, key, and value projection (\texttt{attn.qkv}) and the output projection (\texttt{attn.proj}) in blocks 10 and 11. Unless otherwise specified, we use $r=\alpha=8$ ($s=1$) and zero adapter dropout (Table~\ref{tab:backbone_config}). Because the two backbones differ in pretraining, width, input resolution, and feature dimension, their comparison measures how adaptation outcomes depend on the backbone without isolating individual architectural or pretraining choices.

\begin{table}[pos=!htbp]
    \centering
    \small
    \caption{Backbone and adapter configurations.}
    \label{tab:backbone_config}
    \setlength{\tabcolsep}{6pt}
    \begin{tabular}{lcc}
        \toprule
        Configuration & DINOv3 ViT-S/16 & C-RADIOv3-B \\
        \midrule
        Hidden dimension      & 384             & 768 \\
        Classifier input dim. & 384             & 2304 \\
        Input crop/transform  & 224 px          & 256 px \\
        Adapted blocks        & 10--11          & 10--11 \\
        QKV weight shape      & $1152\times384$ & $2304\times768$ \\
        Output weight shape   & $384\times384$  & $768\times768$ \\
        Adapter rank ($r$)    & 8               & 8 \\
        Scaling ($\alpha$)    & 8               & 8 \\
        Adapter dropout       & 0               & 0 \\
        \bottomrule
    \end{tabular}
\end{table}

\paragraph{Datasets and data splits}
The main experiments use PACS (7 classes) \citep{li2017pacs} and OfficeHome (65 classes) \citep{venkateswara2017deep} on both backbones, with a shared 80/20 training and validation split within each source domain. The paired IID/OOD evaluation additionally includes TerraIncognita (10 classes) \citep{beery2018terra} and VLCS (5 classes) \citep{torralba2011bias}, partitioning each source domain into 70/15/15 training, validation, and IID test sets so that the same selected checkpoint is evaluated on the three source IID test sets and the held-out target domain (Appendix~\ref{app:provenance_limits}).

\paragraph{Training}
Unless otherwise specified, we use SGD with momentum $0.9$, zero weight decay, a cosine learning-rate schedule, and a maximum of 50 epochs with an early-stopping patience of 10. The classifier learning rate is fixed at $0.01$. Each minibatch contains 48 images, with 16 images drawn from each of the three source domains using cycling permutations (Appendix~\ref{app:protocol}). Random streams are matched across methods and learning rates. Checkpoints are selected by source-validation domain-macro accuracy, with ties resolved in favor of the earliest epoch.

\paragraph{Learning-rate selection}
The initial five-method comparison evaluates adapter learning rates $\eta\in\{0.003,0.01,0.03\}$. For Mean and Random, we extend the grid to $\eta\in\{0.001,0.003,0.01,0.03,0.1\}$, reusing the runs from the initial comparison, and evaluate the additional endpoints $0.0003$ and $0.3$ whenever the source-validation accuracy at the corresponding boundary is within $0.1\pp$ of the best value on the five-rate grid (Appendix~\ref{app:study2b}).

For each backbone, dataset, target domain, and method, we select the learning rate that maximizes mean source-validation accuracy across the three seeds. Rates with a diverged seed are excluded, and exact ties are resolved in the order $0.01,0.003,0.03,0.001,0.1,0.0003,0.3$. Section~\ref{sec:calibration} reports additional higher-rate evaluations for DINOv3 PACS. Target-domain accuracy is never used to select learning rates or checkpoints.

\subsection{Evaluation metrics}
\label{sec:framework_stats}

\paragraph{Classification accuracy}
We report sample-weighted top-1 accuracy (\%) for individual target domains and average the four targets equally to obtain dataset-level macro accuracy. Accuracy differences are expressed in percentage points (pp) and paired by backbone, dataset, target domain, and seed.

\paragraph{IID and OOD performance}
To compare the gains of Mean over Random within and outside the source domains, we measure their accuracy differences on the IID and OOD test splits:
\begin{equation}
\begin{aligned}
    \Delta_{\mathrm{IID}}
    &= \operatorname{Acc}^{\mathrm{Mean}}_{\mathrm{IID}}
- \operatorname{Acc}^{\mathrm{Random}}_{\mathrm{IID}}, \\
    \Delta_{\mathrm{OOD}}
    &= \operatorname{Acc}^{\mathrm{Mean}}_{\mathrm{OOD}}
- \operatorname{Acc}^{\mathrm{Random}}_{\mathrm{OOD}}, \\
    \Gamma
    &= \Delta_{\mathrm{OOD}}-\Delta_{\mathrm{IID}}.
\end{aligned}
\label{eq:gamma}
\end{equation}
Positive $\Gamma$ indicates that the Mean--Random accuracy difference is larger on the held-out target than on the source IID splits; negative $\Gamma$ indicates the reverse. We treat $\Gamma$ as a descriptive contrast between IID and OOD gains rather than an isolated measure of domain-shift benefit.

\paragraph{Weight-update alignment}
In Section~\ref{sec:geometry}, we use learned Standard LoRA updates as a geometric reference for evaluating fixed output subspaces. Given a weight update $\Delta W$ and an orthonormal basis $Q$ obtained by reduced QR decomposition, we define the retained update energy as
\begin{equation}
    R(\Delta W,Q)
    = \frac{\|Q^\top\Delta W\|_F^2}
           {\|\Delta W\|_F^2}.
\end{equation}
We report retention as a percentage and aggregate it across the four adapted matrices using two conventions. The \emph{equal-matrix} average assigns equal weight to each matrix, whereas the \emph{norm-weighted} average divides the total projected update energy by the total update energy.

\paragraph{Statistical reporting}
We use three training seeds to assess repeatability and examine sensitivity to individual targets and seeds. Because source training sets overlap substantially across leave-one-domain-out (LODO) folds (Jaccard overlap $0.359$--$0.641$), the resulting target-domain evaluations are dependent. Seed standard deviations, leave-one-target-out (LOTO) ranges, two-seed leave-one-seed-out (LOSO) shifts, and four-target $t$ intervals ($df=3$) therefore serve as descriptive summaries of variability across the evaluated seeds and domains, not population confidence bounds. Main-text accuracy results are generally reported to two decimal places, with more precise values provided in the appendices.
\section{The Effect of Learning-Rate Selection}
\label{sec:calibration}

We first examine how the measured benefits of gradient-informed subspaces depend on the learning-rate search and the source-validation criterion used for rate selection.

\subsection{Learning-rate selection and projected gradients}

Even a search over three learning rates, $\{0.003, 0.01, 0.03\}$, changes method rankings and performance differences relative to a shared learning rate of $0.01$ (Table~\ref{tab:p1baccuracy}; Appendix~\ref{app:study2a}). On DINOv3, source-based selection reduces the Mean--Random difference from $+1.91$ to $+1.73\pp$ on PACS and from $+1.03$ to $+0.72\pp$ on OfficeHome. On \mbox{C-RADIOv3-B} PACS, by contrast, the difference changes from $-0.09$ to $+0.52\pp$. Under three-rate selection, Standard LoRA outperforms Mean on DINOv3 PACS and \mbox{C-RADIOv3-B} OfficeHome, while PiCa achieves the highest accuracy on \mbox{C-RADIOv3-B} PACS. Mean and Second differ by less than $0.1\pp$ in dataset-level accuracy across all four backbone--dataset combinations.

\begin{table}[pos=!htbp]
\centering
\caption{Held-out target accuracy (\%) across the five adaptation methods (three-rate comparison). Shared uses an adapter learning rate of $0.01$; Selected uses source-validation selection over $\{0.003, 0.01, 0.03\}$ (240 selected of 720 runs). Entries average three seeds within each target and four targets equally. Results from the extended Mean--Random learning-rate search appear in Table~\ref{tab:study2b_summary}; three-decimal values appear in Appendix~\ref{app:study2a}.}
\label{tab:p1baccuracy}
\small
\setlength{\tabcolsep}{5pt}
\begin{tabular}{lllrrrrr}
\toprule
Backbone & Dataset & Policy & Standard & Random & PiCa & Mean & Second \\
\midrule
DINOv3 & PACS & Shared & 93.61 & 91.93 & 93.41 & 93.85 & 93.87 \\
DINOv3 & PACS & Selected & 94.37 & 92.25 & 94.16 & 93.98 & 93.92 \\
DINOv3 & OfficeHome & Shared & 78.25 & 77.26 & 77.98 & 78.29 & 78.20 \\
DINOv3 & OfficeHome & Selected & 78.12 & 77.57 & 77.95 & 78.29 & 78.20 \\
C-RADIOv3-B & PACS & Shared & 96.49 & 96.33 & 96.81 & 96.24 & 96.27 \\
C-RADIOv3-B & PACS & Selected & 96.54 & 96.14 & 97.01 & 96.65 & 96.62 \\
C-RADIOv3-B & OfficeHome & Shared & 87.77 & 87.77 & 87.91 & 87.59 & 87.55 \\
C-RADIOv3-B & OfficeHome & Selected & 87.98 & 87.84 & 87.86 & 87.82 & 87.77 \\
\bottomrule
\end{tabular}
\end{table}

\begin{figure}[pos=!t]
\centering
\includegraphics[width=\linewidth]{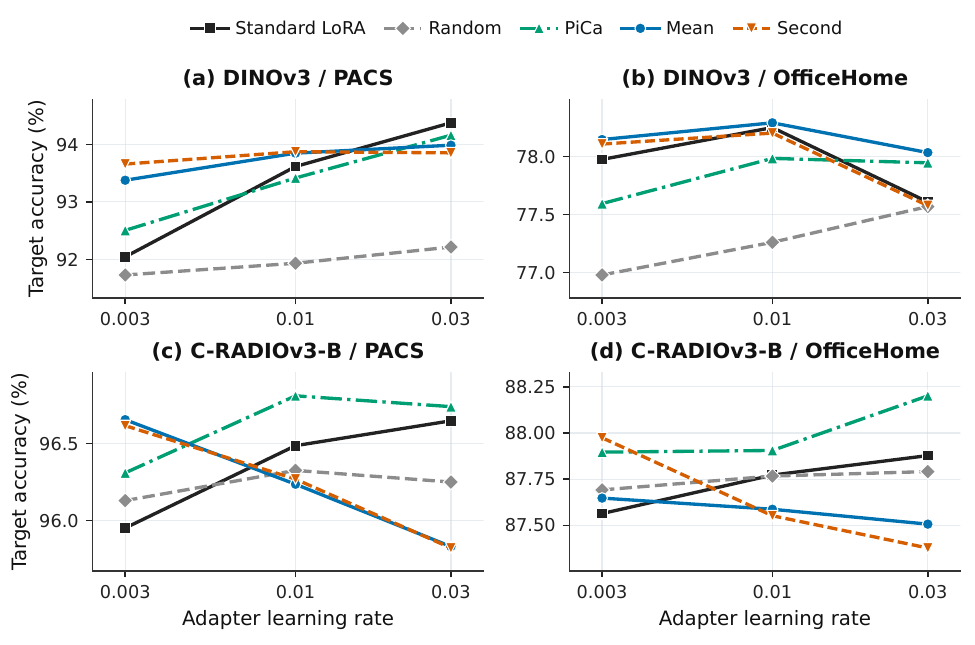}
\caption{Target-domain accuracy across the three candidate adapter learning rates for the five adaptation methods (Table~\ref{tab:p1bgrid}). Results average three seeds and four equally weighted target domains. Vertical scales differ across panels.}
\label{fig:lr_sensitivity}
\end{figure}

The selected learning rates reveal a systematic difference between methods (Table~\ref{tab:p1bselection}). Of the 80 selection groups, 43 select the upper boundary of $0.03$, including 13 of the 16 Random groups. PiCa and Standard LoRA also frequently select this boundary, whereas Mean and Second tend to favor lower rates, particularly on \mbox{C-RADIOv3-B}. The target-accuracy curves show a corresponding pattern: Random improves across the three candidate rates on DINOv3, while Mean and Second decline with increasing learning rate on \mbox{C-RADIOv3-B} (Figure~\ref{fig:lr_sensitivity}).

Projected-gradient statistics help explain this learning-rate sensitivity. For an isotropically sampled rank-$r$ random basis $U_R$ independent of $C_S$, the expected fraction of gradient energy retained by a single adapted matrix is
\[
    \mathbb{E}\left[
        \frac{\operatorname{tr}(U_R^\top C_S U_R)}
             {\operatorname{tr}(C_S)}
    \right]
    = \frac{r}{d_{\mathrm{out}}}.
\]
Averaging this expectation equally across the four adapted matrices gives $1.39\%$ for DINOv3 and $0.69\%$ for \mbox{C-RADIOv3-B}, close to the empirical Random capture rates of $0.7$--$1.4\%$. Mean, in comparison, captures $34.5$--$77.5\%$ of the minibatch gradient energy under the frozen source probe, with layer-averaged projected-gradient RMS norms $5.74\times$--$11.70\times$ those of Random (Table~\ref{tab:probe_rms}). These construction-time statistics suggest that Mean and Random can operate at substantially different weight-update scales even when trained at the same nominal learning rate. Section~\ref{sec:directional} examines how these differences change during adapter training.

\paragraph{Gradient concentration across datasets}
Mean captures considerably more gradient energy on PACS ($61.9$--$77.5\%$) than on OfficeHome ($34.5$--$39.5\%$). One possible contributor is the number of classes. Under $C$-class softmax cross-entropy, the logit gradient $p-y\in\mathbb{R}^{C}$ satisfies $\mathbf{1}^{\top}(p-y)=0$. For a fixed linear classifier $H\in\mathbb{R}^{C\times f}$, the feature gradient $\nabla_h\ell=H^\top(p-y)$ therefore lies in a subspace of dimension at most $C-1$ (6 for PACS and 64 for OfficeHome). Although this bound does not directly extend to attention weight gradients because the intervening Jacobians vary across samples and tokens, the smaller number of classes on PACS may contribute to greater gradient concentration. The observed difference is also consistent with the higher Standard LoRA update retention on PACS reported in Section~\ref{sec:geometry}.

\subsection{Extended learning-rate search}

\begin{figure}[pos=!t]
\centering
\includegraphics[width=0.95\linewidth]{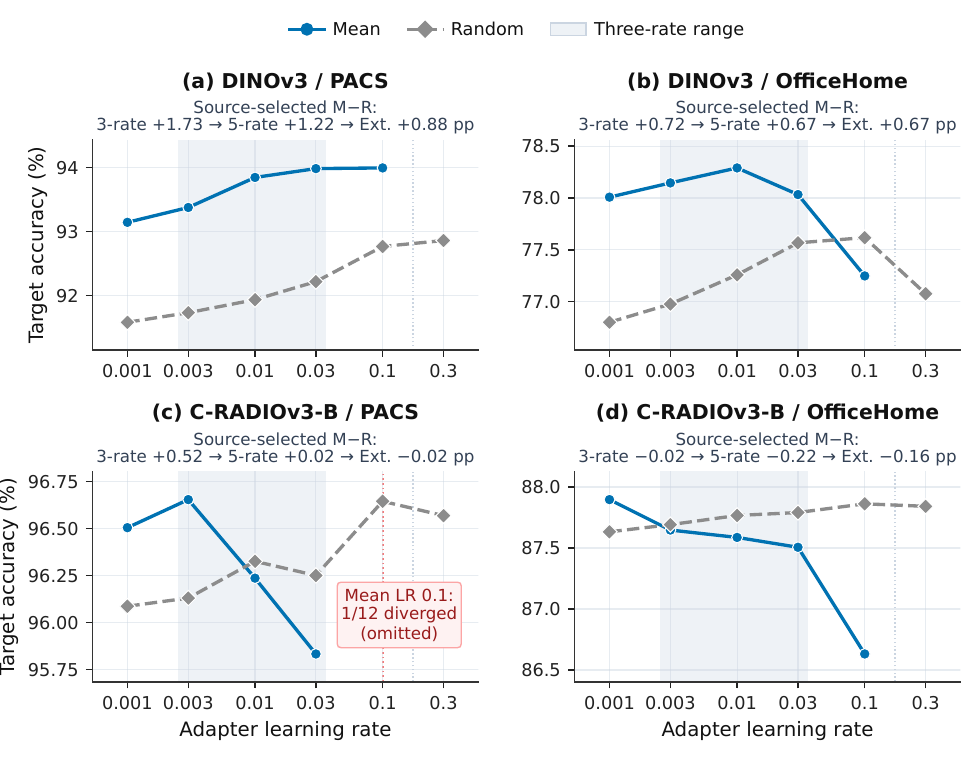}
\caption{Target-domain accuracy across the extended learning-rate range, averaged over four targets and three seeds. Subtitles report source-selected Mean--Random differences on the three-rate, five-rate, and conditionally extended (Ext.) grids, rather than pointwise differences between the fixed-LR curves. Random is shown over $0.001$--$0.3$ and Mean over $0.001$--$0.1$. The incomplete \mbox{C-RADIOv3-B} PACS Mean result at $0.1$ is omitted without interpolation because one of 12 runs diverged (available-pair difference: $-1.14\pp$). The conditional endpoints at $0.0003$ and Mean at $0.3$ are not shown. Shading marks the three-rate range. Source-validation curves appear in Appendix~\ref{app:study2b}; higher-rate results for DINOv3 PACS are given in Table~\ref{tab:study2b_summary}b.}
\label{fig:study2b_curves}
\end{figure}

The frequent selection of the upper boundary motivates a wider search for Mean and Random. We extend the grid to five rates between $0.001$ and $0.1$, evaluating the additional endpoints $0.0003$ and $0.3$ when the corresponding boundary achieves a source-validation accuracy within $0.1\pp$ of the best value on the five-rate grid (Section~\ref{sec:design}). Table~\ref{tab:study2b_summary}a and Figure~\ref{fig:study2b_curves} show how the Mean--Random difference changes as the search range expands.

On \mbox{C-RADIOv3-B}, the $+0.52\pp$ advantage of Mean on PACS under three-rate selection disappears after the conditional extension ($-0.02\pp$), while the difference on OfficeHome remains slightly negative ($-0.16\pp$). The extended search also reveals one numerical failure for Mean on PACS Cartoon at a learning rate of $0.1$. Neither dataset provides consistent evidence that Mean improves over Random on this backbone.

The results on DINOv3 are different. On OfficeHome, Mean and Random select interior learning rates of $0.01$ and $0.1$, respectively, for all four target domains (Tables~\ref{tab:study2b_random_01_03} and~\ref{tab:study2b_source_sel}). Mean retains an average advantage of $+0.67\pp$, with Art accounting for much of this difference ($+1.98\pp$). The remaining three targets show smaller gains ranging from $+0.12$ to $+0.40\pp$. On PACS, the extended search reduces the Mean--Random difference by more than half, from $+1.91\pp$ at the shared rate to $+0.88\pp$. Random, however, still hits the upper boundary of $0.3$ on all four targets, and 10 of the 32 selection groups overall end at this boundary. Per-target results and selection sensitivities are reported in Appendix~\ref{app:study2b} and Table~\ref{tab:study2b_targets}.

\begin{table}[pos=!t]
\centering
\caption{Extended learning-rate search and higher-rate evaluation on DINOv3 PACS (three-decimal tables in Appendices~\ref{app:study2b} and~\ref{app:diag_upper_lr}). \textbf{(a)} Mean--Random held-out target differences (pp) from Shared~$0.01$ through three-rate, five-rate (one divergence on \mbox{C-RADIOv3-B} PACS Cartoon Mean at $0.1$), and conditionally extended seven-rate grids, with descriptive 7-LR LOTO and two-seed LOSO sensitivity. \textbf{(b)} Additional higher learning rates ($\{1.0, 3.0\}$) for DINOv3 PACS Random versus conditionally extended seven-rate Mean, yielding an interior peak for Art Painting at $1.0$ ($-0.18\pp$) and reducing the PACS average to $+0.77\pp$ ($3/4$ positive targets).}
\label{tab:study2b_summary}
\small
\renewcommand{\arraystretch}{0.95}
\setlength{\tabcolsep}{3.5pt}
{\footnotesize\textbf{(a) Three-rate, five-rate, and conditionally extended seven-rate search (Mean--Random, pp)}}\\[2pt]
\resizebox{\textwidth}{!}{%
\begin{tabular}{llrrrrrr}
\toprule
Backbone & Dataset & Shared 0.01 & 3-LR Sel. & 5-LR Sel. & Cond.\ 7-LR Sel. & 7-LR LOTO & 7-LR LOSO \\
\midrule
DINOv3 & PACS & $+1.91$ & $+1.73$ & $+1.22$ & $+0.88$ & $[+0.58, +1.15]$ & $+0.77$ \\
DINOv3 & OfficeHome & $+1.03$ & $+0.72$ & $+0.67$ & $+0.67$ & $[+0.24, +0.86]$ & $+0.76$ \\
C-RADIOv3-B & PACS & $-0.09$ & $+0.52$ & $+0.02$ & $-0.02$ & $[-0.08, +0.07]$ & $+0.03$ \\
C-RADIOv3-B & OfficeHome & $-0.18$ & $-0.02$ & $-0.22$ & $-0.16$ & $[-0.37, +0.06]$ & $-0.26$ \\
\bottomrule
\end{tabular}}

\vspace{6pt}
{\footnotesize\textbf{(b) Higher learning rates on DINOv3 PACS Random ($\{1.0, 3.0\}$, 24 runs vs.\ 7-LR Mean)}}\\[2pt]
\resizebox{\textwidth}{!}{%
\begin{tabular}{lclrrrr}
\toprule
Target &
\shortstack{Sel.\\Rand LR} &
Upper-boundary status &
\shortstack[r]{Mean (7-LR)\\Tgt (\%)} &
\shortstack[r]{Rand (Upd.)\\Tgt (\%)} &
\shortstack[r]{Upd.\\M$-$R (pp)} &
\shortstack[r]{$\Delta$ vs.\\7-LR (pp)} \\
\midrule
art\_painting & 1.0 & Bracketed at $1.0$ ($3.0$: $-0.10\pp$ src) & 96.00 & 96.18 & $-0.18$ & $-0.23$ \\
cartoon & 3.0 & Open upper (tgt drops $91.72\to 91.00\%$) & 92.59 & 91.00 & $+1.59$ & $+0.73$ \\
photo & 1.0 & Plateau ($1.0$ vs.\ $3.0$: $-0.02\pp$ src) & 99.30 & 98.88 & $+0.42$ & $-0.40$ \\
sketch & 1.0 & Plateau ($1.0$ vs.\ $3.0$: $-0.05\pp$ src) & 87.05 & 85.82 & $+1.23$ & $-0.54$ \\
\midrule
PACS macro (3/4 pos.) & --- & 1/4 strictly bracketed & 93.74 & 92.97 & $+0.77$ & $-0.11$ \\
\bottomrule
\end{tabular}}
\end{table}

\paragraph{Higher learning rates on DINOv3 PACS}
Because Random remains at $0.3$ across all four PACS targets, we extend its search to learning rates of $1.0$ and $3.0$ (Table~\ref{tab:study2b_summary}b; Appendix~\ref{app:diag_upper_lr}). This reduces the dataset-level Mean--Random difference to $+0.77\pp$, with Mean remaining ahead on three of the four targets. Only Art Painting exhibits a strictly bracketed source-validation peak, at $1.0$, where Random reaches $96.18\%$ target accuracy and outperforms Mean by $0.18\pp$.

These results also reveal a limitation of source-based learning-rate selection when validation accuracies are close. On Art Painting, extending Mean's search changes its selected rate from $0.03$ to $0.3$ for a source-validation improvement of only $0.011\pp$, while target accuracy decreases from $97.01\%$ to $96.00\%$ (Appendix~\ref{app:diag_upper_lr}). For Random on Photo and Sketch, source-validation accuracy differs by at most $0.05\pp$ between learning rates $1.0$ and $3.0$, yet Sketch loses $1.60\pp$ in target accuracy at the higher rate. On Cartoon, source-validation accuracy continues to increase up to $3.0$, even as target accuracy falls from $91.72\%$ at $0.3$ to $91.00\%$ at $3.0$. A wider search can therefore favor marginal improvements in source validation without corresponding gains in transfer.

Throughout this search, the classifier learning rate remains fixed at $\eta_H=0.01$, while the adapter learning rate $\eta_A$ ranges from $0.0003$ to $3.0$. At the highest rate, $\eta_A/\eta_H=300$. The search thus changes both the scale of adapter updates and the relative optimization of the adapters and classifier.

\subsection{Effect of the validation metric}

Learning-rate selection is also sensitive to the set of training seeds used for source validation. In the conditionally extended search, excluding one seed changes the selected rate in 27 of 96 leave-one-seed-out comparisons. We therefore examine whether the observed Mean--Random differences depend on the validation criterion.

We compare accuracy-based selection with two alternatives: sample-weighted negative log-likelihood (NLL) at the saved checkpoint and the minimum NLL recorded during training. In both cases, target accuracy is evaluated at the original accuracy-selected checkpoint of the chosen learning rate. Because accuracy weights source domains equally whereas NLL weights individual samples equally, this comparison reflects differences in both the metric and its aggregation. We restrict the analysis to the complete three-rate and five-rate grids, since the accuracy-triggered conditional endpoints leave four Mean groups incomplete for NLL-based selection (Appendix~\ref{app:diag_nll}).

Using saved-checkpoint NLL changes the selected learning rate in $32.5\%$ of three-rate groups and $40.6\%$ of five-rate groups, while modestly reducing the number of leave-one-seed-out switches. Despite these changes, the five-rate Mean--Random differences on DINOv3 remain close to those obtained under accuracy-based selection ($+1.26\pp$ on PACS and $+0.68\pp$ on OfficeHome). Standard LoRA is more sensitive to this change, losing $0.23$--$0.35\pp$ in target accuracy across the four backbone--dataset combinations under three-rate selection. Selection by trajectory-minimum NLL recovers the accuracy-based five-rate Mean--Random differences on DINOv3 and further reduces leave-one-seed-out switches (Appendix~\ref{app:diag_nll}).

The two validation metrics also diverge over the course of training: peak validation accuracy and minimum NLL occur at different epochs in roughly $90\%$ of runs. On DINOv3, accuracy peaks an average of $6.0$--$8.4$ epochs before the NLL minimum. On \mbox{C-RADIOv3-B} OfficeHome, the ordering reverses, with accuracy peaking $7.3$--$7.5$ epochs after the NLL minimum as validation NLL rises by $0.025$--$0.028$ on average. Improvements in source accuracy can therefore coexist with deteriorating probabilistic predictions as measured by validation NLL.
\section{Residual Gains under Alternative Optimization Settings}
\label{sec:directional}

Wider learning-rate searches narrow the advantage of Mean over Random on DINOv3, but positive differences remain on both PACS and OfficeHome. We examine how these differences relate to weight-update magnitude and whether they persist under changes in the optimizer and classifier initialization.

\subsection{Weight-update magnitude}

The projected-gradient statistics in Section~\ref{sec:calibration} are measured under a frozen linear probe, whereas gradients during adapter training depend on both the classifier and the evolving adapter weights. We therefore record per-step gradient and weight-update norms in seed-0 DINOv3 runs on PACS Art Painting and OfficeHome Art (Table~\ref{tab:directional_controls}a; Appendix~\ref{app:diag_scale}).

At a shared learning rate of $0.01$, Mean takes larger steps than Random on both targets. The Mean--Random ratios of root-mean-square per-step update norms during epoch~0 are $4.21\times$ on PACS Art Painting and $2.58\times$ on OfficeHome Art, compared with dataset-level frozen-probe gradient RMS ratios of $7.16\times$ and $5.74\times$, respectively (Table~\ref{tab:probe_rms}). The difference is smaller at the selected checkpoints, where the corresponding ratios of weight displacement from initialization are $2.21\times$ and $1.48\times$. Thus, the large differences in gradient capture at basis construction are reflected in training-time update magnitudes, although the measured ratios are smaller.

Increasing Random's learning rate reverses the ordering of update magnitudes. For the profiled Mean--Random pairs ($0.03$ versus $0.3$ on PACS Art Painting and $0.01$ versus $0.1$ on OfficeHome Art), Random takes larger steps during epoch~0 and reaches selected-checkpoint weight displacements $\|\Delta W\|_F$ that are $3.47$ and $3.41$ times those of Mean, respectively, while classifier displacements remain comparable between methods. (The profiled PACS pair uses Mean's five-rate selection of $0.03$ and Random's conditionally extended selection of $0.3$, rather than their final selected rates of $0.3$ and $1.0$ from Section~\ref{sec:calibration}.)

Despite its smaller weight displacements, Mean achieves higher target accuracy in both profiled seed-0 pairs. On OfficeHome Art, the advantage also holds across all three seeds. The larger updates obtained by increasing Random's learning rate do not necessarily translate into better transfer, motivating further examination of the optimization conditions under which the advantage of Mean persists.

\begin{table}[pos=!htbp]
\centering
\caption{Weight-update magnitude, optimizer, and classifier-initialization experiments on DINOv3 (Appendix~\ref{app:opt_controls}). \textbf{(a)} Seed-0 profiling with fresh classifier initialization. Epoch-0 step norms are RMS per-step update norms, distinct from displacement norms $\|\Delta W\|_F$ measured from initialization. The profiled PACS pair uses Mean's five-rate and Random's conditionally extended selections, not their final selected rates, whereas the profiled OfficeHome pair uses the source-selected rates. \textbf{(b)} AdamW and shared linear-probe classifier (LP-FT) experiments on OfficeHome Art, averaged over three seeds, with update-norm ratios measured on seed~0. Epoch gaps denote the accuracy-selected epoch minus the minimum-NLL epoch. Unmeasured entries are marked~---.}
\label{tab:directional_controls}
\small
\renewcommand{\arraystretch}{0.92}
\setlength{\tabcolsep}{3.3pt}
\textbf{(a) Weight-update magnitude during training: Seed-0 fresh-head runs (7 runs; ratios are Mean / Random)}\\[2pt]
\resizebox{\textwidth}{!}{%
\begin{tabular}{llccccc}
\toprule
Dataset / Target & Comparison (Mean vs.\ Rand LR) & Static Probe RMS & Ep0 proj.\ grad & Ep0 step norm & Sel.\ $\|\Delta W\|_F$ (M / R) & Sel.\ $\|\Delta W\|_F$ ratio \\
\midrule
PACS / Art Painting & Shared ($0.01$ vs.\ $0.01$) & $7.16\times$ & $4.72\times$ & $4.21\times$ & 2.78 / 1.26 & $2.21\times$ \\
PACS / Art Painting & Profiled ($0.03$ vs.\ $0.3$) & $7.16\times$ & $4.27\times$ & $0.38\times$ & 5.20 / 18.03 & $0.29\times$ (R $3.47\times$ larger) \\
OfficeHome / Art & Shared ($0.01$ vs.\ $0.01$) & $5.74\times$ & $3.11\times$ & $2.58\times$ & 5.84 / 3.95 & $1.48\times$ \\
OfficeHome / Art & Profiled ($0.01$ vs.\ $0.1$) & $5.74\times$ & $3.19\times$ & $0.34\times$ & 5.84 / 19.92 & $0.29\times$ (R $3.41\times$ larger) \\
\bottomrule
\end{tabular}}

\vspace{4pt}
\textbf{(b) Optimizer (AdamW, 12 runs) and shared-head (LP-FT, 6 runs) controls on DINOv3 OfficeHome Art (3-seed means)}\\[2pt]
\resizebox{\textwidth}{!}{%
\begin{tabular}{lcccccc}
\toprule
Control regime (Mean / Rand LR) & Mean Tgt (\%) & Rand Tgt (\%) & M$-$R (pp) & Seed-0 Ep0 step ratio & Seed-0 Sel.\ $\|\Delta W\|_F$ ratio & Epoch gap (M / R) \\
\midrule
SGD Fresh-Head ref.\ ($0.01$ / $0.1$) & 80.44 & 78.46 & $+1.98$ & $0.34\times$ & $0.29\times$ & $-3.7$ / $-9.3$ \\
AdamW ($10^{-4}$ / $10^{-4}$, head $10^{-3}$) & 78.51 & 76.98 & $+1.52$ & $1.22\times$ & $0.82\times$ & $+2.0$ / $+6.3$ \\
AdamW ($3\times10^{-4}$ / $3\times10^{-4}$, head $10^{-3}$) & 79.43 & 77.54 & $+1.88$ & $1.06\times$ & $0.78\times$ & $+9.0$ / $+3.3$ \\
SGD shared probe head ($0.01$ / $0.1$, LP-FT) & 80.33 & 78.42 & $+1.91$ & --- & --- & $-3.0$ / $-9.0$ \\
\bottomrule
\end{tabular}}
\end{table}

\subsection{Effects of optimizer and classifier initialization}

We focus on DINOv3 OfficeHome Art, where the residual Mean--Random difference after learning-rate selection is largest among the four OfficeHome targets ($+1.98\pp$). Two follow-up experiments examine whether this advantage persists under a different optimizer and a shared source-trained classifier initialization (Table~\ref{tab:directional_controls}b; Appendix~\ref{app:diag_opt_head}).

\paragraph{AdamW}
We replace SGD with AdamW, using zero weight decay, a classifier learning rate of $10^{-3}$, and adapter learning rates of $10^{-4}$ and $3\times10^{-4}$. At the higher rate, the epoch-0 step norms of Mean and Random are similar in the profiled seed-0 runs (Mean--Random ratio of $1.06\times$), while Mean has a smaller weight displacement at the selected checkpoint. Mean nevertheless outperforms Random by an average of $1.88\pp$, with positive differences in all three seeds. A similar advantage appears at $10^{-4}$ ($+1.52\pp$).

At $3\times10^{-4}$, both methods achieve approximately one percentage point lower target accuracy than their SGD counterparts. Their accuracy-selected epochs also occur after, rather than before, the minimum-NLL epochs. The change in optimizer therefore affects both update magnitudes and training trajectories. Since $3\times10^{-4}$ is the upper boundary of the two-rate search, these results demonstrate that the advantage on OfficeHome Art is not specific to SGD, without establishing the optimal learning rates for AdamW.

\paragraph{Classifier initialization}
Fine-tuning with a randomly initialized classifier can distort pretrained representations \citep{kumar2022finetuning}. To test whether fresh head initialization contributes to Mean's gain, we retain the three-epoch source-trained linear probe and initialize both Mean and Random from it before adapter training with SGD (LP-FT). Under this shared initialization, the Mean--Random difference is $+1.91\pp$---close to the $+1.98\pp$ fresh-head result---and remains positive across all three seeds.

Across these controls on OfficeHome Art, Mean consistently outperforms Random despite substantial changes in update magnitude, optimizer, and classifier initialization. Update magnitude alone therefore does not account for the residual gain, although these experiments do not isolate the contribution of subspace direction from other optimization dynamics.

\subsection{Trainable parameters and computational cost}

Fixed-output adapters optimize one-third as many adapter parameters as Standard LoRA for the attention layers considered here. When the classifier is included, the reduction in trainable parameters ranges from $22.0\%$ to $63.4\%$ across the evaluated backbone--dataset combinations (Tables~\ref{tab:p1parameters}--\ref{tab:cost}, Appendix~\ref{app:parameters}). The total adapter storage, however, is unchanged because the frozen basis $U$ must be stored alongside the trainable coordinates $A$.

Gradient-informed adapters also incur the upfront overhead of basis construction. In seed-0 measurements on an NVIDIA RTX 5070 Ti, three epochs of linear probing, gradient collection over 50 minibatches, and CPU eigendecomposition take a combined $33.0\,\mathrm{s}$ on PACS Art Painting and $135.5\,\mathrm{s}$ on OfficeHome Art, with eigendecomposition itself taking approximately $0.3\,\mathrm{s}$. This overhead corresponds to $12.0\%$ and $5.3\%$ of the respective 25-epoch and 47-epoch adapter training times. Peak allocated GPU memory is approximately $144\,\mathrm{MiB}$ higher than in the corresponding Random runs (Table~\ref{tab:diag_app_step1b}; Appendix~\ref{app:diag_scale}). Although basis construction adds to the cost of an individual adaptation run, this cost can be amortized across learning-rate sweeps and other runs that reuse the gradient statistics or constructed bases.
\section{Domain Generalization and Backbone Dependence}
\label{sec:domain_shift}

The preceding experiments establish that the advantage of Mean over Random depends on the adaptation setting. We now examine whether this advantage is larger under domain shift than within the source domains, and characterize the factors behind the contrasting behavior observed on \mbox{C-RADIOv3-B}.

\subsection{Comparison of IID and OOD gains}

\begin{figure}[pos=!htbp]
\centering
\includegraphics[width=\linewidth]{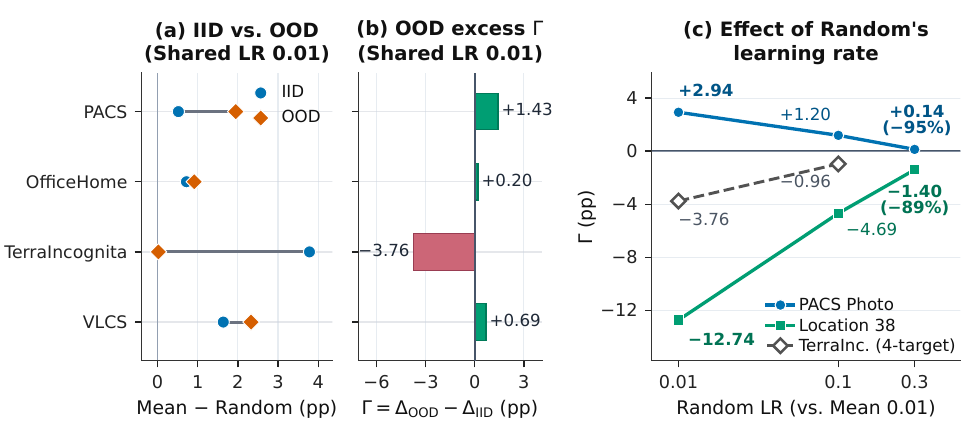}
\caption{IID and OOD accuracy differences between Mean and Random on DINOv3, averaged over three paired seeds per target. \textbf{(a)} Dataset-level Mean--Random accuracy differences at a shared learning rate of $0.01$, with equal weight assigned to each target. \textbf{(b)} Difference between OOD and IID gains, $\Gamma=\Delta_{\mathrm{OOD}}-\Delta_{\mathrm{IID}}$. \textbf{(c)} Sensitivity of $\Gamma$ to Random's learning rate with Mean fixed at $0.01$. The horizontal axis is logarithmic, and percentages indicate reductions in $|\Gamma|$ relative to the shared-rate setting. Per-target results and absolute accuracies are provided in Table~\ref{tab:iid_ood_controls} and Appendix~\ref{app:p1a}.}
\label{fig:p1aiid}
\end{figure}

We evaluate Mean and Random on DINOv3 at a shared adapter learning rate of $0.01$, using the same selected checkpoint for both the source IID test splits and the held-out target domain (Table~\ref{tab:p1aeffects} and Figure~\ref{fig:p1aiid}a--b). Mean improves both IID and OOD accuracy at the dataset level on all four datasets, but the relative gains vary considerably. The difference $\Gamma=\Delta_{\mathrm{OOD}}-\Delta_{\mathrm{IID}}$ is positive on PACS, VLCS, and OfficeHome, yet negative on TerraIncognita ($-3.76\pp$), resulting in a four-dataset average of $-0.36\pp$.

The contrast is more pronounced at the target level. On PACS Photo, the OOD gain exceeds the IID gain by $2.94\pp$. On TerraIncognita Location~38 ($9{,}767$ images), Mean improves IID accuracy by $4.21\pp$ but reduces OOD accuracy by $8.53\pp$, yielding $\Gamma=-12.74\pp$, with negative values in all three seeds. VLCS Caltech also exhibits a substantially negative $\Gamma$ ($-4.51\pp$). Under the shared learning rate, the per-target results therefore show no consistent tendency for Mean to yield larger gains under domain shift (Appendix~\ref{app:p1a}).

Because IID and OOD accuracies can differ substantially in their baseline levels, the two settings may also offer different room for improvement. We therefore treat $\Gamma$ as a descriptive contrast between IID and OOD gains rather than a direct measure of a pure domain-shift effect.

\begin{table}[pos=!htbp]
\centering
\caption{IID and OOD accuracy differences (Mean minus Random, pp) on identical DINOv3 checkpoints at learning rate $0.01$ (paired IID/OOD evaluation). IID averages three source-test splits; OOD is the held-out target domain; targets receive equal weight. Nominal 95\% target-$t$ intervals for $\Gamma=\Delta_{\mathrm{OOD}}-\Delta_{\mathrm{IID}}$ are descriptive (Section~\ref{sec:framework_stats}); per-target three-decimal tables appear in Appendix~\ref{app:p1a}.}
\label{tab:p1aeffects}
\small
\setlength{\tabcolsep}{5pt}
\begin{tabular}{lrrrr}
\toprule
Dataset & $\Delta_{\mathrm{IID}}$ & $\Delta_{\mathrm{OOD}}$ & $\Gamma$ & $\Gamma$ reference interval \\
\midrule
PACS & $+0.52$ & $+1.95$ & $+1.43$ & $[-0.25, +3.11]$ \\
OfficeHome & $+0.72$ & $+0.92$ & $+0.20$ & $[-2.83, +3.22]$ \\
TerraIncognita & $+3.78$ & $+0.02$ & $-3.76$ & $[-13.47, +5.96]$ \\
VLCS & $+1.64$ & $+2.33$ & $+0.69$ & $[-5.16, +6.54]$ \\
\bottomrule
\end{tabular}
\end{table}

\subsection{Effect of learning rate on IID and OOD performance}

As shown in Section~\ref{sec:calibration}, a shared learning rate can substantially affect the relative performance of Mean and Random. We therefore examine whether the IID--OOD contrasts observed above are sensitive to Random's learning rate. We evaluate Random at $0.1$ on PACS Photo and all four TerraIncognita targets, and at $0.3$ on PACS Photo and Location~38. These follow-up experiments retain the same 70/15/15 source splits and keep Mean at $0.01$ (Table~\ref{tab:iid_ood_controls}, Figure~\ref{fig:p1aiid}c, and Appendix~\ref{app:diag_iid_ood}).

Increasing Random's learning rate from $0.01$ to $0.3$ substantially reduces $|\Gamma|$ on both PACS Photo and Location~38, but for different reasons. On Photo, Random's OOD accuracy increases from $95.37\%$ to $98.46\%$, with comparatively little change in IID accuracy. As a result, $\Gamma$ decreases from $+2.94$ to $+0.14\pp$.

On Location~38, the reduction in $|\Gamma|$ instead accompanies a deterioration in transfer. Random's IID accuracy increases from $73.18\%$ to $77.51\%$, while its OOD accuracy falls from $43.18\%$ to $36.17\%$. The resulting $\Gamma$ changes from $-12.74$ to $-1.40\pp$, even though Random degrades on the held-out target while Mean is held fixed.

Across all four TerraIncognita targets, increasing Random's learning rate to $0.1$ shifts the dataset-level $\Gamma$ from $-3.76$ to $-0.96\pp$ and brings the Mean--Random OOD difference close to zero. The magnitude of the IID--OOD contrast thus depends on the learning rate of the random baseline. The Photo and Location~38 results also illustrate why this contrast should be interpreted alongside absolute accuracies: a smaller $|\Gamma|$ can accompany either improved or degraded transfer.

\paragraph{Class-level performance on Location~38}
To examine which classes contribute to the changes in target accuracy, we analyze the saved logits for Location~38 (Table~\ref{tab:iid_ood_controls}b; Appendix~\ref{app:diag_iid_ood}). Despite substantial changes in sample-weighted accuracy, ten-class macro recall remains within a relatively narrow range of $34.8\%$--$37.1\%$ across the evaluated configurations. Location~38 is heavily imbalanced: \emph{opossum}, \emph{cat}, and \emph{rabbit} together account for $83.9\%$ of the target images, making overall accuracy particularly sensitive to recall on these classes.

For Random, increasing the adapter learning rate from $0.01$ to $0.3$ reduces \emph{rabbit} recall from $65.2\%$ to $11.7\%$, with \emph{empty} misclassifications rising from $9.6\%$ to $36.7\%$. Mean at $0.01$ also exhibits low recall on this class ($27.1\%$). At the higher Random learning rate, predictive entropy is lower and target expected calibration error (ECE) is higher. The substantial loss of recall on a frequent target class is therefore not specific to gradient-informed adaptation; it is also observed when training a random subspace at a higher learning rate.

\begin{table}[pos=!htbp]
\centering
\caption{Learning-rate sensitivity of IID/OOD contrasts and Location~38 logit diagnostics on DINOv3 (three-seed means; full per-target and ten-class results in Appendix~\ref{app:diag_iid_ood}). \textbf{(a)} Paired IID/OOD comparisons with Mean fixed at $0.01$ and Random evaluated at learning rates in $\{0.01,0.1,0.3\}$ on identical 70/15/15 source splits. \textbf{(b)} OOD accuracy, ten-class macro recall, \emph{rabbit} recall, the fraction of \emph{rabbit} images classified as \emph{empty}, predictive entropy, and 15-bin OOD ECE across $9{,}767$ Location~38 images (\emph{opossum} $46.1\%$, \emph{cat} $23.5\%$, \emph{rabbit} $14.3\%$).}
\label{tab:iid_ood_controls}
\small
\renewcommand{\arraystretch}{0.90}
\setlength{\tabcolsep}{3.4pt}
\textbf{(a) Paired IID/OOD LR controls (Mean LR $0.01$ vs.\ Random LR $\in \{0.01, 0.1, 0.3\}$)}\\[2pt]
\resizebox{\textwidth}{!}{%
\begin{tabular}{llrrrrr}
\toprule
Dataset / Target & Random LR (setting) & Rand IID (\%) & Rand OOD (\%) & $\Delta_{\mathrm{IID}}$ (pp) & $\Delta_{\mathrm{OOD}}$ (pp) & $\Gamma$ (pp) \\
\midrule
PACS / photo & $0.01$ (shared-LR baseline) & 97.07 & 95.37 & $+0.79$ & $+3.73$ & $+2.94$ \\
PACS / photo & $0.1$ (LR control) & 97.37 & 97.41 & $+0.50$ & $+1.70$ & $+1.20$ \\
PACS / photo & $0.3$ (LR control) & 97.36 & 98.46 & $+0.50$ & $+0.64$ & $+0.14$ \\
\midrule
TerraIncognita / location\_38 & $0.01$ (baseline, logits saved) & 73.18 & 43.18 & $+4.21$ & $-8.53$ & $-12.74$ \\
TerraIncognita / location\_38 & $0.1$ (LR control) & 76.03 & 37.98 & $+1.37$ & $-3.32$ & $-4.69$ \\
TerraIncognita / location\_38 & $0.3$ (LR control) & 77.51 & 36.17 & $-0.12$ & $-1.52$ & $-1.40$ \\
\midrule
TerraIncognita (4-target macro) & $0.01$ (shared-LR baseline) & 74.56 & 49.45 & $+3.78$ & $+0.02$ & $-3.76$ \\
TerraIncognita (4-target macro) & $0.1$ on all 4 targets & 77.38 & 49.48 & $+0.96$ & $0.00$ & $-0.96$ \\
TerraIncognita (4-target macro) & $0.1$ ($0.3$ on location\_38) & 77.75 & 49.03 & $+0.59$ & $+0.45$ & $-0.14$ \\
\bottomrule
\end{tabular}}

\vspace{4pt}
\textbf{(b) TerraIncognita Location~38 logit, calibration, and rabbit-recall analysis (15 saved-logit runs)}\\[2pt]
\resizebox{\textwidth}{!}{%
\begin{tabular}{lrcccccc}
\toprule
Method & LR & OOD Acc (\%) & 10-Class Macro Rec. (\%) & \emph{rabbit} Rec. (\%) & \emph{rabbit}$\to$\emph{empty} (\%) & Entropy (nats) & OOD ECE (15-bin) \\
\midrule
Mean & 0.003 & 32.36 & 35.78 & 39.0 & 19.5 & 0.977 & 0.331 \\
Mean & 0.01 & 34.66 & 34.76 & 27.1 & 22.2 & 0.919 & 0.327 \\
Random & 0.01 & 43.18 & 35.56 & 65.2 & 9.6 & 1.026 & 0.205 \\
Random & 0.1 & 37.98 & 36.20 & 31.6 & 22.6 & 0.939 & 0.283 \\
Random & 0.3 & 36.17 & 37.09 & 11.7 & 36.7 & 0.809 & 0.350 \\
\bottomrule
\end{tabular}}
\end{table}

\subsection{Differences across backbones}

The positive Mean--Random differences that remain on DINOv3 after the extended learning-rate search do not carry over to \mbox{C-RADIOv3-B}, where the differences are slightly negative on both PACS and OfficeHome (Table~\ref{tab:study2b_summary}).

One notable difference between the backbones is the quality of their frozen features. In the supplementary fixed-LR experiments, a linear probe on \mbox{C-RADIOv3-B} reaches $96.34\%$ on PACS and $87.45\%$ on OfficeHome (Table~\ref{tab:radio_matched}, Appendix~\ref{sec:sensitivity}). Under three-rate selection, the five adaptation methods differ by at most $0.21\pp$ on OfficeHome (Table~\ref{tab:p1baccuracy}). The strong linear-probe performance and narrow spread among adaptation methods suggest that the choice of adapter has a more limited effect on accuracy in this setting.

The backbones also differ in the allocation of trainable parameters. With its 2304-dimensional feature representation, \mbox{C-RADIOv3-B} allocates only $14.1\%$ of the trainable OfficeHome parameters to the fixed-output adapters, compared with $32.9\%$ for DINOv3 (Table~\ref{tab:p1parameters}, Appendix~\ref{app:parameters}). This difference in relative parameter allocation may influence how strongly adaptation depends on the selected subspace.

Learning-rate preferences provide another distinction. After the conditional extension, Mean selects $0.001$ or $0.003$ in six of the eight \mbox{C-RADIOv3-B} target groups across PACS and OfficeHome. Together with the high probe-gradient capture on PACS and the numerical failure at $0.1$, these selections indicate sensitivity to the learning-rate setting. Nor is the lack of advantage specific to accuracy-based selection: on the five-rate grid, using saved-checkpoint NLL changes the Mean--Random difference from $-0.22$ to $+0.06\pp$ on OfficeHome and from $+0.02$ to $-0.10\pp$ on PACS (Appendix~\ref{app:diag_nll}).

The backbone comparison therefore highlights differences in frozen-feature quality, relative adapter capacity, and learning-rate sensitivity. Since the models also differ in pretraining, width, input resolution, and feature representation, the contribution of each factor cannot be isolated from this comparison alone.

These results raise a further question: whether the geometric alignment of source-gradient subspaces with learned weight updates helps explain their varying transfer gains. We examine this relationship using Standard LoRA updates in the following section.
\section{Weight-Space Alignment and Component-Level Analysis}
\label{sec:geometry}

The preceding experiments show that the transfer gains of gradient-informed subspaces vary across adaptation settings. We now examine whether these differences are reflected in their alignment with weight updates learned by Standard LoRA, using those updates as a reference for weight-space geometry rather than a target-optimal solution. We then decompose fused query, key, and value projections to examine how sharing update coordinates affects the reconstruction of individual attention components.

\begin{figure}[pos=!t]
\centering
\includegraphics[width=\linewidth]{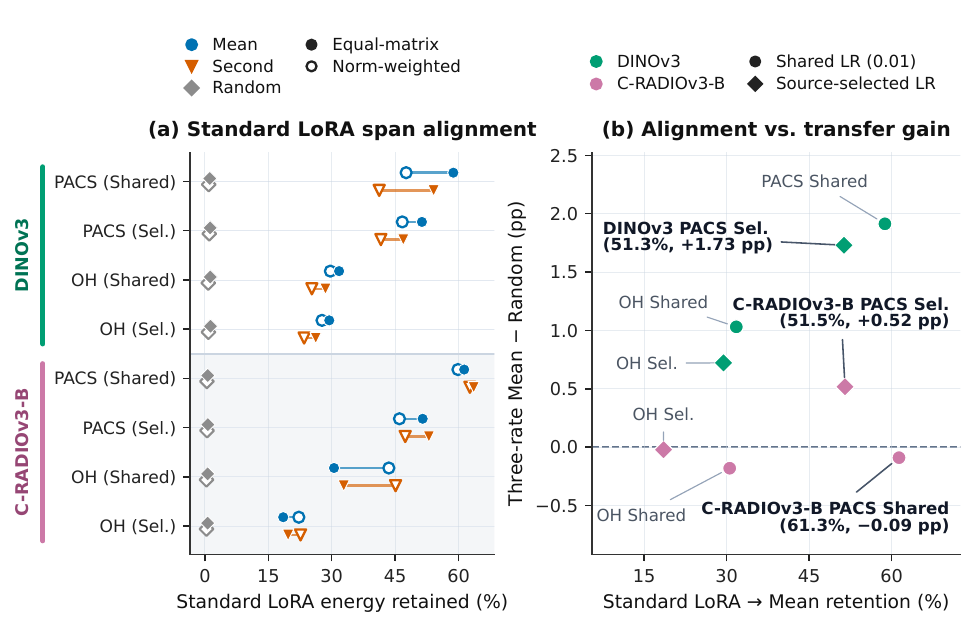}
\caption{Alignment of learned Standard LoRA updates with fixed subspaces in the three-rate comparison (eight backbone--dataset--policy combinations, 12 runs per combination; 96 policy-level evaluations from 81 unique Standard LoRA checkpoints). \textbf{(a)} Update energy retained by Mean, Second, and Random under equal-matrix (filled markers) and norm-weighted (hollow markers) aggregation. \textbf{(b)} Equal-matrix retention in Mean versus the corresponding Mean--Random target accuracy difference under the same learning-rate policy. OH denotes OfficeHome, Shared denotes the shared learning rate of $0.01$, and Sel.\ denotes source-based selection over the three-rate grid.}
\label{fig:study2_geometry}
\end{figure}

\subsection{Alignment between Standard LoRA updates and source subspaces}

Under three-rate selection, Mean and Second differ by only $0.04$--$0.09\pp$ in dataset-level target accuracy (Table~\ref{tab:p1beffects}, Appendix~\ref{app:study2a}). Similar accuracy, however, does not imply similar initial subspaces. In the supplementary DINOv3 experiments, the mean principal angle between their bases is $27.2^\circ$ on PACS and $35.8^\circ$ on OfficeHome (Table~\ref{tab:geometry}).

Despite these geometric differences, both gradient-informed bases capture a substantial fraction of the updates learned by Standard LoRA. Across the eight backbone--dataset--policy combinations in the three-rate comparison, equal-matrix retention ranges from $18.5\%$ to $63.6\%$ for Mean and Second, compared with $0.65\%$--$1.30\%$ for Random (Figure~\ref{fig:study2_geometry}a and Table~\ref{tab:study2_geom_compact}). The supplementary comparison with pretrained-weight subspaces shows a similar pattern: within the matched eight-target DINOv3 subset, \methodweight{} retains only $2.59\%$ of Standard LoRA update energy, compared with $45.25\%$ for Mean under equal-matrix aggregation (Table~\ref{tab:historical_geom_restored}, Appendix~\ref{app:update_diagnostic}). Source-gradient subspaces therefore align much more closely with learned Standard LoRA updates than the evaluated random and pretrained-weight alternatives.

The relative alignment of Mean and Second depends on the backbone. Standard LoRA updates have higher retention in Mean on DINOv3, whereas Second achieves higher retention on \mbox{C-RADIOv3-B} at the dataset level, with local reversals across targets, seeds, and layers (Appendix~\ref{app:estimator}). Retention is also sensitive to the learning-rate policy and the aggregation scheme. Moving from the shared rate of $0.01$ to source-selected rates reduces Standard LoRA retention in Mean across all four backbone--dataset combinations, by up to $21.3\pp$ under norm weighting (Table~\ref{tab:study2_lr_policy_shift}). Changing from equal-matrix to norm-weighted aggregation shifts retention in Mean by up to $13.0\pp$ and can reverse the ordering of the two backbones.

Higher retention, however, does not guarantee larger transfer gains (Figure~\ref{fig:study2_geometry}b). At the shared learning rate, \mbox{C-RADIOv3-B} PACS has the highest retention in Mean ($61.34\%$), yet Mean slightly underperforms Random ($-0.09\pp$). Under three-rate selection, DINOv3 and \mbox{C-RADIOv3-B} have nearly identical retention on PACS ($51.35\%$ and $51.52\%$, respectively), despite substantially different Mean--Random accuracy gains ($+1.73\pp$ and $+0.52\pp$). Alignment with source-trained Standard LoRA updates therefore captures a geometric property that need not translate into better transfer to held-out domains.

The learned updates of Mean and Second also exhibit substantial cross-subspace alignment. Their directed retention ($71.0\%$--$92.2\%$) exceeds their unweighted basis overlap ($58.8\%$--$75.5\%$; Table~\ref{tab:study2_mean_second}). This pattern is consistent with learned update energy concentrating along directions of greater overlap, although it does not establish that this concentration emerges during training.

The supplementary domain-aware experiments reveal a related discrepancy between gradient capture and target performance. Relative to TraceNorm-DomAvg, \methodmaxmin{} improves worst-source gradient capture in 22 of 24 cases, yet changes target accuracy by only $-0.19\pp$ on PACS and $+0.05\pp$ on OfficeHome (Appendix~\ref{app:robust}). Greater source-gradient capture and closer alignment with learned updates are thus not sufficient to ensure improved cross-domain transfer.

\begin{table}[pos=!t]
\centering
\small
\caption{Energy retention (\%) of learned Standard LoRA updates in fixed source-gradient and random subspaces in the three-rate comparison, alongside matched Mean--Random target accuracy differences (pp). The analysis includes 96 policy-level evaluations from 81 unique Standard LoRA checkpoints, with 12 runs per row across four targets and three seeds. Retention is reported as equal-matrix / norm-weighted percentages across the four adapted matrices (Appendix~\ref{app:estimator}); M, S, and R denote Mean, Second, and Random, respectively.}
\label{tab:study2_geom_compact}
\setlength{\tabcolsep}{4pt}
\resizebox{\textwidth}{!}{%
\begin{tabular}{lllrrrrc}
\toprule
Backbone & Dataset & Policy & $\mathrm{Std}\!\to\!\mathrm{Mean}$ & $\mathrm{Std}\!\to\!\mathrm{Second}$ & $\mathrm{Std}\!\to\!\mathrm{Random}$ & Ret.\ M$-$S (pp) & \shortstack[c]{3-LR Acc.\\M$-$R (pp)} \\
\midrule
DINOv3 & PACS & Shared 0.01 & 58.78 / 47.61 & 54.11 / 41.24 & 1.14 / 0.89 & $+4.66$ / $+6.37$ & $+1.91$ \\
DINOv3 & PACS & Selected & 51.35 / 46.70 & 46.95 / 41.63 & 1.23 / 1.04 & $+4.40$ / $+5.07$ & $+1.73$ \\
DINOv3 & OfficeHome & Shared 0.01 & 31.74 / 29.68 & 28.52 / 25.30 & 1.28 / 0.79 & $+3.23$ / $+4.38$ & $+1.03$ \\
DINOv3 & OfficeHome & Selected & 29.42 / 27.71 & 26.22 / 23.47 & 1.30 / 0.84 & $+3.20$ / $+4.23$ & $+0.72$ \\
C-RADIOv3-B & PACS & Shared 0.01 & 61.34 / 59.86 & 63.58 / 62.68 & 0.68 / 0.47 & $-2.24$ / $-2.82$ & $-0.09$ \\
C-RADIOv3-B & PACS & Selected & 51.52 / 46.03 & 53.00 / 47.39 & 0.70 / 0.50 & $-1.48$ / $-1.36$ & $+0.52$ \\
C-RADIOv3-B & OfficeHome & Shared 0.01 & 30.54 / 43.52 & 32.85 / 45.10 & 0.65 / 0.37 & $-2.30$ / $-1.58$ & $-0.18$ \\
C-RADIOv3-B & OfficeHome & Selected & 18.53 / 22.22 & 19.68 / 22.62 & 0.65 / 0.35 & $-1.16$ / $-0.40$ & $-0.02$ \\
\bottomrule
\end{tabular}}
\end{table}

\subsection{Component-level decomposition of fused \texorpdfstring{\textup{\texttt{attn.qkv}}}{attn.qkv} layers}

Whole-matrix retention measures how much of a fused attention update is captured by a subspace, but can obscure differences in reconstruction quality across its query, key, and value components. Because a fixed-output adapter for a fused QKV projection forces all three components to share the same trainable coordinates, we partition a fixed orthonormal basis $U=[U_Q;U_K;U_V]$ and a learned Standard LoRA update $\Delta W=[\Delta W_Q;\Delta W_K;\Delta W_V]$ along the output dimension of the fused $3d\times d$ weight matrix.

For each slice $c\in\{Q,K,V\}$, let $w_c=\|\Delta W_c\|_F^2/\|\Delta W\|_F^2$ denote its share of the total update energy, and let $Q_c\in\mathbb{R}^{d\times r}$ be an orthonormal basis for $\operatorname{col}(U_c)$ obtained by reduced QR decomposition (all evaluated basis slices have full column rank $r$; Appendix~\ref{app:diag_qkv}). The corresponding slice of the joint orthogonal projection $P=UU^\top\Delta W$ is $P_c=U_c(U^\top\Delta W)$. For slices with nonzero update energy, we define the joint reconstruction score and independent-slice retention as
\begin{equation}
\begin{aligned}
 R_c^{\mathrm{joint}\text{-}R^2}
 &= 1-\frac{\|\Delta W_c-P_c\|_F^2}
              {\|\Delta W_c\|_F^2},\\
 R_c^{\mathrm{indep}}
 &= \frac{\|Q_c^\top\Delta W_c\|_F^2}
              {\|\Delta W_c\|_F^2}.
\end{aligned}
\label{eq:qkv_decomp}
\end{equation}
When all three slices have nonzero update energy, the energy-weighted joint reconstruction scores recover whole-matrix retention exactly. Since independent projection minimizes reconstruction error within each slice's column space,
\[
 R_{\mathrm{qkv}}
 = \sum_c w_c R_c^{\mathrm{joint}\text{-}R^2}
 \leq \sum_c w_c R_c^{\mathrm{indep}}
 = R_{\mathrm{unfused}}.
\]

We refer to the non-negative difference $R_{\mathrm{unfused}}-R_{\mathrm{qkv}}$ as the \emph{fusion coupling penalty}. It measures the reconstruction cost of forcing the three components to share a single coordinate matrix instead of fitting each slice independently. Because independent projections provide $3rd$ coordinate degrees of freedom compared with $rd$ for the fused projection, this penalty is a geometric diagnostic, not a performance comparison between parameter-matched adapters. Unlike whole-matrix retention, an individual slice's joint reconstruction score can be negative: since $P_c=U_c\sum_{c'}U_{c'}^\top\Delta W_{c'}$, cross-component terms ($c'\neq c$) can push $P_c$ away from $\Delta W_c$ so that $\|\Delta W_c-P_c\|_F^2>\|\Delta W_c\|_F^2$, yielding a larger reconstruction error than a zero update.

\paragraph{Basis and update energy allocation}
The source bases distribute their energy unevenly across attention components. Measuring the basis energy share of slice $c$ as $\|U_c\|_F^2/r$ (Table~\ref{tab:diag_app_qkv_basis_dw}), Random bases allocate roughly one-third of their energy to each slice, whereas gradient-informed bases vary markedly across attention blocks. On \mbox{C-RADIOv3-B}, the share allocated to $K$ ranges from $5.9\%$ to $9.4\%$ at block~10 but from $41.1\%$ to $57.7\%$ at block~11. On DINOv3 OfficeHome, Second allocates $65.7\%$ of its basis energy to $K$ and only $7.4\%$ to $V$ at block~11.

This initial allocation can also diverge sharply from that of learned updates. On DINOv3 PACS block~11 at the shared learning rate, $Q$ accounts for $70.8\%$ of Standard LoRA update energy but only $12.6\%$ of the Mean basis energy. The component-wise energy profile of the source basis therefore need not match the relative update magnitudes learned by Standard LoRA.

\begin{figure}[pos=!htbp]
\centering
\includegraphics[width=\linewidth]{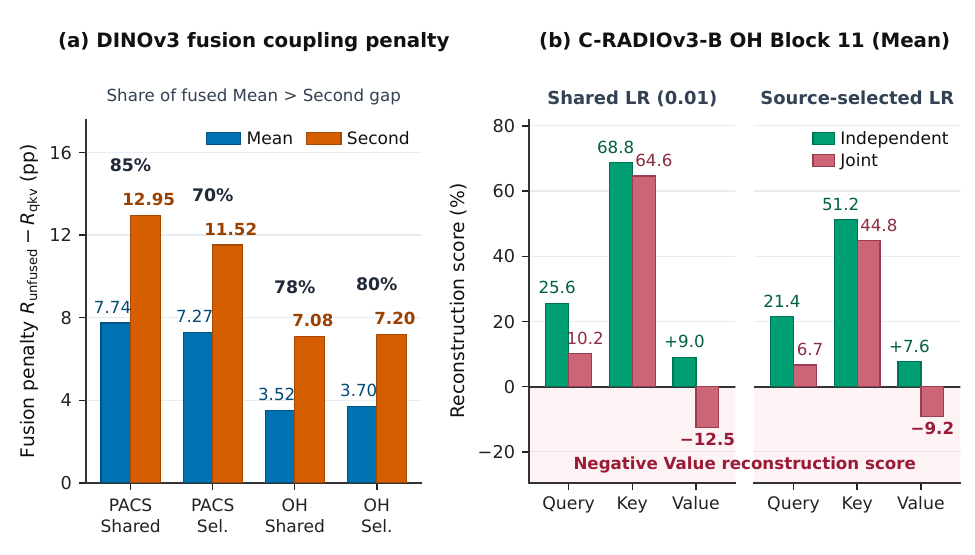}
\caption{Component-level reconstruction of fused QKV updates learned by Standard LoRA in the three-rate comparison (12 runs per condition; Appendix~\ref{app:diag_qkv}). \textbf{(a)} Fusion coupling penalty $R_{\mathrm{unfused}}-R_{\mathrm{qkv}}$ on DINOv3, using equal-matrix aggregation over blocks 10 and 11. Percentage labels indicate the share of the fused Mean--Second retention gap accounted for by differences in their coupling penalties. \textbf{(b)} Independent-slice retention $R_c^{\mathrm{indep}}$ and joint reconstruction scores $R_c^{\mathrm{joint}\text{-}R^2}$ for the Mean basis on \mbox{C-RADIOv3-B} OfficeHome block~11. Negative scores indicate larger slice reconstruction errors than those obtained with a zero update. OH denotes OfficeHome, Shared denotes the shared learning rate of $0.01$, and Sel.\ denotes source-selected learning rates.}
\label{fig:qkv_decomp}
\end{figure}

\paragraph{The effect of sharing QKV coordinates}
The decomposition exposes a substantial difference between Mean and Second that independent-slice retention misses. On DINOv3 at the shared learning rate, their equal-matrix $R_{\mathrm{unfused}}$ values, averaged over blocks 10 and 11, differ by at most $1.03\pp$. Second, however, incurs a much larger fusion coupling penalty, reaching $19.42\pp$ on PACS block~11. Across both datasets and learning-rate policies, differences in the coupling penalty account for $70\%$--$85\%$ of the fused Mean--Second retention gap under equal-matrix aggregation (Figure~\ref{fig:qkv_decomp}a; Appendix~\ref{app:diag_qkv}). Much of the gap in fused retention thus stems from the cost of coordinate sharing instead of differences in the alignment achievable within individual slices.

The components driving fused retention also vary across backbones: on DINOv3, $V$ (together with $Q$ on PACS) accounts for much of the retained update energy, whereas $Q$ and $K$ dominate on \mbox{C-RADIOv3-B}. A particularly clear example of the resulting coordinate-sharing cost occurs on \mbox{C-RADIOv3-B} OfficeHome block~11. For the Mean basis, the Value joint reconstruction score turns negative at both the shared learning rate ($-12.5\%$) and source-selected rates ($-9.2\%$), despite positive independent Value retention ($9.0\%$ and $7.6\%$; Figure~\ref{fig:qkv_decomp}b). The joint projection can therefore retain substantial energy in dominant attention components while reconstructing another component less accurately than a zero update.

Whole-matrix retention alone therefore gives an incomplete picture of fused attention updates. Component-level decomposition separates the alignment available within each slice from the distortion imposed by shared coordinates; because this analysis evaluates post-hoc reconstruction, whether separately parameterized QKV adapters translate lower coupling penalties into better downstream transfer remains to be tested.

\FloatBarrier
\section{Discussion, Limitations, and Conclusion}
\label{sec:discussion}

\subsection{Discussion}

\paragraph{Evaluating gradient-informed subspaces}
A shared nominal learning rate need not produce comparable weight-update magnitudes across adaptation methods. This distinction is particularly relevant to fixed-subspace adaptation, where the projected gradient determines the magnitude of a plain SGD step for a given learning rate and adapter scaling. Comparisons between subspace construction methods should therefore use method-specific learning-rate searches based on source validation, complemented by update-norm measurements during training instead of relying solely on gradients collected at basis construction.

When several candidate learning rates achieve nearly identical source-validation accuracy, reporting target performance across those candidates exposes sensitivity to the selection rule without using target data for tuning. The residual gains on OfficeHome Art under AdamW and shared classifier initialization also motivate studying subspace selection and optimization jointly rather than treating them as independent design choices.

\paragraph{Implications for domain generalization}
Improved accuracy on unseen domains does not necessarily indicate a benefit specific to domain shift: the same method may also improve adaptation within the source domains. Paired IID and OOD evaluations provide complementary information about these gains, although their difference depends on the baseline accuracies and optimization settings. As the Photo and Location~38 results illustrate, a smaller discrepancy between IID and OOD gains can accompany either improved or degraded transfer. Reporting absolute accuracies alongside relative gains on both test sets is therefore essential when assessing domain generalization.

\paragraph{Attention projections and subspace selection}
Alignment between a fixed subspace and learned weight updates characterizes reconstruction properties, not downstream transfer utility. For fused QKV projections, whole-matrix retention can also conceal poor reconstruction of individual attention components. Our decomposition separates the retention achievable within each component from the reconstruction cost of sharing coordinates, motivating component-aware subspace construction and comparisons between fused and separate QKV adapters under matched trainable parameter budgets.

\paragraph{Differences across backbones}
The contrasting results on DINOv3 and \mbox{C-RADIOv3-B} show that the utility of gradient-informed subspaces cannot be assessed independently of the backbone and adaptation setting. When frozen-feature quality, relative adapter capacity, or optimization dynamics dominate accuracy, the choice of gradient statistic can have little effect on transfer. Systematically varying these factors would help clarify the regimes in which gradient-informed subspaces offer reliable gains.

\subsection{Limitations}

\paragraph{Optimization and model selection}
Our main experiments use SGD with zero weight decay and a fixed classifier learning rate of $0.01$. Varying the adapter learning rate therefore changes both the scale of adapter updates and the adapter-to-classifier learning-rate ratio. Even after the conditional extension, 10 of 32 selection groups choose the upper endpoint of $0.3$, and the higher-rate search on DINOv3 PACS brackets an interior source-validation peak for Random on only one of the four targets. The reported performance differences remain conditional on the evaluated search ranges and selection rules.

The update-norm measurements and alternative-optimizer experiments do not isolate subspace direction from update magnitude; experiments that explicitly control weight-update norms would provide a more direct test of their respective roles. The AdamW and LP-FT experiments are exploratory follow-ups restricted to OfficeHome Art, the target with the largest residual gain within OfficeHome, and both methods select the upper endpoint of the two-rate AdamW search ($3\times10^{-4}$). Likewise, the NLL-based learning-rate comparisons retain accuracy-selected checkpoints instead of jointly changing the learning-rate and checkpoint-selection criteria.

\paragraph{Scope of the empirical evaluation}
We evaluate two pretrained vision backbones, primarily adapting attention projections in their final two blocks with rank-8 adapters. Basis construction uses a fixed three-epoch linear-probe budget, which may correspond to different stages of probe convergence across datasets and backbones. The effects of probe budget, adaptation depth, and rank sensitivity under tuned random baselines remain to be established (fixed-LR rank and factor-trainability ablations, along with parameter accounting and split details, appear in Appendices~\ref{app:historical} and~\ref{app:impl_resources}).

The paired IID/OOD experiments are restricted to DINOv3, and the follow-up learning-rate analysis varies Random's rate while keeping Mean fixed. A systematic paired comparison with method-specific learning-rate selection for both methods would clarify how these IID--OOD contrasts behave under broader selection policies. Update-norm and computational profiling are limited to seed~0 on two targets, the class-level logit analysis focuses on TerraIncognita Location~38, and we do not measure inference latency.

\paragraph{Interpretation of weight-space geometry}
Our geometric analyses examine adapter updates rather than the full adapted model, excluding classifier updates and functional differences between models. The directed retention analysis also lacks a spectral-weighted initial reference, limiting conclusions about how cross-subspace alignment develops during training.

In the QKV decomposition, independent-slice reconstruction allows more coordinate degrees of freedom than joint reconstruction. Its lower reconstruction error therefore does not establish an advantage for separate QKV adapters under matched trainable parameter budgets; testing whether lower coupling penalties translate into better transfer requires separately trained adapters.

\paragraph{Statistical limitations}
The experiments use three training seeds and a finite set of benchmark target domains. As discussed in Section~\ref{sec:framework_stats}, overlapping source training sets across leave-one-domain-out folds make the resulting target evaluations dependent. The reported variability summaries therefore describe the evaluated seeds and domains as opposed to uncertainty over a broader population of domains.

More broadly, while fixed-output adapters optimize fewer adapter variables, explicit basis storage and gradient-extraction passes offset these savings and do not guarantee lower energy use or reliable accuracy under arbitrary real-world shifts; benchmark accuracy should not be treated as a safety guarantee.

\subsection{Conclusion}

We examined when gradient-informed output subspaces improve low-rank adaptation under visual domain shift. Their advantage over random subspaces depends strongly on learning-rate selection and the pretrained backbone. Wider learning-rate searches narrow the observed gains, though positive differences remain on DINOv3 and persist under AdamW and shared linear-probe initialization on OfficeHome Art. In paired IID/OOD evaluations on DINOv3, these gains are not consistently larger on held-out domains than within the source domains.

Source-gradient subspaces capture substantially more of the weight updates learned by Standard LoRA than random or pretrained-weight subspaces, yet higher retention does not guarantee larger transfer gains. Our component-level analysis further shows that sharing coordinates across fused QKV projections can conceal poor reconstruction of individual attention components.

Overall, these findings motivate evaluating subspace construction jointly with its optimization settings, separating general adaptation gains from those under domain shift, and interpreting weight-space alignment alongside downstream transfer performance.

\section*{Funding}
This research did not receive any specific grant from funding agencies in the public, commercial, or not-for-profit sectors.

\section*{Data and code availability}
Implementation code, configuration files, environment requirements, and instructions for reproducing the main experiments on PACS and OfficeHome are publicly available at \href{https://github.com/smin-hwang/fixed-subspace-adaptation}{\nolinkurl{https://github.com/smin-hwang/fixed-subspace-adaptation}}. Training details, dataset split procedures, and pretrained model revisions are provided in Appendix~\ref{app:impl_resources} (Sections~\ref{app:protocol} and~\ref{app:provenance_limits}). The datasets (PACS, OfficeHome, TerraIncognita, and VLCS) and pretrained models (DINOv3 ViT-S/16 and \mbox{C-RADIOv3-B}) must be obtained separately from their original providers.

\bibliographystyle{cas-model2-names}
\bibliography{references}

\clearpage
\appendix
\makeatletter
\counterwithout{table}{section}
\counterwithout{figure}{section}
\counterwithout{equation}{section}
\setcounter{table}{0}
\setcounter{figure}{0}
\setcounter{equation}{0}
\renewcommand{\thesection}{\Alph{section}}
\renewcommand{\thesubsection}{\Alph{section}.\arabic{subsection}}
\renewcommand{\thetable}{S\arabic{table}}
\renewcommand{\thefigure}{S\arabic{figure}}
\renewcommand{\theequation}{S\arabic{equation}}
\renewcommand{\theHsection}{app.\Alph{section}}
\renewcommand{\theHsubsection}{app.\Alph{section}.\arabic{subsection}}
\renewcommand{\theHtable}{S\arabic{table}}
\renewcommand{\theHfigure}{S\arabic{figure}}
\renewcommand{\theHequation}{S\arabic{equation}}
\makeatother

\section{Learning-Rate Selection and Sensitivity}
\label{app:p1b}

\subsection{Three-rate comparison}
\label{app:study2a}

\begin{figure}[pos=!htbp]
\centering
\includegraphics[width=\linewidth]{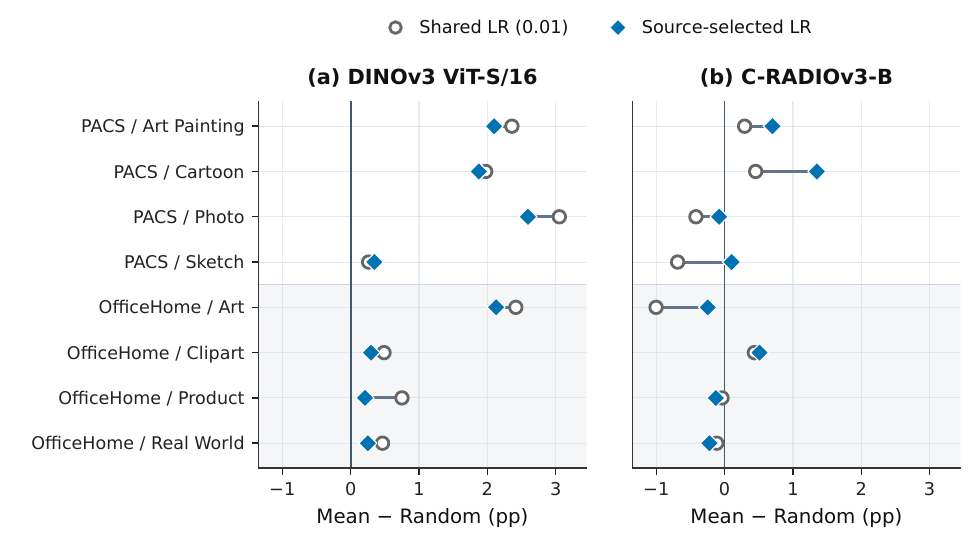}
\caption{Mean--Random target accuracy differences at a shared learning rate of $0.01$ (hollow circles) and under source-based selection over $\{0.003,0.01,0.03\}$ (filled diamonds). Each point averages three paired seeds for one target domain. Segments connect the two learning-rate policies, and both backbone panels share the same horizontal scale.}
\label{fig:p1btargets}
\end{figure}

The three-rate comparison evaluates five adaptation methods at learning rates $\{0.003, 0.01, 0.03\}$ on DINOv3 and \mbox{C-RADIOv3-B} across PACS and OfficeHome, with four held-out targets per dataset and three seeds per configuration. Tables~\ref{tab:p1beffects}--\ref{tab:p1bgrid} report the results from all 720 training runs and 80 selection groups, including dataset-level accuracy differences, selected learning rates, and projected-gradient statistics. Figure~\ref{fig:p1btargets} and Table~\ref{tab:study2b_targets} provide the corresponding per-target Mean--Random differences.

\begin{table}[pos=!htbp]
\centering
\caption{Three-rate comparison contrasts (pp). LOTO gives the range of four target-omission means; SD is the sample SD of three paired seed-level dataset macros.}
\label{tab:p1beffects}
\small
\setlength{\tabcolsep}{5pt}
\begin{tabular}{llllrrr}
\toprule
Backbone & Dataset & Policy & Contrast & Effect & LOTO range & Seed SD \\
\midrule
DINOv3 & PACS & Shared & Mean--Random & $+1.913$ & $[+1.533, +2.464]$ & 0.513 \\
DINOv3 & PACS & Shared & Mean--Second & $-0.025$ & $[-0.131, +0.164]$ & 0.251 \\
DINOv3 & PACS & Selected & Mean--Random & $+1.730$ & $[+1.442, +2.191]$ & 0.563 \\
DINOv3 & PACS & Selected & Mean--Second & $+0.058$ & $[+0.002, +0.089]$ & 0.727 \\
DINOv3 & OfficeHome & Shared & Mean--Random & $+1.031$ & $[+0.569, +1.219]$ & 0.310 \\
DINOv3 & OfficeHome & Shared & Mean--Second & $+0.089$ & $[+0.021, +0.171]$ & 0.040 \\
DINOv3 & OfficeHome & Selected & Mean--Random & $+0.722$ & $[+0.254, +0.893]$ & 0.246 \\
DINOv3 & OfficeHome & Selected & Mean--Second & $+0.089$ & $[+0.021, +0.171]$ & 0.040 \\
C-RADIOv3-B & PACS & Shared & Mean--Random & $-0.090$ & $[-0.271, +0.110]$ & 0.282 \\
C-RADIOv3-B & PACS & Shared & Mean--Second & $-0.033$ & $[-0.186, +0.154]$ & 0.513 \\
C-RADIOv3-B & PACS & Selected & Mean--Random & $+0.518$ & $[+0.241, +0.718]$ & 0.577 \\
C-RADIOv3-B & PACS & Selected & Mean--Second & $+0.035$ & $[-0.039, +0.073]$ & 0.391 \\
C-RADIOv3-B & OfficeHome & Shared & Mean--Random & $-0.180$ & $[-0.385, +0.094]$ & 0.180 \\
C-RADIOv3-B & OfficeHome & Shared & Mean--Second & $+0.035$ & $[-0.109, +0.146]$ & 0.580 \\
C-RADIOv3-B & OfficeHome & Selected & Mean--Random & $-0.021$ & $[-0.199, +0.054]$ & 0.150 \\
C-RADIOv3-B & OfficeHome & Selected & Mean--Second & $+0.051$ & $[-0.011, +0.173]$ & 0.404 \\
\bottomrule
\end{tabular}
\end{table}

\begin{table}[pos=!htbp]
\centering
\caption{Three-rate comparison source-selected LR frequencies. Each method has 16 backbone--dataset--target groups. The upper boundary 0.03 is selected in 43/80 groups (53.75\%).}
\label{tab:p1bselection}
\small
\setlength{\tabcolsep}{5pt}
\begin{tabular}{lrrr}
\toprule
Method & 0.003 & 0.01 & 0.03 \\
\midrule
Standard & 1 & 5 & 10 \\
Random & 1 & 2 & 13 \\
PiCa & 1 & 4 & 11 \\
Mean & 6 & 6 & 4 \\
Second & 5 & 6 & 5 \\
Total & 14 & 23 & 43 \\
\bottomrule
\end{tabular}
\end{table}

\begin{table}[pos=!htbp]
\centering
\caption{Probe-conditioned initial projected-gradient statistics across the 48 target--seed source splits of the two-backbone learning-rate experiments (4 adapted matrices per split). Energy capture is the fraction of minibatch gradient energy $\operatorname{tr}(U^\top C_S U)/\operatorname{tr}(C_S)$ under the frozen three-epoch source probe; RMS norm ratio averages per-layer $\sqrt{\operatorname{tr}(U_{\mathrm{Mean}}^\top C_S U_{\mathrm{Mean}})/\operatorname{tr}(U_{\mathrm{Random}}^\top C_S U_{\mathrm{Random}})}$ across layers and 12 target/seed splits. These are construction-time statistics, not measured training-time step norms (measured fresh-head training trajectories appear in Table~\ref{tab:directional_controls} and Appendix~\ref{app:diag_scale}).}
\label{tab:probe_rms}
\footnotesize
\setlength{\tabcolsep}{3.5pt}
\begin{tabular}{llrrr}
\toprule
Backbone & Dataset & Mean capture (\%) & Random capture (\%) & Probe RMS ratio (Mean/Random) \\
\midrule
DINOv3 & PACS & 61.92 & 1.36 & $7.16\times$ \\
DINOv3 & OfficeHome & 34.46 & 1.38 & $5.74\times$ \\
C-RADIOv3-B & PACS & 77.47 & 0.70 & $11.70\times$ \\
C-RADIOv3-B & OfficeHome & 39.48 & 0.66 & $8.58\times$ \\
\bottomrule
\end{tabular}
\end{table}

\begin{table}[pos=!htbp]
\centering
\caption{Three-rate comparison source-selected target accuracies (\%) with the group-selected adapter LR in parentheses, averaged over three seeds across all 80 backbone/dataset/target/method groups. Exact ties at \mbox{C-RADIOv3-B} PACS Art Painting (Standard) and Sketch (Random) between 0.01 and 0.03 break to 0.01 under the fixed tie rule.}
\label{tab:p1btargets}
\scriptsize
\setlength{\tabcolsep}{3.5pt}
\resizebox{\textwidth}{!}{%
\begin{tabular}{lllrrrrr}
\toprule
Backbone & Dataset & Target & Standard & Random & PiCa & Mean & Second \\
\midrule
DINOv3 & PACS & art\_painting & 97.070 (0.03) & 94.906 (0.03) & 96.696 (0.03) & 97.005 (0.03) & 96.777 (0.03) \\
DINOv3 & PACS & cartoon & 93.402 (0.03) & 90.941 (0.03) & 93.259 (0.03) & 92.819 (0.01) & 92.819 (0.01) \\
DINOv3 & PACS & photo & 99.521 (0.03) & 96.707 (0.03) & 99.082 (0.03) & 99.301 (0.03) & 99.261 (0.03) \\
DINOv3 & PACS & sketch & 87.503 (0.03) & 86.451 (0.01) & 87.597 (0.03) & 86.799 (0.03) & 86.833 (0.03) \\
DINOv3 & OfficeHome & Art & 79.495 (0.01) & 78.313 (0.03) & 78.973 (0.03) & 80.442 (0.01) & 80.236 (0.01) \\
DINOv3 & OfficeHome & Clipart & 64.162 (0.01) & 63.169 (0.03) & 63.719 (0.03) & 63.467 (0.01) & 63.452 (0.01) \\
DINOv3 & OfficeHome & Product & 83.127 (0.01) & 82.744 (0.03) & 82.676 (0.03) & 82.954 (0.01) & 83.112 (0.01) \\
DINOv3 & OfficeHome & Real World & 85.701 (0.03) & 86.045 (0.03) & 86.413 (0.03) & 86.298 (0.01) & 86.007 (0.01) \\
C-RADIOv3-B & PACS & art\_painting & 95.736 (0.01) & 95.199 (0.03) & 96.777 (0.03) & 95.898 (0.003) & 95.980 (0.03) \\
C-RADIOv3-B & PACS & cartoon & 97.867 (0.03) & 96.758 (0.03) & 98.009 (0.03) & 98.109 (0.003) & 97.853 (0.003) \\
C-RADIOv3-B & PACS & photo & 99.441 (0.03) & 99.721 (0.03) & 99.581 (0.03) & 99.641 (0.003) & 99.601 (0.003) \\
C-RADIOv3-B & PACS & sketch & 93.120 (0.01) & 92.865 (0.01) & 93.671 (0.01) & 92.967 (0.003) & 93.043 (0.003) \\
C-RADIOv3-B & OfficeHome & Art & 85.867 (0.03) & 85.551 (0.003) & 85.757 (0.003) & 85.304 (0.003) & 85.620 (0.003) \\
C-RADIOv3-B & OfficeHome & Clipart & 81.321 (0.03) & 81.069 (0.03) & 81.321 (0.01) & 81.581 (0.03) & 81.344 (0.03) \\
C-RADIOv3-B & OfficeHome & Product & 92.821 (0.003) & 92.874 (0.03) & 92.686 (0.01) & 92.746 (0.01) & 92.664 (0.01) \\
C-RADIOv3-B & OfficeHome & Real World & 91.906 (0.03) & 91.875 (0.03) & 91.692 (0.01) & 91.653 (0.003) & 91.454 (0.003) \\
\bottomrule
\end{tabular}}
\end{table}

\begin{table}[pos=!htbp]
\centering
\caption{Three-rate comparison target accuracies (\%) for each tested LR, averaging seeds within equally weighted targets. These curves summarize the 720-run grid; LR selection uses source validation.}
\label{tab:p1bgrid}
\small
\setlength{\tabcolsep}{5pt}
\begin{tabular}{lllrrr}
\toprule
Backbone & Dataset & Method & 0.003 & 0.01 & 0.03 \\
\midrule
DINOv3 & PACS & Standard & 92.044 & 93.614 & 94.374 \\
DINOv3 & PACS & Random & 91.729 & 91.933 & 92.215 \\
DINOv3 & PACS & PiCa & 92.504 & 93.414 & 94.158 \\
DINOv3 & PACS & Mean & 93.376 & 93.846 & 93.985 \\
DINOv3 & PACS & Second & 93.657 & 93.871 & 93.851 \\
DINOv3 & OfficeHome & Standard & 77.974 & 78.249 & 77.607 \\
DINOv3 & OfficeHome & Random & 76.978 & 77.259 & 77.568 \\
DINOv3 & OfficeHome & PiCa & 77.593 & 77.983 & 77.945 \\
DINOv3 & OfficeHome & Mean & 78.146 & 78.290 & 78.033 \\
DINOv3 & OfficeHome & Second & 78.107 & 78.202 & 77.576 \\
C-RADIOv3-B & PACS & Standard & 95.952 & 96.485 & 96.646 \\
C-RADIOv3-B & PACS & Random & 96.130 & 96.325 & 96.250 \\
C-RADIOv3-B & PACS & PiCa & 96.309 & 96.808 & 96.738 \\
C-RADIOv3-B & PACS & Mean & 96.654 & 96.236 & 95.832 \\
C-RADIOv3-B & PACS & Second & 96.615 & 96.269 & 95.823 \\
C-RADIOv3-B & OfficeHome & Standard & 87.563 & 87.772 & 87.877 \\
C-RADIOv3-B & OfficeHome & Random & 87.691 & 87.767 & 87.791 \\
C-RADIOv3-B & OfficeHome & PiCa & 87.896 & 87.905 & 88.201 \\
C-RADIOv3-B & OfficeHome & Mean & 87.647 & 87.587 & 87.506 \\
C-RADIOv3-B & OfficeHome & Second & 87.974 & 87.552 & 87.377 \\
\bottomrule
\end{tabular}
\end{table}

\paragraph{Sensitivity to training seeds}
We repeat learning-rate selection using two of the three seeds and evaluate the omitted seed at the reselected rate. The selected rate changes in 37 of 240 leave-one-seed-out (LOSO) comparisons, affecting 32 of 80 selection groups. The resulting Mean--Random differences are $+1.730\pp$ on DINOv3 PACS, $+0.824\pp$ on DINOv3 OfficeHome, $+0.423\pp$ on \mbox{C-RADIOv3-B} PACS, and $-0.013\pp$ on \mbox{C-RADIOv3-B} OfficeHome. Their signs agree with those obtained using all three seeds for selection.

\FloatBarrier
\subsection{Extended learning-rate search}
\label{app:study2b}

\paragraph{Search procedure}
We extend the learning-rate search for Mean and Random while retaining the data splits, source bases, initializations, and domain-balanced sampling schedules from the three-rate comparison. The five-rate grid $\{0.001,0.003,0.01,0.03,0.1\}$ covers all 32 Mean and Random selection groups, reusing 288 runs and adding 192 runs at the two new rates. One of the additional runs (Mean on \mbox{C-RADIOv3-B} PACS Cartoon, seed~0, learning rate $0.1$) produces a non-finite training loss. The run is not repeated, and the corresponding learning rate is excluded from three-seed selection for that group.

\begin{figure}[pos=!htbp]
\centering
\includegraphics[width=\linewidth]{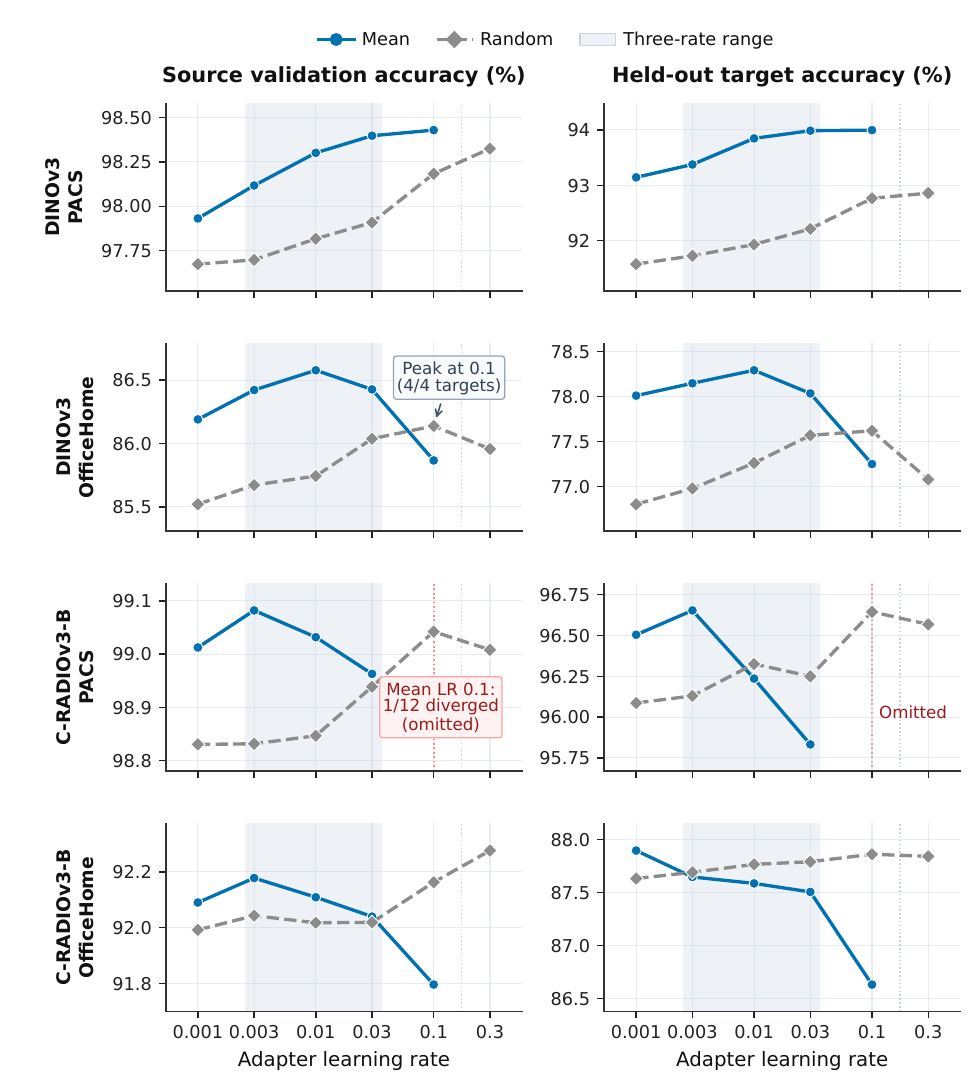}
\caption{Source-validation accuracy (left) and held-out target accuracy (right) across the extended learning-rate range, averaged over complete sets of four targets and three seeds. Random is shown over $0.001$--$0.3$ and Mean over $0.001$--$0.1$. The incomplete \mbox{C-RADIOv3-B} PACS Mean result at $0.1$ is omitted from both columns without interpolation because one of 12 runs diverged. The conditional endpoint $0.0003$ and the partially evaluated Mean endpoint $0.3$ are not shown. Shading marks the three-rate range.}
\label{fig:study2b_source_target}
\end{figure}

Following the $0.1\pp$ source-validation criterion in Section~\ref{sec:design}, we evaluate $0.0003$ in seven lower-boundary groups (21 runs) and $0.3$ in 20 upper-boundary groups (60 runs). All 81 endpoint runs complete without divergence. The extended search thus comprises 561 runs, including 288 reused runs, with 560 valid results and one numerical failure. Learning-rate and checkpoint selection use source validation rather than target accuracy. Tables~\ref{tab:study2b_random_01_03}--\ref{tab:study2b_boundaries} and Figure~\ref{fig:study2b_source_target} report the source-validation trajectories, fixed-rate target accuracies, per-target contrasts, and remaining boundary selections.

\paragraph{Sensitivity to training seeds}
Across the 32 Mean and Random groups, two-seed LOSO selection changes the selected rate in 15 of 96 comparisons on the three-rate grid (12 of 32 groups), 20 of 96 on the five-rate grid (14 groups), and 27 of 96 on the conditionally extended grid (20 groups). Evaluating the omitted seeds at the reselected rates on the conditionally extended grid gives:
\begin{itemize}
    \item DINOv3 PACS: $+0.771\pp$ (2 changed selections).
    \item DINOv3 OfficeHome: $+0.759\pp$ (5 changed selections).
    \item \mbox{C-RADIOv3-B} PACS: $+0.028\pp$ (10 changed selections; $-0.043\pp$ on the five-rate grid).
    \item \mbox{C-RADIOv3-B} OfficeHome: $-0.258\pp$ (10 changed selections).
\end{itemize}
Table~\ref{tab:study2b_summary} summarizes these results. The conditional endpoints were determined using all three seeds, so the LOSO analysis measures selection sensitivity within the evaluated grid rather than repeating the entire endpoint-extension procedure independently for each omitted seed.

\paragraph{Variation across training seeds and search boundaries}
Using the rates selected from all three seeds on the conditionally extended grid, the seed-level four-target Mean--Random averages span $[+0.614,+1.014]\pp$ (SD $0.228\pp$) on DINOv3 PACS, $[+0.501,+0.782]\pp$ (SD $0.150\pp$) on DINOv3 OfficeHome, $[-0.361,+0.219]\pp$ (SD $0.303\pp$) on \mbox{C-RADIOv3-B} PACS, and $[-0.428,+0.062]\pp$ (SD $0.247\pp$) on \mbox{C-RADIOv3-B} OfficeHome. The differences are positive in all three seed-level averages on DINOv3 but vary in sign on \mbox{C-RADIOv3-B}.

None of the 32 groups selects the lower endpoint of $0.0003$, although four remain within $0.1\pp$ of the group-best source-validation accuracy at this endpoint. At the upper endpoint of $0.3$, ten groups select this rate and thirteen remain within $0.1\pp$ of their respective best values (Table~\ref{tab:study2b_boundaries}). The extended search therefore leaves some validation peaks unbracketed.

\begin{table}[pos=!htbp]
\centering
\caption{Complete Random fixed-LR transition from $0.1$ to $0.3$ in the conditional endpoint extension (16/16 Random target groups valid, zero new divergences). Each macro averages 4 equally weighted targets $\times$ 3 seeds (12 runs). A group is counted as a bracketed $0.1$ peak when $0.1$ is the source winner and $0.3$ falls more than $0.1\pp$ below it.}
\label{tab:study2b_random_01_03}
\scriptsize
\setlength{\tabcolsep}{4pt}
\resizebox{\textwidth}{!}{%
\begin{tabular}{llcccc}
\toprule
Backbone & Dataset & Source $0.1 \to 0.3$ ($\Delta$\,pp) & Target $0.1 \to 0.3$ ($\Delta$\,pp) & Sel.\ 0.3 & 0.1 Bracketed \\
\midrule
DINOv3 & PACS & $98.182 \to 98.324$ ($+0.142$) & $92.766 \to 92.859$ ($+0.093$) & 4/4 & 0/4 \\
DINOv3 & OfficeHome & $86.139 \to 85.957$ ($-0.182$) & $77.618 \to 77.077$ ($-0.541$) & 0/4 & 4/4 \\
C-RADIOv3-B & PACS & $99.042 \to 99.008$ ($-0.034$) & $96.645 \to 96.568$ ($-0.076$) & 1/4 & 1/4 \\
C-RADIOv3-B & OfficeHome & $92.163 \to 92.276$ ($+0.113$) & $87.862 \to 87.842$ ($-0.021$) & 4/4 & 0/4 \\
\bottomrule
\end{tabular}}
\end{table}

\begin{table}[pos=!htbp]
\centering
\caption{Extended learning-rate search (five-rate search and conditional endpoint extension) source-only LR selection across all 32 backbone/dataset/target/method groups. Entries report three-seed mean source-validation accuracy (\%) at each tested LR; \textbf{bold} marks the conditionally extended seven-rate source winner; --- denotes unexecuted conditional endpoints ($0.0003$ tested in 7/32 groups, $0.3$ tested in 20/32 groups); \emph{Inelig.} marks \mbox{C-RADIOv3-B} PACS Cartoon Mean at LR~$0.1$ due to seed~0 non-finite source loss. Flags mark remaining endpoint plateaus within $0.1\pp$ of the group best after the conditional endpoint extension (L: lower $0.0003$, 4/32 groups; U: upper $0.3$, 13/32 groups).}
\label{tab:study2b_source_sel}
\scriptsize
\setlength{\tabcolsep}{2.6pt}
\resizebox{\textwidth}{!}{%
\begin{tabular}{llllrrrrrrrcccc}
\toprule
Backbone & Dataset & Target & Method & 0.0003 & 0.001 & 0.003 & 0.01 & 0.03 & 0.1 & 0.3 & 3-LR & 5-LR & 7-LR & Flag \\
\midrule
DINOv3 & PACS & art\_painting & Mean & --- & 97.761 & 97.946 & 98.116 & 98.347 & 98.310 & \textbf{98.358} & 0.03 & 0.03 & 0.3 & U \\
DINOv3 & PACS & art\_painting & Random & --- & 97.449 & 97.445 & 97.572 & 97.790 & 98.112 & \textbf{98.221} & 0.03 & 0.1 & 0.3 & U \\
DINOv3 & PACS & cartoon & Mean & --- & 97.623 & 97.870 & 98.081 & 98.006 & \textbf{98.187} & 98.056 & 0.01 & 0.1 & 0.1 & -- \\
DINOv3 & PACS & cartoon & Random & --- & 97.525 & 97.540 & 97.636 & 97.691 & 97.935 & \textbf{98.129} & 0.03 & 0.1 & 0.3 & U \\
DINOv3 & PACS & photo & Mean & --- & 97.541 & 97.725 & 97.909 & \textbf{98.016} & 97.901 & --- & 0.03 & 0.03 & 0.03 & -- \\
DINOv3 & PACS & photo & Random & --- & 97.198 & 97.239 & 97.319 & 97.479 & 97.802 & \textbf{97.853} & 0.03 & 0.1 & 0.3 & U \\
DINOv3 & PACS & sketch & Mean & --- & 98.801 & 98.926 & 99.095 & 99.216 & \textbf{99.313} & 99.218 & 0.03 & 0.1 & 0.1 & U \\
DINOv3 & PACS & sketch & Random & --- & 98.527 & 98.572 & 98.743 & 98.676 & 98.881 & \textbf{99.093} & 0.01 & 0.1 & 0.3 & U \\
DINOv3 & OfficeHome & Art & Mean & --- & 87.720 & 87.884 & \textbf{88.098} & 88.060 & 87.594 & --- & 0.01 & 0.01 & 0.01 & -- \\
DINOv3 & OfficeHome & Art & Random & --- & 87.291 & 87.290 & 87.404 & 87.467 & \textbf{87.541} & 87.264 & 0.03 & 0.1 & 0.1 & -- \\
DINOv3 & OfficeHome & Clipart & Mean & --- & 89.203 & 89.486 & \textbf{89.523} & 89.377 & 88.788 & --- & 0.01 & 0.01 & 0.01 & -- \\
DINOv3 & OfficeHome & Clipart & Random & --- & 88.442 & 88.636 & 88.654 & 89.021 & \textbf{89.151} & 89.049 & 0.03 & 0.1 & 0.1 & -- \\
DINOv3 & OfficeHome & Product & Mean & --- & 83.570 & 83.657 & \textbf{83.880} & 83.679 & 82.967 & --- & 0.01 & 0.01 & 0.01 & -- \\
DINOv3 & OfficeHome & Product & Random & --- & 82.969 & 83.213 & 83.275 & 83.669 & \textbf{83.865} & 83.753 & 0.03 & 0.1 & 0.1 & -- \\
DINOv3 & OfficeHome & Real World & Mean & --- & 84.269 & 84.662 & \textbf{84.812} & 84.593 & 84.119 & --- & 0.01 & 0.01 & 0.01 & -- \\
DINOv3 & OfficeHome & Real World & Random & --- & 83.382 & 83.549 & 83.641 & 83.994 & \textbf{83.998} & 83.762 & 0.03 & 0.1 & 0.1 & -- \\
C-RADIOv3-B & PACS & art\_painting & Mean & 98.883 & \textbf{99.034} & 99.020 & 98.995 & 98.929 & 98.707 & --- & 0.003 & 0.001 & 0.001 & -- \\
C-RADIOv3-B & PACS & art\_painting & Random & --- & 98.722 & 98.779 & 98.736 & 98.854 & \textbf{98.991} & 98.963 & 0.03 & 0.1 & 0.1 & U \\
C-RADIOv3-B & PACS & cartoon & Mean & 98.768 & 98.770 & \textbf{98.828} & 98.766 & 98.698 & \emph{Inelig.} & --- & 0.003 & 0.003 & 0.003 & L \\
C-RADIOv3-B & PACS & cartoon & Random & --- & 98.545 & 98.517 & 98.573 & 98.671 & 98.728 & \textbf{98.744} & 0.03 & 0.1 & 0.3 & U \\
C-RADIOv3-B & PACS & photo & Mean & --- & 98.537 & \textbf{98.769} & 98.768 & 98.572 & 98.467 & --- & 0.003 & 0.003 & 0.003 & -- \\
C-RADIOv3-B & PACS & photo & Random & --- & 98.396 & 98.373 & 98.345 & 98.497 & \textbf{98.751} & 98.644 & 0.03 & 0.1 & 0.1 & -- \\
C-RADIOv3-B & PACS & sketch & Mean & 99.709 & 99.709 & \textbf{99.712} & 99.597 & 99.652 & 99.438 & --- & 0.003 & 0.003 & 0.003 & L \\
C-RADIOv3-B & PACS & sketch & Random & 99.658 & 99.658 & 99.658 & \textbf{99.732} & 99.732 & 99.699 & 99.682 & 0.01 & 0.01 & 0.01 & L,U \\
C-RADIOv3-B & OfficeHome & Art & Mean & 93.063 & \textbf{93.341} & 93.328 & 93.074 & 92.926 & 92.822 & --- & 0.003 & 0.001 & 0.001 & -- \\
C-RADIOv3-B & OfficeHome & Art & Random & --- & 93.264 & 93.289 & 93.188 & 93.051 & 93.391 & \textbf{93.439} & 0.003 & 0.1 & 0.3 & U \\
C-RADIOv3-B & OfficeHome & Clipart & Mean & 93.452 & 93.469 & 93.485 & 93.508 & 93.544 & \textbf{93.551} & 92.651 & 0.03 & 0.1 & 0.1 & L \\
C-RADIOv3-B & OfficeHome & Clipart & Random & --- & 93.196 & 93.232 & 93.278 & 93.350 & 93.680 & \textbf{93.809} & 0.03 & 0.1 & 0.3 & U \\
C-RADIOv3-B & OfficeHome & Product & Mean & --- & 90.282 & 90.349 & \textbf{90.646} & 90.565 & 90.165 & --- & 0.01 & 0.01 & 0.01 & -- \\
C-RADIOv3-B & OfficeHome & Product & Random & --- & 90.293 & 90.438 & 90.424 & 90.455 & 90.407 & \textbf{90.488} & 0.03 & 0.03 & 0.3 & U \\
C-RADIOv3-B & OfficeHome & Real World & Mean & --- & 91.268 & \textbf{91.549} & 91.207 & 91.125 & 90.647 & --- & 0.003 & 0.003 & 0.003 & -- \\
C-RADIOv3-B & OfficeHome & Real World & Random & 91.239 & 91.216 & 91.213 & 91.180 & 91.221 & 91.173 & \textbf{91.368} & 0.03 & 0.03 & 0.3 & U \\
\bottomrule
\end{tabular}}
\end{table}

\begin{table}[pos=!htbp]
\centering
\caption{Extended learning-rate search held-out target accuracy (\%) across fixed adapter LRs for all complete 4-target $\times$ 3-seed (12-run) sets. The conditional endpoint extension completed all 16/16 Random groups at LR~$0.3$ (zero new divergences); conditional LR~$0.0003$ (7/32 groups) and Mean LR~$0.3$ (4/16 Mean groups) were evaluated only on source-flagged targets and are marked --- (never averaged over partial targets). At \mbox{C-RADIOv3-B} PACS Mean LR~$0.1$, one seed diverged (Cartoon seed~0), so the complete 12-run macro is \emph{NA}; the separate 11-run available-pair descriptive contrast is $-1.144$\pp{} (2-seed available Cartoon Mean target mean $95.456\%$) and is not pooled with complete sets.}
\label{tab:study2b_fixed_curves}
\small
\setlength{\tabcolsep}{4.5pt}
\begin{tabular}{lllrrrrrr}
\toprule
Backbone & Dataset & Method & 0.001 & 0.003 & 0.01 & 0.03 & 0.1 & 0.3 \\
\midrule
DINOv3 & PACS & Mean & 93.144 & 93.376 & 93.846 & 93.985 & 93.995 & --- \\
DINOv3 & PACS & Random & 91.579 & 91.729 & 91.933 & 92.215 & 92.766 & 92.859 \\
DINOv3 & OfficeHome & Mean & 78.008 & 78.146 & 78.290 & 78.033 & 77.249 & --- \\
DINOv3 & OfficeHome & Random & 76.802 & 76.978 & 77.259 & 77.568 & 77.618 & 77.077 \\
C-RADIOv3-B & PACS & Mean & 96.504 & 96.654 & 96.236 & 95.832 & \emph{NA} & --- \\
C-RADIOv3-B & PACS & Random & 96.086 & 96.130 & 96.325 & 96.250 & 96.645 & 96.568 \\
C-RADIOv3-B & OfficeHome & Mean & 87.897 & 87.647 & 87.587 & 87.506 & 86.632 & --- \\
C-RADIOv3-B & OfficeHome & Random & 87.632 & 87.691 & 87.767 & 87.791 & 87.862 & 87.842 \\
\bottomrule
\end{tabular}
\end{table}

\begin{table}[pos=!htbp]
\centering
\caption{Per-target held-out accuracy (\%) and Mean--Random differences (pp) across shared learning rate $0.01$ and source-based selection over the three-rate, five-rate, and conditionally extended seven-rate grids, together with the total shift from three-rate to conditionally extended selection. Each entry averages three paired seeds.}
\label{tab:study2b_targets}
\scriptsize
\setlength{\tabcolsep}{3.0pt}
\resizebox{\textwidth}{!}{%
\begin{tabular}{lllrrrrrrr}
\toprule
Backbone & Dataset & Target & Shared 0.01 $\Delta$ & 3-LR $\Delta$ & 5-LR $\Delta$ & Cond.\ 7-LR Mean & Cond.\ 7-LR Random & Cond.\ 7-LR $\Delta$ & Shift (7$-$3) \\
\midrule
DINOv3 & PACS & art\_painting & $+2.360$ & $+2.100$ & $+1.221$ & 95.996 & 95.947 & $+0.049$ & $-2.051$ \\
DINOv3 & PACS & cartoon & $+1.977$ & $+1.877$ & $+0.953$ & 92.591 & 91.724 & $+0.867$ & $-1.010$ \\
DINOv3 & PACS & photo & $+3.054$ & $+2.595$ & $+1.357$ & 99.301 & 98.483 & $+0.818$ & $-1.776$ \\
DINOv3 & PACS & sketch & $+0.263$ & $+0.348$ & $+1.357$ & 87.054 & 85.280 & $+1.773$ & $+1.425$ \\
DINOv3 & OfficeHome & Art & $+2.417$ & $+2.129$ & $+1.978$ & 80.442 & 78.464 & $+1.978$ & $-0.151$ \\
DINOv3 & OfficeHome & Clipart & $+0.489$ & $+0.298$ & $+0.199$ & 63.467 & 63.268 & $+0.199$ & $-0.099$ \\
DINOv3 & OfficeHome & Product & $+0.751$ & $+0.210$ & $+0.398$ & 82.954 & 82.556 & $+0.398$ & $+0.188$ \\
DINOv3 & OfficeHome & Real World & $+0.467$ & $+0.252$ & $+0.115$ & 86.298 & 86.183 & $+0.115$ & $-0.138$ \\
C-RADIOv3-B & PACS & art\_painting & $+0.293$ & $+0.700$ & $-0.277$ & 95.638 & 95.915 & $-0.277$ & $-0.977$ \\
C-RADIOv3-B & PACS & cartoon & $+0.455$ & $+1.351$ & $+0.299$ & 98.109 & 97.952 & $+0.156$ & $-1.195$ \\
C-RADIOv3-B & PACS & photo & $-0.419$ & $-0.080$ & $-0.060$ & 99.641 & 99.701 & $-0.060$ & $+0.020$ \\
C-RADIOv3-B & PACS & sketch & $-0.687$ & $+0.102$ & $+0.102$ & 92.967 & 92.865 & $+0.102$ & $+0.000$ \\
C-RADIOv3-B & OfficeHome & Art & $-1.003$ & $-0.247$ & $+0.041$ & 85.744 & 85.290 & $+0.453$ & $+0.700$ \\
C-RADIOv3-B & OfficeHome & Clipart & $+0.435$ & $+0.512$ & $-0.573$ & 80.565 & 81.405 & $-0.840$ & $-1.352$ \\
C-RADIOv3-B & OfficeHome & Product & $-0.038$ & $-0.128$ & $-0.128$ & 92.746 & 92.551 & $+0.195$ & $+0.323$ \\
C-RADIOv3-B & OfficeHome & Real World & $-0.115$ & $-0.222$ & $-0.222$ & 91.653 & 92.120 & $-0.467$ & $-0.245$ \\
\bottomrule
\end{tabular}}
\end{table}

\begin{table}[pos=!htbp]
\centering
\caption{Extended learning-rate search boundary summary across all 32 groups (4 target groups per row) after the conditional endpoint extension. Selected-LR counts span $\{0.0003, 0.001, 0.003, 0.01, 0.03, 0.1, 0.3\}$. Low/High sel.\ and Low/High plat.\ report remaining endpoint selections ($0.0003$ / $0.3$) and source plateaus (within $0.1\pp$ of group best). Num.\ inelig.\ reflects the single five-rate divergence (\mbox{C-RADIOv3-B} PACS Cartoon Mean at LR~$0.1$).}
\label{tab:study2b_boundaries}
\small
\setlength{\tabcolsep}{4.0pt}
\resizebox{\textwidth}{!}{%
\begin{tabular}{lllcrrrrr}
\toprule
Backbone & Dataset & Method & Cond.\ 7-LR counts (0.0003/0.001/0.003/0.01/0.03/0.1/0.3) & Low sel. & High sel. & Low plat. & High plat. & Num.\ inelig. \\
\midrule
DINOv3 & PACS & Mean & 0 / 0 / 0 / 0 / 1 / 2 / 1 & 0 & 1 & 0 & 2 & 0 \\
DINOv3 & PACS & Random & 0 / 0 / 0 / 0 / 0 / 0 / 4 & 0 & 4 & 0 & 4 & 0 \\
DINOv3 & OfficeHome & Mean & 0 / 0 / 0 / 4 / 0 / 0 / 0 & 0 & 0 & 0 & 0 & 0 \\
DINOv3 & OfficeHome & Random & 0 / 0 / 0 / 0 / 0 / 4 / 0 & 0 & 0 & 0 & 0 & 0 \\
C-RADIOv3-B & PACS & Mean & 0 / 1 / 3 / 0 / 0 / 0 / 0 & 0 & 0 & 2 & 0 & 1 \\
C-RADIOv3-B & PACS & Random & 0 / 0 / 0 / 1 / 0 / 2 / 1 & 0 & 1 & 1 & 3 & 0 \\
C-RADIOv3-B & OfficeHome & Mean & 0 / 1 / 1 / 1 / 0 / 1 / 0 & 0 & 0 & 1 & 0 & 0 \\
C-RADIOv3-B & OfficeHome & Random & 0 / 0 / 0 / 0 / 0 / 0 / 4 & 0 & 4 & 0 & 4 & 0 \\
\midrule
\multicolumn{4}{l}{Total (32 groups)} & 0 & 10 & 4 & 13 & 1 \\
\bottomrule
\end{tabular}}
\end{table}

\FloatBarrier
\subsection{Higher learning rates on DINOv3 PACS}
\label{app:diag_upper_lr}

Table~\ref{tab:diag_app_step1a} reports source-validation and target accuracies for Random at learning rates $\{0.1,0.3,1.0,3.0\}$. The 24 additional runs at $1.0$ and $3.0$ complete without numerical divergence; all four targets satisfy the $0.1\pp$ plateau criterion for evaluating $3.0$.

Extending Random's search to these rates reduces the dataset-level Mean--Random difference from $+0.877\pp$ to $+0.766\pp$, with positive differences on three of the four targets. Art Painting is the only target with a strictly bracketed source-validation peak, at $1.0$. Relative to Random at $0.3$, its target accuracy increases from $95.947\%$ to $96.175\%$, yielding a Mean--Random difference of $-0.179\pp$. Cartoon selects the upper endpoint, while Photo and Sketch remain near source-validation plateaus.

For Mean on Art Painting, the conditional endpoint extension changes the selected rate from $0.03$ to $0.3$. Source-validation accuracy increases by $0.011\pp$ ($98.347\%$ to $98.358\%$), whereas target accuracy decreases from $97.005\%$ to $95.996\%$ (Tables~\ref{tab:p1btargets}, \ref{tab:study2b_source_sel}, and~\ref{tab:study2b_targets}). These trajectories illustrate how nearly equivalent source-validation scores can correspond to different target accuracies.

\begin{table}[pos=!htbp]
\centering
\caption{Higher-rate evaluation on DINOv3 PACS Random (24 follow-up runs extending $\{0.1, 0.3\}$ to $\{1.0, 3.0\}$; three-seed means; all four targets satisfied the plateau rule for evaluating $3.0$). Updated Mean--Random differences (Upd.\ M$-$R) compare against conditionally extended seven-rate Mean.}
\label{tab:diag_app_step1a}
\small
\setlength{\tabcolsep}{2.5pt}
\resizebox{\textwidth}{!}{%
\begin{tabular}{lccccclrrr}
\toprule
Target & $0.1$ src/tgt & $0.3$ src/tgt & $1.0$ src/tgt & $3.0$ src/tgt & Sel.\ LR & Bracketing verdict & Mean(7-LR) & Upd.\ M$-$R & $\Delta$ vs.\ 7-LR \\
\midrule
art\_painting & 98.112/95.785 & 98.221/95.947 & 98.255/96.175 & 98.150/96.126 & 1.0 & Bracketed at 1.0 ($-0.104\pp$) & 95.996 & $-0.179$ & $-0.228$ \\
cartoon & 97.935/91.638 & 98.129/91.724 & 98.218/91.311 & 98.278/90.998 & 3.0 & Open upper (3.0) & 92.591 & $+1.593$ & $+0.725$ \\
photo & 97.802/97.944 & 97.853/98.483 & 98.085/98.882 & 98.066/99.242 & 1.0 & Plateau ($-0.019\pp$) & 99.301 & $+0.419$ & $-0.399$ \\
sketch & 98.881/85.696 & 99.093/85.280 & 99.286/85.823 & 99.236/84.220 & 1.0 & Plateau ($-0.050\pp$) & 87.054 & $+1.230$ & $-0.543$ \\
\midrule
\textbf{PACS Macro (3/4 pos.)} & --- & --- & --- & --- & --- & 1/4 strictly bracketed & 93.736 & $+0.766$ & $-0.111$ \\
\bottomrule
\end{tabular}}
\end{table}

\FloatBarrier
\subsection{Sensitivity to the validation metric}
\label{app:diag_nll}

Source-validation negative log-likelihood (NLL) is computed as total cross-entropy divided by the number of validation samples across the three source domains. It is recorded for all 720 completed three-rate runs and all 560 valid extended-search runs. Table~\ref{tab:diag_app_nll_epoch} reports the epoch difference between peak source-validation accuracy and minimum recorded NLL.

We compare three learning-rate selection criteria:
\begin{itemize}
    \item \emph{Validation accuracy:} the highest source-validation domain-macro accuracy achieved during training.
    \item \emph{Saved-checkpoint NLL:} sample-weighted source-validation NLL at the checkpoint selected by validation accuracy.
    \item \emph{Trajectory-minimum NLL:} the lowest sample-weighted source-validation NLL recorded during training.
\end{itemize}

For each criterion, target accuracy is evaluated at the original accuracy-selected checkpoint of the chosen learning rate. The comparison therefore examines learning-rate selection rather than NLL-based checkpoint selection. It also reflects differences in aggregation, since validation accuracy weights source domains equally whereas NLL weights individual samples equally.

Table~\ref{tab:diag_app_nll_selector} reports selected-rate distributions, LOSO changes, Mean--Random differences, and sensitivity across the five adaptation methods. The conditional endpoints $\{0.0003,0.3\}$ were evaluated according to accuracy-based plateau criteria, leaving relevant untested endpoints for four Mean groups in the NLL comparison. Comparisons between validation criteria consequently focus on the three-rate and five-rate grids, applying the divergence-exclusion rule to the latter. Results on the conditionally extended grid are included for completeness.

\begin{table}[pos=!htbp]
\centering
\caption{Epoch offset between peak source-validation accuracy and minimum source-validation NLL across all 720 completed three-rate runs and all 560 valid extended-search runs. DINOv3 peaks $6.0$--$8.4$ epochs \emph{before} its NLL minimum, whereas \mbox{C-RADIOv3-B} OfficeHome peaks $+7.3$--$+7.5$ epochs \emph{after} its NLL minimum (NLL drift up to $+0.1129$), with higher validation NLL at the accuracy-selected checkpoint.}
\label{tab:diag_app_nll_epoch}
\small
\setlength{\tabcolsep}{3.6pt}
\resizebox{\textwidth}{!}{%
\begin{tabular}{lrrrrrrr}
\toprule
Population & Cells & $\mathrm{min}\neq\mathrm{sel}$ & $\mathrm{sel}>\mathrm{min}$ (Late) & $\mathrm{sel}<\mathrm{min}$ (Early) & Mean Gap ($\mathrm{sel}-\mathrm{min}$) & Mean NLL Drift & Max NLL Drift \\
\midrule
\textbf{Three-rate (all)} & 720 & 650 (90.3\%) & 225 & 425 & $-1.66$ & $+0.0109$ & $+0.1129$ \\
--- DINOv3 / PACS & 180 & 174 (96.7\%) & 13 & 161 & $-7.21$ & $+0.0037$ & $+0.0187$ \\
--- DINOv3 / OfficeHome & 180 & 178 (98.9\%) & 8 & 170 & $-7.97$ & $+0.0055$ & $+0.0260$ \\
--- \mbox{C-RADIOv3-B} / PACS & 180 & 147 (81.7\%) & 70 & 77 & $+1.02$ & $+0.0066$ & $+0.0363$ \\
--- \mbox{C-RADIOv3-B} / OfficeHome & 180 & 151 (83.9\%) & 134 & 17 & $+7.53$ & $+0.0278$ & $+0.1129$ \\
\midrule
\textbf{Extended LR (valid)} & 560 & 497 (88.8\%) & 174 & 323 & $-1.48$ & $+0.0102$ & $+0.1024$ \\
--- DINOv3 / PACS & 141 & 129 (91.5\%) & 16 & 113 & $-5.98$ & $+0.0036$ & $+0.0220$ \\
--- DINOv3 / OfficeHome & 132 & 129 (97.7\%) & 4 & 125 & $-8.41$ & $+0.0060$ & $+0.0238$ \\
--- \mbox{C-RADIOv3-B} / PACS & 143 & 119 (83.2\%) & 54 & 65 & $+0.55$ & $+0.0060$ & $+0.0362$ \\
--- \mbox{C-RADIOv3-B} / OfficeHome & 144 & 120 (83.3\%) & 100 & 20 & $+7.26$ & $+0.0245$ & $+0.1024$ \\
\bottomrule
\end{tabular}}
\end{table}

\begin{table}[pos=!htbp]
\centering
\caption{Source-validation NLL selector sensitivity across the complete three-rate grid (80 groups), complete five-rate grid (32 groups), and incomplete conditionally extended seven-rate grid$^\dagger$ (32 groups). \textbf{(a)} Selected LR distributions, group changes vs.\ accuracy selection, boundary hits, and two-seed LOSO shifts. \textbf{(b)} Mean--Random target contrasts (pp) under accuracy (Acc [sel.\ ep.]), saved-checkpoint NLL (NLL [sel.\ ep.]), and trajectory-minimum NLL (NLL [min ep.], evaluated at saved best-accuracy checkpoints). \textbf{(c)} Three-rate five-method sensitivity (Acc $\to$ NLL [sel.\ ep.], \%). $^\dagger$\textbf{Incomplete endpoints:} $\{0.0003, 0.3\}$ ran only on \emph{accuracy}-plateau groups, leaving 4 Mean groups incomplete for NLL ($0.0003$ untested for \mbox{C-RADIOv3-B} OfficeHome Product/Real World and PACS Photo; $0.3$ untested for DINOv3 PACS Photo), and the DINOv3 OfficeHome jump ($+0.672\to+0.980\pp$) reflects zero Mean gain ($\Delta M=0.000\pp$) plus an NLL-induced Random Clipart drop ($0.1\to0.3$, $-1.283\pp$). Formal NLL conclusions therefore rely exclusively on the complete three-rate and five-rate grids.}
\label{tab:diag_app_nll_selector}
\small
\setlength{\tabcolsep}{2.6pt}
\vspace{4pt}
\textbf{(a) Selected LR distributions, group changes, boundary hits, and 2-seed LOSO changes}\\[2pt]
\resizebox{\textwidth}{!}{%
\begin{tabular}{llclccc}
\toprule
Regime & Selector & Changed vs.\ Acc & Selected LR distribution & Min / Max hits & LOSO (All) & LOSO (M/R) \\
\midrule
3-LR (80 grps) & Acc (sel.\ ep.) & 0/80 & 0.003:14, 0.01:23, 0.03:43 & 14 / 43 & 37/240 (15.4\%) & 15/96 (15.6\%) \\
3-LR (80 grps) & NLL (sel.\ ep.) & 26/80 (7/32 M/R) & 0.003:15, 0.01:25, 0.03:40 & 15 / 40 & 31/240 (12.9\%) & 11/96 (11.5\%) \\
3-LR (80 grps) & NLL (min ep.) & 26/80 (9/32 M/R) & 0.003:11, 0.01:21, 0.03:48 & 11 / 48 & 22/240 (9.2\%) & 5/96 (5.2\%) \\
\midrule
5-LR (32 grps) & Acc (sel.\ ep.) & 0/32 & 0.001:2, 0.003:4, 0.01:6, 0.03:4, 0.1:16 & 2 / 16 & 20/96 (20.8\%) & 20/96 (20.8\%) \\
5-LR (32 grps) & NLL (sel.\ ep.) & 13/32 & 0.001:7, 0.003:1, 0.01:5, 0.03:8, 0.1:11 & 7 / 11 & 16/96 (16.7\%) & 16/96 (16.7\%) \\
5-LR (32 grps) & NLL (min ep.) & 9/32 & 0.001:3, 0.003:4, 0.01:5, 0.03:3, 0.1:17 & 3 / 17 & 12/96 (12.5\%) & 12/96 (12.5\%) \\
\midrule
Cond.\ 7-LR (32 grps)$^\dagger$ & Acc (sel.\ ep.) & 0/32 & 0.001:2, 0.003:4, 0.01:6, 0.03:1, 0.1:9, 0.3:10 & 0 / 10 & 27/96 (28.1\%) & 27/96 (28.1\%) \\
Cond.\ 7-LR (32 grps)$^\dagger$ & NLL (sel.\ ep.) & 16/32 & 0.0003:1, 0.001:6, 0.003:1, 0.01:5, 0.03:6, 0.1:6, 0.3:7 & 1 / 7 & 20/96 (20.8\%) & 20/96 (20.8\%) \\
Cond.\ 7-LR (32 grps)$^\dagger$ & NLL (min ep.) & 8/32 & 0.0003:1, 0.001:2, 0.003:4, 0.01:5, 0.03:3, 0.1:9, 0.3:8 & 1 / 8 & 15/96 (15.6\%) & 15/96 (15.6\%) \\
\bottomrule
\end{tabular}}

\vspace{2pt}
\textbf{(b) Mean--Random target accuracy sensitivity (pp) under accuracy, saved-checkpoint NLL, and trajectory-min NLL selection}\\[2pt]
\resizebox{\textwidth}{!}{%
\begin{tabular}{lllrrcccr}
\toprule
Regime & Backbone & Dataset & Acc (pp) & NLL(sel) & $\Delta$ [$\Delta M$/$\Delta R$] & NLL(sel) LOTO & NLL(sel) LOSO [flips] & NLL(min) [$\Delta$] \\
\midrule
3-LR & DINOv3 & PACS & $+1.730$ & $+1.705$ & $-0.025$ [$-0.061$/$-0.036$] & $[+1.494, +2.109]$ & $+1.788$ [5/24] & $+1.769$ [$+0.040$] \\
3-LR & DINOv3 & OfficeHome & $+0.722$ & $+0.722$ & $+0.000$ [$+0.000$/$+0.000$] & $[+0.254, +0.893]$ & $+0.722$ [0/24] & $+0.722$ [$+0.000$] \\
3-LR & \mbox{C-RADIOv3-B} & PACS & $+0.518$ & $+0.470$ & $-0.048$ [$-0.048$/$+0.000$] & $[+0.177, +0.794]$ & $+0.400$ [3/24] & $+0.073$ [$-0.445$] \\
3-LR & \mbox{C-RADIOv3-B} & OfficeHome & $-0.021$ & $-0.042$ & $-0.021$ [$-0.073$/$-0.052$] & $[-0.130, +0.018]$ & $-0.064$ [3/24] & $-0.190$ [$-0.168$] \\
\midrule
5-LR & DINOv3 & PACS & $+1.222$ & $+1.259$ & $+0.037$ [$+0.037$/$+0.000$] & $[+1.173, +1.311]$ & $+1.159$ [3/24] & $+1.222$ [$+0.000$] \\
5-LR & DINOv3 & OfficeHome & $+0.672$ & $+0.685$ & $+0.012$ [$+0.000$/$-0.012$] & $[+0.254, +0.843]$ & $+0.699$ [3/24] & $+0.672$ [$+0.000$] \\
5-LR & \mbox{C-RADIOv3-B} & PACS & $+0.016$ & $-0.102$ & $-0.118$ [$-0.118$/$+0.000$] & $[-0.170, -0.044]$ & $-0.115$ [6/24] & $+0.129$ [$+0.113$] \\
5-LR & \mbox{C-RADIOv3-B} & OfficeHome & $-0.220$ & $+0.062$ & $+0.282$ [$+0.220$/$-0.062$] & $[-0.050, +0.154]$ & $+0.032$ [4/24] & $-0.160$ [$+0.061$] \\
\midrule
Cond.\ 7-LR$^\dagger$ & DINOv3 & PACS & $+0.877$ & $+1.207$ & $+0.330$ [$+0.289$/$-0.041$] & $[+1.103, +1.283]$ & $+1.099$ [4/24] & $+1.129$ [$+0.252$] \\
Cond.\ 7-LR$^\dagger$ & DINOv3 & OfficeHome & $+0.672$ & $+0.980$ & $+0.308$ [$+0.000$/$-0.308$] & $[+0.648, +1.237]$ & $+0.850$ [4/24] & $+0.672$ [$+0.000$] \\
Cond.\ 7-LR$^\dagger$ & \mbox{C-RADIOv3-B} & PACS & $-0.020$ & $-0.138$ & $-0.118$ [$-0.118$/$+0.000$] & $[-0.218, -0.091]$ & $-0.163$ [8/24] & $+0.033$ [$+0.052$] \\
Cond.\ 7-LR$^\dagger$ & \mbox{C-RADIOv3-B} & OfficeHome & $-0.165$ & $+0.028$ & $+0.192$ [$+0.172$/$-0.021$] & $[-0.032, +0.108]$ & $-0.131$ [4/24] & $-0.139$ [$+0.026$] \\
\bottomrule
\end{tabular}}

\vspace{2pt}
\textbf{(c) Three-rate all-five-method target macro sensitivity (Acc [sel.\ ep.] $\to$ NLL [sel.\ ep.], \% [$\Delta$\,pp])}\\[2pt]
\resizebox{\textwidth}{!}{%
\begin{tabular}{llccccc}
\toprule
Backbone & Dataset & Standard & Random & PiCa & Mean & Second \\
\midrule
DINOv3 & PACS & 94.374$\to$94.024 ($-0.350$) & 92.251$\to$92.215 ($-0.036$) & 94.158$\to$94.158 ($+0.000$) & 93.981$\to$93.920 ($-0.061$) & 93.923$\to$93.786 ($-0.136$) \\
DINOv3 & OfficeHome & 78.121$\to$77.860 ($-0.261$) & 77.568$\to$77.568 ($+0.000$) & 77.945$\to$77.945 ($+0.000$) & 78.290$\to$78.290 ($+0.000$) & 78.202$\to$78.202 ($+0.000$) \\
\mbox{C-RADIOv3-B} & PACS & 96.541$\to$96.316 ($-0.225$) & 96.135$\to$96.135 ($+0.000$) & 97.010$\to$96.738 ($-0.271$) & 96.654$\to$96.606 ($-0.048$) & 96.619$\to$96.562 ($-0.057$) \\
\mbox{C-RADIOv3-B} & OfficeHome & 87.979$\to$87.748 ($-0.231$) & 87.842$\to$87.791 ($-0.052$) & 87.864$\to$88.054 ($+0.190$) & 87.821$\to$87.749 ($-0.073$) & 87.771$\to$87.974 ($+0.204$) \\
\bottomrule
\end{tabular}}
\end{table}

\FloatBarrier
\section{Optimization, Update Scale, and Classifier Controls}
\label{app:opt_controls}

This appendix provides the detailed results of the weight-update profiling, optimizer, and classifier-initialization experiments on DINOv3 described in Section~\ref{sec:directional}. All 25 runs complete without numerical divergence.

\subsection{Weight-update norms and computational profiling}
\label{app:diag_scale}

We profile seven unique seed-0 DINOv3 configurations on PACS Art Painting and OfficeHome Art using an NVIDIA RTX 5070 Ti GPU (16\,GB) and an AMD Ryzen 7 7800X3D CPU. Measurements include per-step gradient and weight-update norms, classifier displacement, wall-clock time, and peak allocated GPU memory (Table~\ref{tab:diag_app_step1b}).

At the shared learning rate of $0.01$, the epoch-0 projected-gradient norm ratios between Mean and Random are $4.72\times$ on PACS Art Painting and $3.11\times$ on OfficeHome Art. These are smaller than the corresponding dataset-level frozen-probe RMS ratios of $7.16\times$ and $5.74\times$ in Table~\ref{tab:probe_rms}. The selected-checkpoint displacement ratios are $2.21\times$ and $1.48\times$, respectively.

Table~\ref{tab:diag_app_step1b}a reports the adapter displacement from initialization at the end of epoch~0, $\|\Delta W^{(0)}\|_F$, aggregated across the four adapted matrices. At the shared learning rate, its Mean--Random ratios are $3.93\times$ on PACS Art Painting and $2.18\times$ on OfficeHome Art. This quantity differs from the RMS per-step update norm over epoch~0 reported in Table~\ref{tab:diag_app_step1b}b and Table~\ref{tab:directional_controls}a, whose ratios are $4.21\times$ and $2.58\times$.

For the profiled pairs with different learning rates, Random reaches selected-checkpoint displacement norms that are $3.47$ and $3.41$ times those of Mean on PACS Art Painting and OfficeHome Art, respectively, despite lower target accuracy in both seed-0 pairs. The PACS pair uses Mean's five-rate selection ($0.03$) and Random's conditionally extended selection ($0.3$), rather than the final rates of $0.3$ and $1.0$. The OfficeHome pair uses the source-selected rates of $0.01$ and $0.1$. These measurements characterize the profiled seed-0 configurations rather than the full set of training seeds and learning rates.

\begin{table}[pos=!htbp]
\centering
\caption{Update-scale and runtime profiling across seven unique seed-0 DINOv3 runs (OfficeHome Art Mean at learning rate $0.01$ serves both the shared-LR and profiled-LR comparisons). In panel~(a), Ep0 $\|\Delta W\|_F$ is the adapter displacement norm from initialization across the four adapted layers at the end of epoch~0 ($3.93\times$ on PACS and $2.18\times$ on OfficeHome at $0.01$), whereas the epoch-0 RMS step norm in panel~(b) is $\bigl(S_0^{-1}\sum_{k=1}^{S_0}\sum_\ell\|\Delta W_\ell^{(k)}-\Delta W_\ell^{(k-1)}\|_F^2\bigr)^{1/2}$ over all $S_0$ optimizer steps of epoch~0 ($4.21\times$ and $2.58\times$). In panel~(b), the profiled PACS pair uses Mean's five-rate selection and Random's conditionally extended selection rather than their final selected learning rates, whereas the OfficeHome pair uses the source-selected rates. Panel~(c) reports wall-clock time and peak allocated GPU memory.}
\label{tab:diag_app_step1b}
\small
\setlength{\tabcolsep}{2.5pt}
\vspace{4pt}
\textbf{(a) Measured gradient norms, adapter displacement norms $\|\Delta W\|_F$, Q/K/V norms, and classifier displacement}\\[2pt]
\resizebox{\textwidth}{!}{%
\begin{tabular}{llrrcrrrrcc}
\toprule
Dataset / Target & Method & LR & Sel.\ Ep & SrcVal / Tgt (\%) & Ep0 grad & Mean grad & Ep0 $\|\Delta W\|_F$ & Sel $\|\Delta W\|_F$ & Sel QKV Q/K/V $\|\Delta W_c\|_F$ & Sel $\|H_t{-}H_0\|_F$ \\
\midrule
OfficeHome / Art & Mean & 0.01 & 36 & 88.11 / 80.59 & 0.2535 & 0.3351 & 1.7170 & 5.8426 & 1.653/3.178/2.513 & 19.5938 \\
OfficeHome / Art & Random & 0.01 & 37 & 87.77 / 77.96 & 0.0816 & 0.0953 & 0.7891 & 3.9501 & 1.709/1.677/1.702 & 21.7120 \\
OfficeHome / Art & Random & 0.1 & 31 & 87.85 / 78.41 & 0.0794 & 0.1138 & 5.1361 & 19.9200 & 7.646/7.569/7.752 & 20.0775 \\
PACS / Art Painting & Mean & 0.01 & 14 & 98.11 / 96.73 & 0.3061 & 0.3235 & 0.9352 & 2.7835 & 0.540/1.113/1.401 & 4.9731 \\
PACS / Art Painting & Mean & 0.03 & 13 & 98.24 / 96.92 & 0.2895 & 0.2870 & 1.9663 & 5.1961 & 0.934/2.159/2.623 & 4.3673 \\
PACS / Art Painting & Random & 0.01 & 16 & 97.78 / 94.34 & 0.0649 & 0.0654 & 0.2381 & 1.2599 & 0.527/0.532/0.537 & 6.5530 \\
PACS / Art Painting & Random & 0.3 & 18 & 98.37 / 95.90 & 0.0678 & 0.0837 & 5.7186 & 18.0253 & 5.593/5.579/5.675 & 5.0149 \\
\bottomrule
\end{tabular}}

\vspace{2pt}
\textbf{(b) Mean / Random measured gradient and update-norm ratios vs.\ Table~\ref{tab:probe_rms} dataset-level frozen-probe RMS ratios}\\[2pt]
\resizebox{\textwidth}{!}{%
\begin{tabular}{llccccc}
\toprule
Dataset / Target & Comparison (Mean vs.\ Rand LR) & Table~\ref{tab:probe_rms} Probe RMS & Ep0 proj.\ grad (Glob./4-lyr) & Mean proj.\ grad & Ep0 RMS step norm & Sel $\|\Delta W\|_F$ \\
\midrule
PACS / Art Painting & Shared ($0.01$ vs.\ $0.01$) & $7.16\times$ & $4.72\times$ / $4.84\times$ & $4.94\times$ & $4.21\times$ & $2.21\times$ \\
PACS / Art Painting & Profiled ($0.03$ vs.\ $0.3$) & $7.16\times$ & $4.27\times$ / $4.68\times$ & $3.43\times$ & $0.38\times$ & $0.29\times$ \\
OfficeHome / Art & Shared ($0.01$ vs.\ $0.01$) & $5.74\times$ & $3.11\times$ / $3.06\times$ & $3.51\times$ & $2.58\times$ & $1.48\times$ \\
OfficeHome / Art & Profiled ($0.01$ vs.\ $0.1$) & $5.74\times$ & $3.19\times$ / $3.27\times$ & $2.94\times$ & $0.34\times$ & $0.29\times$ \\
\bottomrule
\end{tabular}}

\vspace{2pt}
\textbf{(c) Phase-by-phase wall-clock time (s) and peak allocated GPU memory (MiB)}\\[2pt]
\resizebox{\textwidth}{!}{%
\begin{tabular}{llrrrrrr}
\toprule
Dataset / Target & Method & LR & Probe 3ep (s) & 50-batch Grad (s) & CPU Eig.\ (s) & Adapter Train (s) [ep] & Peak GPU mem.\ (MiB) \\
\midrule
OfficeHome / Art & Mean & 0.01 & 125.57 & 9.60 & 0.306 & 2550.99 [47] & 801.1 \\
OfficeHome / Art & Random & 0.01 & --- & --- & --- & 2600.60 [48] & 656.7 \\
OfficeHome / Art & Random & 0.1 & --- & --- & --- & 2286.78 [42] & 656.7 \\
PACS / Art Painting & Mean & 0.01 & 26.93 & 5.73 & 0.326 & 274.23 [25] & 800.6 \\
PACS / Art Painting & Mean & 0.03 & --- & --- & --- & 263.25 [24] & 656.4 \\
PACS / Art Painting & Random & 0.01 & --- & --- & --- & 295.97 [27] & 656.4 \\
PACS / Art Painting & Random & 0.3 & --- & --- & --- & 318.41 [29] & 656.4 \\
\bottomrule
\end{tabular}}
\end{table}

\FloatBarrier
\subsection{Effects of AdamW and classifier initialization}
\label{app:diag_opt_head}

Table~\ref{tab:diag_app_step3} reports three-seed means and paired seed-level differences for 12 AdamW runs and six SGD runs initialized with a shared source-trained linear-probe classifier (LP-FT), all on DINOv3 OfficeHome Art. The fresh-head SGD reference gives a Mean--Random difference of $+1.978\pp$ (Mean: $80.442\%$ at $0.01$; Random: $78.464\%$ at $0.1$).

At AdamW learning rate $3\times10^{-4}$, the measured seed-0 step-norm ratio between Mean and Random is $1.06\times$, and the selected-checkpoint displacement ratio is $0.78\times$. Mean nevertheless achieves an average advantage of $+1.882\pp$, with positive differences in all three seeds. The corresponding target accuracies are approximately one percentage point lower than those of the SGD reference. The accuracy-selected epochs also occur after the minimum-NLL epochs. Both methods select the upper endpoint of the two-rate AdamW grid.

Under LP-FT, Mean and Random retain their respective SGD learning rates of $0.01$ and $0.1$, but start from the same three-epoch source-trained linear-probe classifier. The resulting difference is $+1.909\pp$, positive in all three seeds and $0.069\pp$ smaller than the fresh-head SGD reference.

\begin{table}[pos=!htbp]
\centering
\caption{Optimizer and classifier-initialization experiments on DINOv3 OfficeHome Art (18 runs; accuracies are three-seed means, and the fresh-head SGD reference difference is $+1.978\pp$). \textbf{(a)} AdamW ($\mathrm{wd}=0$, classifier learning rate $10^{-3}$, 12 runs), with update norms measured on seed~0; $3\times 10^{-4}$ sits at the upper endpoint of the two-rate grid and does not identify optimal AdamW learning rates. \textbf{(b)} Shared three-epoch source-trained linear-probe classifier (LP-FT) under SGD (6 runs). Epoch gaps (Ep.\ Gap) denote the accuracy-selected epoch minus the minimum-NLL epoch.}
\label{tab:diag_app_step3}
\small
\setlength{\tabcolsep}{2.8pt}
\vspace{4pt}
\textbf{(a) AdamW on DINOv3 OfficeHome Art (12 runs; three-seed means, seed-0 update norms)}\\[2pt]
\resizebox{\textwidth}{!}{%
\begin{tabular}{lrccccccc}
\toprule
Method & Adapter LR & SrcVal (\%) & Target Acc (\%) & M$-$R (pp) [seeds 0/1/2] & NLL(sel) / min & Ep.\ Gap & Seed-0 Sel.\ $\|\Delta W\|_F$ & Seed-0 QKV Q/K/V $\|\Delta W_c\|_F$ \\
\midrule
Mean & $10^{-4}$ & 88.124 & 78.506 & $+1.525$ [$+1.52$/$+1.65$/$+1.40$] & 0.4386 / 0.4359 & $+2.0$ & 2.7782 & 0.785/1.131/1.169 \\
Random & $10^{-4}$ & 87.884 & 76.981 & --- & 0.4444 / 0.4428 & $+6.3$ & 3.3823 & 1.498/1.499/1.520 \\
Mean & $3\times10^{-4}$ & 88.376 & 79.426 & $+1.882$ [$+1.32$/$+1.44$/$+2.88$] & 0.4427 / 0.4351 & $+9.0$ & 6.3431 & 1.986/2.789/2.544 \\
Random & $3\times10^{-4}$ & 87.973 & 77.544 & --- & 0.4399 / 0.4377 & $+3.3$ & 8.1697 & 3.649/3.639/3.711 \\
\bottomrule
\end{tabular}}

\vspace{2pt}
\textbf{(b) Shared source-trained linear-probe classifier (LP-FT) on DINOv3 OfficeHome Art (6 runs; SGD, three-seed means)}\\[2pt]
\resizebox{\textwidth}{!}{%
\begin{tabular}{lrcccccc}
\toprule
Method & LR & Fresh SrcVal / Tgt (\%) & LP-FT SrcVal / Tgt (\%) & $\Delta$(LP-FT$-$Fresh) & LP-FT M$-$R (pp) [seeds 0/1/2] & NLL(sel) / min & Ep.\ Gap \\
\midrule
Mean & 0.01 & 88.098 / 80.442 & 88.200 / 80.332 & $-0.110$ & $+1.909$ [$+1.81$/$+1.81$/$+2.10$] & 0.4340 / 0.4329 & $-3.0$ \\
Random & 0.1 & 87.541 / 78.464 & 87.668 / 78.423 & $-0.041$ & --- & 0.4420 / 0.4403 & $-9.0$ \\
\bottomrule
\end{tabular}}
\end{table}

\FloatBarrier
\section{IID/OOD Transfer Analysis}
\label{app:p1a}

\subsection{Paired IID and OOD evaluation}
\label{app:p1a_base}

The paired IID/OOD evaluation comprises 96 DINOv3 runs at a shared learning rate of $0.01$, yielding 48 paired Mean--Random comparisons across targets and seeds. Each selected checkpoint is evaluated on three separate source-domain IID test splits and the held-out target domain, yielding 384 domain-level accuracy measurements. Table~\ref{tab:p1atargets} reports absolute three-seed mean IID and OOD accuracies and the corresponding paired contrasts ($\Delta_{\mathrm{IID}}$, $\Delta_{\mathrm{OOD}}$, and $\Gamma=\Delta_{\mathrm{OOD}}-\Delta_{\mathrm{IID}}$; Equation~\ref{eq:gamma}) for all 16 target domains. Each dataset average in Table~\ref{tab:p1aeffects} includes all four of its targets.

\begin{table}[pos=!htbp]
\centering
\caption{Paired IID and OOD per-target accuracies (\%) and Mean--Random differences (pp) on DINOv3 at shared learning rate $0.01$, averaged over three seeds. IID (M/R) and OOD (M/R) report absolute three-seed mean accuracies for Mean and Random on the three source-domain IID test splits and the held-out target domain, respectively.}
\label{tab:p1atargets}
\footnotesize
\setlength{\tabcolsep}{3pt}
\begin{tabular}{llccrrr}
\toprule
Dataset & Excluded target & IID (M/R, \%) & OOD (M/R, \%) & $\Delta_{\mathrm{IID}}$ & $\Delta_{\mathrm{OOD}}$ & $\Gamma$ \\
\midrule
PACS & art\_painting & 97.833 / 97.360 & 96.387 / 94.580 & $+0.473$ & $+1.807$ & $+1.333$ \\
PACS & cartoon & 97.996 / 97.576 & 92.093 / 90.799 & $+0.421$ & $+1.294$ & $+0.873$ \\
PACS & photo & 97.864 / 97.071 & 99.102 / 95.369 & $+0.794$ & $+3.733$ & $+2.939$ \\
PACS & sketch & 98.611 / 98.214 & 86.875 / 85.917 & $+0.396$ & $+0.959$ & $+0.562$ \\
OfficeHome & Art & 86.351 / 86.960 & 79.907 / 77.737 & $-0.609$ & $+2.170$ & $+2.779$ \\
OfficeHome & Clipart & 89.112 / 87.618 & 63.154 / 63.078 & $+1.495$ & $+0.076$ & $-1.418$ \\
OfficeHome & Product & 82.936 / 82.228 & 82.999 / 81.835 & $+0.708$ & $+1.164$ & $+0.456$ \\
OfficeHome & Real World & 84.011 / 82.724 & 85.732 / 85.479 & $+1.288$ & $+0.252$ & $-1.035$ \\
TerraIncognita & location\_100 & 74.466 / 70.710 & 63.087 / 61.748 & $+3.757$ & $+1.339$ & $-2.418$ \\
TerraIncognita & location\_38 & 77.393 / 73.180 & 34.658 / 43.183 & $+4.213$ & $-8.525$ & $-12.738$ \\
TerraIncognita & location\_43 & 81.063 / 76.667 & 55.141 / 50.995 & $+4.395$ & $+4.146$ & $-0.250$ \\
TerraIncognita & location\_46 & 80.429 / 77.666 & 45.018 / 41.882 & $+2.763$ & $+3.136$ & $+0.373$ \\
VLCS & C & 85.796 / 83.426 & 96.184 / 98.327 & $+2.370$ & $-2.144$ & $-4.513$ \\
VLCS & L & 92.688 / 91.196 & 67.144 / 63.491 & $+1.492$ & $+3.652$ & $+2.160$ \\
VLCS & S & 89.600 / 88.157 & 77.849 / 75.310 & $+1.443$ & $+2.539$ & $+1.096$ \\
VLCS & V & 87.616 / 86.372 & 76.738 / 71.465 & $+1.244$ & $+5.273$ & $+4.029$ \\
\bottomrule
\end{tabular}
\end{table}

\paragraph{Sensitivity to target domains}
Leave-one-target-out (LOTO) values of $\Gamma$ remain negative under all four exclusions on TerraIncognita and positive under all four exclusions on PACS. On OfficeHome and VLCS, the sign depends on which target is omitted. The measured Jaccard overlap between source training sets across leave-one-domain-out folds ranges from $0.359$ to $0.641$.

\paragraph{TerraIncognita Location~38}
Location~38 contains $9{,}767$ target images. Across the three seeds, OOD accuracy averages $34.658\%$ for Mean and $43.183\%$ for Random, giving $\Delta_{\mathrm{OOD}}=-8.525\pp$, $\Delta_{\mathrm{IID}}=+4.213\pp$, and $\Gamma=-12.738\pp$. The OOD difference is negative in all three seeds:
\begin{itemize}
    \item Seed~0: $35.077\%$ for Mean and $40.678\%$ for Random ($\Delta_{\mathrm{OOD}}=-5.600\pp$, $\Gamma=-9.138\pp$).
    \item Seed~1: $33.193\%$ for Mean and $42.244\%$ for Random ($\Delta_{\mathrm{OOD}}=-9.051\pp$, $\Gamma=-14.245\pp$).
    \item Seed~2: $35.702\%$ for Mean and $46.626\%$ for Random ($\Delta_{\mathrm{OOD}}=-10.925\pp$, $\Gamma=-14.831\pp$).
\end{itemize}
The original paired evaluation records aggregate accuracies rather than per-example logits. The following analysis of class-level errors and predictive probabilities therefore uses runs on the same 70/15/15 source splits (Appendix~\ref{app:diag_iid_ood}).

\paragraph{Descriptive intervals}
The four-target reference intervals in Table~\ref{tab:p1aeffects} are computed as $\bar d \pm t_{0.975,3}\,s_d/2$, where $\bar d$ and $s_d$ are the mean and sample standard deviation of the four seed-averaged target effects. All four $\Gamma$ intervals include zero. Given the overlapping source training sets, these intervals summarize variability across the evaluated targets rather than population-level uncertainty (Section~\ref{sec:framework_stats}).

\FloatBarrier
\subsection{Learning-rate effects on IID and OOD accuracy}
\label{app:diag_iid_ood}

Using the same 70/15/15 source splits as Appendix~\ref{app:p1a_base}, we conduct 30 follow-up DINOv3 runs without numerical divergence. These include 21 Random runs at higher learning rates across PACS Photo and the four TerraIncognita targets, together with nine Location~38 runs for the shared-rate reference configurations and Mean at $0.003$. Table~\ref{tab:diag_app_step2} reports three-decimal source-validation, IID, and OOD accuracies, as well as predictive-probability and ten-class recall diagnostics from the 15 Location~38 runs with saved logits.

\paragraph{Class-level predictions on Location~38}
The target set contains $1{,}396$ \emph{rabbit} images ($14.3\%$). For Random at $0.01$, \emph{rabbit} recall is $65.2\%$, with $9.6\%$ of these images classified as \emph{empty}, $11.9\%$ as \emph{raccoon}, and $5.5\%$ as \emph{coyote}. At $0.3$, recall decreases to $11.7\%$, while the corresponding misclassification rates are $36.7\%$ for \emph{empty}, $9.6\%$ for \emph{raccoon}, and $16.7\%$ for \emph{coyote}. Mean at $0.01$ also has low \emph{rabbit} recall ($27.1\%$), although its confusion pattern differs, with $25.1\%$ of these images classified as \emph{coyote} and $22.2\%$ as \emph{empty}.

The most frequent class, \emph{opossum} ($4{,}500$ images, $46.1\%$), is commonly misclassified as \emph{raccoon} across all evaluated configurations ($34.2\%$--$50.9\%$). Because these classes account for a large share of the target set, changes in their recall contribute substantially to the variation in sample-weighted accuracy even when ten-class macro recall changes comparatively little.

\begin{table}[pos=!htbp]
\centering
\caption{Paired IID/OOD learning-rate controls (30 DINOv3 runs on identical 70/15/15 splits): \textbf{(a)} three-seed source-validation, source-IID, and held-out OOD accuracies across PACS Photo and all four TerraIncognita targets, with paired contrasts against shared-LR Mean ($0.01$); \textbf{(b)}--\textbf{(c)} TerraIncognita Location~38 ($9{,}767$ images) logit calibration summary and ten-class per-class recall breakdown across the 15 saved-logit runs.}
\label{tab:diag_app_step2}
\small
\setlength{\tabcolsep}{2.4pt}
\vspace{4pt}
\textbf{(a) Full paired IID/OOD LR controls (30 runs; 3-seed means; $\Delta/\Gamma$ compare shared-LR Mean $0.01$ vs.\ tested Random LR)}\\[2pt]
\resizebox{\textwidth}{!}{%
\begin{tabular}{llrrrrrrrrc}
\toprule
Dataset / Target & Method & LR & SrcVal (\%) & IID (\%) & OOD (\%) & OOD$-$IID & $\Delta_{\mathrm{IID}}$ & $\Delta_{\mathrm{OOD}}$ & $\Gamma$ & Ep.\ Gap \\
\midrule
PACS / photo & Random & 0.1 & 97.424 & 97.365 & 97.405 & $+0.040$ & $+0.499$ & $+1.697$ & $+1.197$ & $-9.7$ \\
PACS / photo & Random & 0.3 & 97.394 & 97.364 & 98.463 & $+1.099$ & $+0.501$ & $+0.639$ & $+0.138$ & $-5.7$ \\
TerraInc. / location\_100 & Random & 0.1 & 75.015 & 73.695 & 63.804 & $-9.891$ & $+0.772$ & $-0.717$ & $-1.489$ & $-0.3$ \\
TerraInc. / location\_38 & Mean & 0.003 & 77.168 & 76.670 & 32.364 & $-44.306$ & --- & --- & --- & $-6.0$ \\
TerraInc. / location\_38 & Mean & 0.01 & 78.278 & 77.393 & 34.658 & $-42.735$ & --- & --- & --- & $-4.3$ \\
TerraInc. / location\_38 & Random & 0.01 & 73.552 & 73.180 & 43.183 & $-29.997$ & $+4.213$ & $-8.525$ & $-12.738$ & $-2.0$ \\
TerraInc. / location\_38 & Random & 0.1 & 77.711 & 76.027 & 37.978 & $-38.049$ & $+1.366$ & $-3.321$ & $-4.686$ & $-4.0$ \\
TerraInc. / location\_38 & Random & 0.3 & 78.859 & 77.509 & 36.173 & $-41.336$ & $-0.116$ & $-1.515$ & $-1.399$ & $-4.3$ \\
TerraInc. / location\_43 & Random & 0.1 & 80.621 & 79.993 & 52.769 & $-27.224$ & $+1.070$ & $+2.371$ & $+1.302$ & $-7.3$ \\
TerraInc. / location\_46 & Random & 0.1 & 80.049 & 79.806 & 43.357 & $-36.449$ & $+0.623$ & $+1.661$ & $+1.038$ & $-2.3$ \\
\bottomrule
\end{tabular}}

\vspace{2pt}
\textbf{(b) TerraIncognita Location~38 logit calibration summary and 10-class recall (\%) across 15 saved-logit runs}\\[2pt]
\resizebox{\textwidth}{!}{%
\begin{tabular}{lrcccccc}
\toprule
Method & LR & OOD Acc (\%) & Macro Rec.\ (\%) & Entropy (nats / norm) & Mean Max Conf & OOD ECE (15-bin) & Top Predicted Class (\%) \\
\midrule
Mean & 0.003 & 32.364 & 35.783 & 0.9775 / 0.425 & 0.6551 & 0.3315 & raccoon (36.0\%) \\
Mean & 0.01 & 34.658 & 34.762 & 0.9189 / 0.399 & 0.6734 & 0.3269 & raccoon (28.8\%) \\
Random & 0.01 & 43.183 & 35.558 & 1.0258 / 0.445 & 0.6367 & 0.2049 & opossum (29.3\%) \\
Random & 0.1 & 37.978 & 36.201 & 0.9394 / 0.408 & 0.6631 & 0.2834 & opossum (27.4\%) \\
Random & 0.3 & 36.173 & 37.091 & 0.8086 / 0.351 & 0.7119 & 0.3502 & opossum (28.5\%) \\
\bottomrule
\end{tabular}}

\vspace{2pt}
\textbf{(c) Location~38 per-class recall (\%) with true target support shares (total $N=9{,}767$)}\\[2pt]
\resizebox{\textwidth}{!}{%
\begin{tabular}{lrrrrrrrrrr}
\toprule
Method / LR & bird (0.03\%) & bobcat (0.1\%) & cat (23.5\%) & coyote (0.5\%) & dog (3.7\%) & empty (2.0\%) & opossum (46.1\%) & rabbit (14.3\%) & raccoon (2.0\%) & squirrel (7.8\%) \\
\midrule
Mean / 0.003 & 77.8 & 13.9 & 12.9 & 31.9 & 7.2 & 22.5 & 42.8 & 39.0 & 94.1 & 15.7 \\
Mean / 0.01 & 77.8 & 11.1 & 13.0 & 32.6 & 7.0 & 23.9 & 51.9 & 27.1 & 89.7 & 13.4 \\
Random / 0.01 & 55.6 & 5.6 & 14.4 & 31.2 & 9.1 & 18.4 & 57.8 & 65.2 & 81.3 & 17.1 \\
Random / 0.1 & 66.7 & 16.7 & 16.8 & 32.6 & 13.7 & 26.8 & 54.7 & 31.6 & 85.0 & 17.4 \\
Random / 0.3 & 77.8 & 19.4 & 16.2 & 33.3 & 14.5 & 36.6 & 56.5 & 11.7 & 86.5 & 18.3 \\
\bottomrule
\end{tabular}}
\end{table}

\FloatBarrier
\section{Weight-Space and QKV Geometry}
\label{app:estimator}

\paragraph{Subspace similarity and gradient capture}
Let $U,V\in\mathbb{R}^{d_{\mathrm{out}}\times r}$ be two orthonormal bases of equal rank. We measure their similarity using the normalized projector distance and rank-normalized basis overlap,
\begin{equation}
    d_P(U,V) =
    \frac{\|UU^\top-VV^\top\|_F}{\sqrt{2r}},
    \qquad
    O(U,V) =
    \frac{\|U^\top V\|_F^2}{r},
\end{equation}
which satisfy $d_P(U,V)^2=1-O(U,V)$. The principal angles are
$\theta_i=\arccos\bigl(\sigma_i(U^\top V)\bigr)$ for $i=1,\ldots,r$, where $\sigma_i$ denotes the $i$-th singular value.

To quantify the contribution of the mean gradient to the uncentered second moment, we compute the trace fraction
$\rho_M=\operatorname{tr}(C_M)/\operatorname{tr}(C_S)$.
The capture measure in Table~\ref{tab:geometry} normalizes the energy captured by a basis by the maximum attainable with any rank-$r$ basis:
\begin{equation}
    E_r(U;C)=
    \frac{\operatorname{tr}(U^\top C U)}
         {\sum_{i=1}^{r}\lambda_i(C)},
\end{equation}
where $\lambda_i(C)$ are the eigenvalues of a positive semidefinite gradient statistic $C$ in descending order, assuming a positive denominator. This differs from total-energy retention, which normalizes by $\operatorname{tr}(C)$. Bases reconstructed from the stored gradient statistics agree closely with the saved bases across 96 supplementary layer records.

\subsection{Update alignment in the three-rate comparison}
\label{app:study2_geometry}

We analyze Standard LoRA, Mean, and Second checkpoints on DINOv3 and \mbox{C-RADIOv3-B} at the shared learning rate of $0.01$ and under source-based selection over $\{0.003,0.01,0.03\}$. Across two backbones, two datasets, four targets, three seeds, three methods, and two learning-rate policies, the analysis comprises 288 policy-level evaluations corresponding to 237 unique saved checkpoints. Some checkpoints are shared between the two policies. The analysis also uses 144 source-basis sets, consisting of Mean, Second, and Random for each of the 48 target--seed source splits.

Effective weight updates are reconstructed as $\Delta W=(\alpha/r)BA$ for Standard LoRA and $\Delta W=(\alpha/r)UA$ for Mean and Second. Before projection, each fixed basis is orthonormalized using reduced QR in \texttt{float64}, without modifying the reconstructed update.

For each policy-level evaluation, we project the four adapted Standard LoRA matrices (\texttt{attn.qkv} and \texttt{attn.proj} in blocks 10 and 11) onto Mean, Second, and Random. We also project learned Mean and Second updates onto each other's bases. These comparisons yield
$96\times4\times3+96\times4\times2=1{,}920$
matrix-level projections (Tables~\ref{tab:study2_geom_full}--\ref{tab:study2_lr_policy_shift}).

\begin{table}[pos=!htbp]
\centering
\caption{Retention of learned Standard LoRA update energy in Mean, Second, and Random subspaces under equal-matrix and norm-weighted aggregation in the three-rate comparison. Each row summarizes 12 runs across four targets and three seeds. The M/S counts indicate the numbers of runs, targets, and seeds with higher retention in Mean and Second, respectively. Shared denotes the learning rate of $0.01$, and Selected denotes source-based selection over $\{0.003,0.01,0.03\}$.}
\label{tab:study2_geom_full}
\scriptsize
\setlength{\tabcolsep}{3.4pt}
\resizebox{\linewidth}{!}{%
\begin{tabular}{llllrrrrccc}
\toprule
Backbone & Dataset & Policy & Aggregation & Mean (\%) & Second (\%) & Random (\%) & Mean$-$Sec.\ (pp) & Runs (M/S) & Targets (M/S) & Seeds (M/S) \\
\midrule
DINOv3 & PACS & Shared 0.01 & Equal-matrix & 58.78 & 54.11 & 1.14 & $+4.66$ & 11/1 & 4/0 & 3/0 \\
DINOv3 & PACS & Shared 0.01 & Norm-weighted & 47.61 & 41.24 & 0.89 & $+6.37$ & 11/1 & 4/0 & 3/0 \\
DINOv3 & PACS & Selected & Equal-matrix & 51.35 & 46.95 & 1.23 & $+4.40$ & 12/0 & 4/0 & 3/0 \\
DINOv3 & PACS & Selected & Norm-weighted & 46.70 & 41.63 & 1.04 & $+5.07$ & 12/0 & 4/0 & 3/0 \\
DINOv3 & OfficeHome & Shared 0.01 & Equal-matrix & 31.74 & 28.52 & 1.28 & $+3.23$ & 12/0 & 4/0 & 3/0 \\
DINOv3 & OfficeHome & Shared 0.01 & Norm-weighted & 29.68 & 25.30 & 0.79 & $+4.38$ & 12/0 & 4/0 & 3/0 \\
DINOv3 & OfficeHome & Selected & Equal-matrix & 29.42 & 26.22 & 1.30 & $+3.20$ & 12/0 & 4/0 & 3/0 \\
DINOv3 & OfficeHome & Selected & Norm-weighted & 27.71 & 23.47 & 0.84 & $+4.23$ & 12/0 & 4/0 & 3/0 \\
\midrule
\mbox{C-RADIOv3-B} & PACS & Shared 0.01 & Equal-matrix & 61.34 & 63.58 & 0.68 & $-2.24$ & 3/9 & 0/4 & 0/3 \\
\mbox{C-RADIOv3-B} & PACS & Shared 0.01 & Norm-weighted & 59.86 & 62.68 & 0.47 & $-2.82$ & 3/9 & 0/4 & 0/3 \\
\mbox{C-RADIOv3-B} & PACS & Selected & Equal-matrix & 51.52 & 53.00 & 0.70 & $-1.48$ & 2/10 & 0/4 & 0/3 \\
\mbox{C-RADIOv3-B} & PACS & Selected & Norm-weighted & 46.03 & 47.39 & 0.50 & $-1.36$ & 3/9 & 0/4 & 1/2 \\
\mbox{C-RADIOv3-B} & OfficeHome & Shared 0.01 & Equal-matrix & 30.54 & 32.85 & 0.65 & $-2.30$ & 1/11 & 0/4 & 0/3 \\
\mbox{C-RADIOv3-B} & OfficeHome & Shared 0.01 & Norm-weighted & 43.52 & 45.10 & 0.37 & $-1.58$ & 2/10 & 1/3 & 0/3 \\
\mbox{C-RADIOv3-B} & OfficeHome & Selected & Equal-matrix & 18.53 & 19.68 & 0.65 & $-1.16$ & 3/9 & 1/3 & 0/3 \\
\mbox{C-RADIOv3-B} & OfficeHome & Selected & Norm-weighted & 22.22 & 22.62 & 0.35 & $-0.40$ & 6/6 & 3/1 & 1/2 \\
\bottomrule
\end{tabular}}
\end{table}

\begin{table}[pos=!htbp]
\centering
\caption{Directed update retention and unweighted basis overlap between Mean and Second in the three-rate comparison (12 runs per row). Each arrow denotes projection of the learned updates of the first method onto the fixed basis of the second. Directed retention is reported as equal-matrix / norm-weighted percentages (eq.\ / wt.). Basis overlap depends only on the fixed source bases and is therefore unchanged across learning-rate policies.}
\label{tab:study2_mean_second}
\small
\setlength{\tabcolsep}{4pt}
\resizebox{\linewidth}{!}{%
\begin{tabular}{lllrrr}
\toprule
Backbone & Dataset & Policy & $\mathrm{Mean}\!\to\!\mathrm{Second}$ (eq.\ / wt.) & $\mathrm{Second}\!\to\!\mathrm{Mean}$ (eq.\ / wt.) & Overlap (\%) \\
\midrule
DINOv3 & PACS & Shared 0.01 & 80.60 / 83.23 & 80.32 / 82.58 & 74.39 \\
DINOv3 & PACS & Selected & 80.57 / 83.29 & 78.76 / 80.76 & 74.39 \\
DINOv3 & OfficeHome & Shared 0.01 & 70.95 / 71.82 & 71.68 / 73.24 & 62.22 \\
DINOv3 & OfficeHome & Selected & 70.95 / 71.82 & 71.68 / 73.24 & 62.22 \\
\midrule
\mbox{C-RADIOv3-B} & PACS & Shared 0.01 & 90.33 / 90.98 & 88.23 / 87.97 & 75.45 \\
\mbox{C-RADIOv3-B} & PACS & Selected & 92.22 / 92.17 & 88.53 / 87.80 & 75.45 \\
\mbox{C-RADIOv3-B} & OfficeHome & Shared 0.01 & 77.00 / 79.99 & 72.14 / 74.60 & 58.78 \\
\mbox{C-RADIOv3-B} & OfficeHome & Selected & 76.61 / 79.74 & 72.70 / 75.76 & 58.78 \\
\bottomrule
\end{tabular}}
\end{table}

\begin{table}[pos=!htbp]
\centering
\caption{Differences in update-energy retention between source-selected and shared learning-rate policies in the three-rate comparison (Selected minus Shared~$0.01$, in pp). Each entry reports the equal-matrix / norm-weighted difference. Shared checkpoints denotes the number of target--seed configurations, out of 12 per method, for which both policies select the same saved checkpoint. Std and Sec.\ denote Standard LoRA and Second, respectively.}
\label{tab:study2_lr_policy_shift}
\scriptsize
\setlength{\tabcolsep}{4pt}
\resizebox{\linewidth}{!}{%
\begin{tabular}{llrrrc}
\toprule
Backbone & Dataset & $\mathrm{Std}\!\to\!\mathrm{Mean}$ (eq.\ / wt.) & $\mathrm{Std}\!\to\!\mathrm{Second}$ (eq.\ / wt.) & $\mathrm{Mean}\!\to\!\mathrm{Second}$ (eq.\ / wt.) & Shared checkpoints (Std / Mean / Sec.) \\
\midrule
DINOv3 & PACS & $-7.43$ / $-0.91$ & $-7.17$ / $+0.39$ & $-0.03$ / $+0.06$ & 0/12, 3/12, 3/12 \\
DINOv3 & OfficeHome & $-2.32$ / $-1.97$ & $-2.29$ / $-1.82$ & $+0.00$ / $+0.00$ & 9/12, 12/12, 12/12 \\
\midrule
\mbox{C-RADIOv3-B} & PACS & $-9.82$ / $-13.83$ & $-10.59$ / $-15.29$ & $+1.89$ / $+1.19$ & 6/12, 0/12, 0/12 \\
\mbox{C-RADIOv3-B} & OfficeHome & $-12.02$ / $-21.30$ & $-13.16$ / $-22.48$ & $-0.40$ / $-0.25$ & 0/12, 3/12, 3/12 \\
\bottomrule
\end{tabular}}
\end{table}

\paragraph{Variation across targets, seeds, and layers}
At the dataset level, Standard LoRA retention favors Mean over Second on DINOv3 by $3.20$--$6.37\pp$, whereas the Mean--Second retention differences on \mbox{C-RADIOv3-B} range from $-2.82$ to $-0.40\pp$. These aggregate comparisons do not imply the same ordering for every target, seed, or layer (Table~\ref{tab:study2_geom_full}).

On \mbox{C-RADIOv3-B} OfficeHome under source-selected rates and norm weighting, six runs favor Mean and six favor Second. Three of the four target means favor Mean (Art: $+0.22\pp$, Clipart: $+0.88\pp$, Real World: $+2.90\pp$), but the negative difference on Product ($-5.59\pp$) reverses the dataset average. On \mbox{C-RADIOv3-B} PACS under the same policy and aggregation, seed~2 favors Mean by $0.12\pp$.

Layer-level comparisons also exhibit reversals. The Mean--Second retention difference is $-0.10\pp$ for DINOv3 PACS block-11 \texttt{attn.proj} at the shared learning rate, and $+0.27\pp$ for \mbox{C-RADIOv3-B} OfficeHome block-10 \texttt{attn.qkv} under source-selected rates.

\paragraph{Effect of learning-rate selection and aggregation}
Standard LoRA retention in Mean is lower under source-selected rates than at the shared learning rate across all four backbone--dataset combinations. The largest decrease occurs on \mbox{C-RADIOv3-B} OfficeHome ($-12.02\pp$ under equal-matrix aggregation and $-21.30\pp$ under norm weighting). Retention in Second generally follows the same pattern, with one exception: norm-weighted retention on DINOv3 PACS increases by $0.39\pp$ (Table~\ref{tab:study2_lr_policy_shift}).

For DINOv3 OfficeHome, both Mean and Second select $0.01$ on all 12 target--seed runs, so their directed retention is unchanged between the two policies.

Norm-weighted aggregation gives greater influence to matrices with larger squared Frobenius norms. At the shared learning rate, Standard LoRA retention in Mean increases from $30.54\%$ to $43.52\%$ on \mbox{C-RADIOv3-B} OfficeHome when moving from equal-matrix to norm-weighted aggregation, but decreases from $58.78\%$ to $47.61\%$ on DINOv3 PACS. Changing the aggregation scheme reverses the cross-backbone ordering of retention in Mean on OfficeHome at the shared learning rate and on PACS under source-selected rates.

\paragraph{Directed retention and basis overlap}
In Table~\ref{tab:study2_mean_second}, directed retention between learned Mean and Second updates exceeds unweighted basis overlap in all eight backbone--dataset--policy combinations. Basis overlap weights all basis directions equally, whereas directed retention also depends on the distribution of learned update energy across those directions. The observed differences indicate preferential energy concentration along directions with greater overlap.

Because the analysis lacks a spectral-weighted initial reference, it cannot determine whether this concentration develops during training. The exclusion of classifier updates also limits the comparison to adapter geometry rather than functional similarity between the adapted models.

\paragraph{Correlation with target accuracy}
For each backbone and learning-rate policy, we compute descriptive Pearson correlations between Standard LoRA retention in Mean and the corresponding Mean--Random target accuracy differences across eight target means from PACS and OfficeHome. The correlations under equal-matrix and norm-weighted aggregation, respectively, are:
\begin{itemize}
    \item DINOv3, shared learning rate ($0.01$): $0.225$ and $-0.010$.
    \item DINOv3, source-selected learning rates: $0.379$ and $0.440$.
    \item \mbox{C-RADIOv3-B}, shared learning rate ($0.01$): $0.251$ and $0.549$.
    \item \mbox{C-RADIOv3-B}, source-selected learning rates: $0.453$ and $0.367$.
\end{itemize}
The association depends on the backbone, learning-rate policy, and aggregation scheme. With eight target means per backbone and policy, these correlations describe the evaluated settings rather than out-of-sample predictive performance.

\FloatBarrier
\subsection{Component-wise analysis of fused \texorpdfstring{\textup{\texttt{attn.qkv}}}{attn.qkv} projections}
\label{app:diag_qkv}

Each fused \texttt{attn.qkv} matrix has shape $3d\times d$, with $d=384$ on DINOv3 and $d=768$ on \mbox{C-RADIOv3-B}. Following Section~\ref{sec:geometry}, we partition the output rows into contiguous slices $Q:[0,d)$, $K:[d,2d)$, and $V:[2d,3d)$.

The analysis covers the 144 source-basis sets from the three-rate comparison (288 fused QKV basis--block pairs) and the 237 unique saved checkpoints described in Appendix~\ref{app:study2_geometry}. Each checkpoint contains two fused QKV update matrices. Restricting the policy-level projection comparisons to these two matrices gives
$96\times2\times3+96\times2\times2=960$
QKV projection evaluations.

All evaluated basis slices have full column rank 8, so reduced QR yields an orthonormal basis for each slice's column space without introducing additional directions. The energy-weighted sum of the slice-level joint reconstruction scores recovers whole-matrix QKV retention exactly (Equation~\ref{eq:qkv_decomp}). Independent-slice projection permits separate coordinate matrices for Query, Key, and Value, with $3rd$ rather than $rd$ coordinate degrees of freedom. The resulting fusion coupling penalty measures the reconstruction cost of sharing coordinates rather than the performance difference between parameter-matched trained adapters.

Tables~\ref{tab:diag_app_qkv_eq} and~\ref{tab:diag_app_qkv_nw} use the following quantities:
\begin{itemize}
    \item \emph{Fused}: whole-matrix retention $R_{\mathrm{qkv}}$.
    \item \emph{OutC}: the contribution of slice $c$ to projected output energy, $\|P_c\|_F^2/\|\Delta W\|_F^2$.
    \item \emph{$R^2$C}: the energy-weighted joint reconstruction contribution $w_cR_c^{\mathrm{joint}\text{-}R^2}$.
    \item \emph{Joint score}: the slice-level joint reconstruction score $R_c^{\mathrm{joint}\text{-}R^2}$ defined in Equation~\ref{eq:qkv_decomp}.
    \item \emph{Indep.}: independent-slice retention $R_c^{\mathrm{indep}}=\|Q_c^\top\Delta W_c\|_F^2/\|\Delta W_c\|_F^2$.
    \item \emph{Unfused}: energy-weighted independent-slice retention $\sum_c w_cR_c^{\mathrm{indep}}$.
    \item \emph{Gap}: the fusion coupling penalty $\text{Unfused}-\text{Fused}$.
\end{itemize}
Both \emph{OutC} and \emph{$R^2$C} sum to \emph{Fused} across the three slices, although their individual component contributions need not agree.

Table~\ref{tab:diag_app_qkv_basis_dw} reports basis and learned update energy shares. Tables~\ref{tab:diag_app_qkv_eq} and~\ref{tab:diag_app_qkv_nw} give the complete 24-row equal-matrix and norm-weighted decompositions. Table~\ref{tab:diag_app_qkv_blocks} separates blocks 10 and 11 in panel~(a) and reports the contributions of $Q$, $K$, $V$, and \texttt{attn.proj} within the four-matrix norm-weighted analysis in panel~(b).

\begin{table}[pos=!htbp]
\centering
\caption{Component-wise energy shares in fused QKV bases and learned updates in the three-rate comparison. \textbf{(a)} Source-basis energy share $e_c(U)=\|U_c\|_F^2/r$ across the 144 source-basis sets, reported as mean $\pm$ SD over blocks 10 and 11 (24 basis--block pairs per row) and separately for each block. \textbf{(b)} Learned update energy share $w_c(\Delta W)=\|\Delta W_c\|_F^2/\|\Delta W\|_F^2$ for Standard LoRA and Mean (12 runs per method per row). EQ and NW denote equal-matrix and norm-weighted aggregation, respectively. Block-specific shares use equal-matrix aggregation. Shared denotes the learning rate of $0.01$, and Selected denotes source-based selection over $\{0.003,0.01,0.03\}$.}
\label{tab:diag_app_qkv_basis_dw}
\small
\setlength{\tabcolsep}{3.0pt}

\vspace{4pt}
\textbf{(a) Source-basis energy shares (\%)}\\[2pt]
\resizebox{\linewidth}{!}{%
\begin{tabular}{lllccccc}
\toprule
Backbone & Dataset & Basis & Q (\% $\pm$ SD) & K (\% $\pm$ SD) & V (\% $\pm$ SD) & Block 10 Q/K/V (\%) & Block 11 Q/K/V (\%) \\
\midrule
DINOv3 & PACS & Mean & $17.48\pm5.05$ & $34.00\pm9.18$ & $48.52\pm4.57$ & 22.36 / 25.34 / 52.29 & 12.60 / 42.65 / 44.75 \\
DINOv3 & PACS & Second & $12.92\pm6.37$ & $29.35\pm7.39$ & $57.73\pm10.89$ & 8.17 / 24.00 / 67.83 & 17.67 / 34.70 / 47.63 \\
DINOv3 & PACS & Random & $33.44\pm0.39$ & $32.92\pm0.34$ & $33.64\pm0.63$ & 33.11 / 32.74 / 34.16 & 33.77 / 33.11 / 33.12 \\
\addlinespace[2pt]
DINOv3 & OfficeHome & Mean & $20.11\pm7.61$ & $43.52\pm15.32$ & $36.37\pm8.02$ & 27.54 / 28.77 / 43.69 & 12.68 / 58.27 / 29.05 \\
DINOv3 & OfficeHome & Second & $21.96\pm6.14$ & $44.53\pm21.76$ & $33.51\pm26.87$ & 17.03 / 23.38 / 59.59 & 26.90 / 65.68 / 7.43 \\
DINOv3 & OfficeHome & Random & $33.44\pm0.39$ & $32.92\pm0.34$ & $33.64\pm0.63$ & 33.11 / 32.74 / 34.16 & 33.77 / 33.11 / 33.12 \\
\midrule
\mbox{C-RADIOv3-B} & PACS & Mean & $23.86\pm9.95$ & $28.12\pm19.60$ & $48.02\pm12.17$ & 32.22 / 9.38 / 58.40 & 15.49 / 46.87 / 37.64 \\
\mbox{C-RADIOv3-B} & PACS & Second & $29.83\pm10.08$ & $23.73\pm18.17$ & $46.44\pm12.21$ & 37.07 / 6.37 / 56.56 & 22.60 / 41.09 / 36.31 \\
\mbox{C-RADIOv3-B} & PACS & Random & $33.30\pm0.64$ & $33.40\pm0.52$ & $33.30\pm0.45$ & 32.74 / 33.68 / 33.58 & 33.86 / 33.12 / 33.02 \\
\addlinespace[2pt]
\mbox{C-RADIOv3-B} & OfficeHome & Mean & $34.07\pm17.38$ & $30.40\pm23.14$ & $35.53\pm6.76$ & 50.58 / 7.91 / 41.51 & 17.56 / 52.89 / 29.55 \\
\mbox{C-RADIOv3-B} & OfficeHome & Second & $42.24\pm16.14$ & $31.81\pm26.77$ & $25.95\pm12.64$ & 56.84 / 5.90 / 37.26 & 27.63 / 57.72 / 14.64 \\
\mbox{C-RADIOv3-B} & OfficeHome & Random & $33.30\pm0.64$ & $33.40\pm0.52$ & $33.30\pm0.45$ & 32.74 / 33.68 / 33.58 & 33.86 / 33.12 / 33.02 \\
\bottomrule
\end{tabular}}

\vspace{5pt}
\textbf{(b) Learned update energy shares (\%)}\\[2pt]
\resizebox{\linewidth}{!}{%
\begin{tabular}{lllccccc}
\toprule
Policy & Backbone & Dataset & Std EQ Q/K/V & Std NW Q/K/V & Std Block 10 Q/K/V & Std Block 11 Q/K/V & Mean EQ Q/K/V \\
\midrule
Shared 0.01 & DINOv3 & PACS & 46.92 / 10.85 / 42.23 & 48.63 / 10.69 / 40.68 & 23.09 / 10.64 / 66.27 & 70.76 / 11.06 / 18.18 & 11.01 / 33.52 / 55.47 \\
Shared 0.01 & DINOv3 & OfficeHome & 33.05 / 19.44 / 47.51 & 32.58 / 19.50 / 47.92 & 34.28 / 14.85 / 50.87 & 31.82 / 24.03 / 44.15 & 16.27 / 51.42 / 32.31 \\
Shared 0.01 & \mbox{C-RADIOv3-B} & PACS & 35.34 / 43.49 / 21.17 & 39.18 / 38.39 / 22.43 & 56.90 / 8.11 / 34.99 & 13.77 / 78.88 / 7.35 & 24.41 / 41.22 / 34.38 \\
Shared 0.01 & \mbox{C-RADIOv3-B} & OfficeHome & 51.00 / 31.95 / 17.06 & 49.37 / 34.92 / 15.72 & 67.61 / 7.47 / 24.92 & 34.39 / 56.42 / 9.19 & 42.54 / 44.75 / 12.71 \\
\midrule
Selected & DINOv3 & PACS & 37.46 / 16.47 / 46.07 & 39.42 / 16.62 / 43.95 & 26.01 / 14.77 / 59.22 & 48.91 / 18.18 / 32.91 & 9.99 / 34.57 / 55.44 \\
Selected & DINOv3 & OfficeHome & 31.13 / 19.91 / 48.96 & 30.73 / 19.99 / 49.29 & 32.41 / 16.45 / 51.14 & 29.85 / 23.37 / 46.78 & 16.27 / 51.42 / 32.31 \\
Selected & \mbox{C-RADIOv3-B} & PACS & 34.66 / 41.74 / 23.60 & 39.53 / 35.10 / 25.37 & 54.80 / 10.53 / 34.67 & 14.53 / 72.94 / 12.53 & 27.91 / 41.99 / 30.10 \\
Selected & \mbox{C-RADIOv3-B} & OfficeHome & 41.19 / 31.03 / 27.77 & 40.39 / 31.50 / 28.10 & 51.56 / 8.91 / 39.53 & 30.83 / 53.15 / 16.02 & 43.01 / 44.16 / 12.84 \\
\bottomrule
\end{tabular}}
\end{table}

\begin{table}[pos=!htbp]
\centering
\caption{Retention and component-level reconstruction of fused QKV updates learned by Standard LoRA under equal-matrix aggregation in the three-rate comparison. Each row aggregates blocks 10 and 11 across 12 runs (four targets and three seeds). Shared denotes the learning rate of $0.01$, and Selected denotes source-based selection over $\{0.003,0.01,0.03\}$. Joint score and Indep.\ denote joint reconstruction scores and independent-slice retention, respectively. Gap denotes the fusion coupling penalty $R_{\mathrm{unfused}}-R_{\mathrm{qkv}}$. All quantities are defined in Appendix~\ref{app:diag_qkv}.}
\label{tab:diag_app_qkv_eq}
\small
\setlength{\tabcolsep}{2.5pt}
\resizebox{\linewidth}{!}{%
\begin{tabular}{llllrccccrr}
\toprule
Policy & Backbone & Dataset & Basis & Fused (\%) & OutC Q/K/V (pp) & $R^2$C Q/K/V (pp) & Joint score Q/K/V (\%) & Indep.\ Q/K/V (\%) & Unfused (\%) & Gap (pp) \\
\midrule
Shared 0.01 & DINOv3 & PACS & Mean & 45.08 & 17.02/7.44/20.62 & 17.20/7.10/20.77 & 37.22/64.52/50.54 & 48.05/73.40/55.22 & 52.81 & 7.74 \\
Shared 0.01 & DINOv3 & PACS & Second & 38.95 & 13.16/6.68/19.11 & 13.75/5.86/19.34 & 29.55/52.30/41.75 & 47.61/70.99/53.23 & 51.90 & 12.95 \\
Shared 0.01 & DINOv3 & PACS & Random & 0.84 & 0.29/0.28/0.28 & 0.73/-0.10/0.21 & 1.04/-1.10/-0.07 & 2.77/1.91/2.13 & 2.55 & 1.71 \\
Shared 0.01 & DINOv3 & OfficeHome & Mean & 27.09 & 3.79/9.01/14.29 & 4.16/8.57/14.36 & 12.37/37.32/30.55 & 16.38/44.50/32.85 & 30.61 & 3.52 \\
Shared 0.01 & DINOv3 & OfficeHome & Second & 22.50 & 2.83/10.64/9.03 & 3.40/7.68/11.42 & 10.17/33.51/23.90 & 15.72/44.86/30.98 & 29.58 & 7.08 \\
Shared 0.01 & DINOv3 & OfficeHome & Random & 0.67 & 0.22/0.22/0.23 & 0.17/-0.01/0.51 & 0.49/-0.03/1.08 & 1.67/2.33/2.49 & 2.16 & 1.49 \\
Shared 0.01 & \mbox{C-RADIOv3-B} & PACS & Mean & 54.54 & 16.68/31.12/6.74 & 17.21/31.85/5.48 & 36.20/48.01/19.19 & 49.36/62.36/36.36 & 62.40 & 7.86 \\
Shared 0.01 & \mbox{C-RADIOv3-B} & PACS & Second & 57.88 & 17.85/31.48/8.54 & 17.55/31.92/8.40 & 37.13/48.76/31.68 & 47.91/63.23/43.56 & 65.14 & 7.26 \\
Shared 0.01 & \mbox{C-RADIOv3-B} & PACS & Random & 0.29 & 0.10/0.10/0.10 & 0.12/0.12/0.04 & 0.17/-0.07/-0.20 & 1.11/0.87/1.11 & 0.91 & 0.62 \\
Shared 0.01 & \mbox{C-RADIOv3-B} & OfficeHome & Mean & 46.89 & 25.85/18.30/2.74 & 26.03/19.41/1.44 & 40.17/46.87/1.51 & 48.57/54.61/14.65 & 52.90 & 6.02 \\
Shared 0.01 & \mbox{C-RADIOv3-B} & OfficeHome & Second & 48.39 & 26.99/19.34/2.06 & 26.56/19.86/1.97 & 41.92/48.09/7.37 & 49.02/56.45/17.13 & 53.97 & 5.58 \\
Shared 0.01 & \mbox{C-RADIOv3-B} & OfficeHome & Random & 0.32 & 0.11/0.11/0.11 & 0.20/0.09/0.02 & 0.38/-0.31/-0.35 & 0.96/0.97/1.19 & 0.99 & 0.67 \\
\midrule
Selected & DINOv3 & PACS & Mean & 35.68 & 8.82/8.78/18.09 & 8.80/8.41/18.47 & 22.58/49.92/41.37 & 33.02/59.56/45.94 & 42.95 & 7.27 \\
Selected & DINOv3 & PACS & Second & 29.60 & 6.52/7.53/15.55 & 6.86/6.84/15.90 & 17.21/41.18/33.82 & 31.30/57.32/43.84 & 41.12 & 11.52 \\
Selected & DINOv3 & PACS & Random & 0.85 & 0.29/0.28/0.28 & 0.52/-0.03/0.36 & 1.13/-0.43/0.67 & 2.86/1.92/2.35 & 2.53 & 1.68 \\
Selected & DINOv3 & OfficeHome & Mean & 25.16 & 3.59/8.22/13.35 & 3.86/7.75/13.55 & 12.19/34.22/28.09 & 16.41/41.29/30.63 & 28.86 & 3.70 \\
Selected & DINOv3 & OfficeHome & Second & 20.78 & 2.76/9.75/8.26 & 3.22/6.91/10.65 & 10.19/30.59/21.59 & 15.58/41.87/28.99 & 27.97 & 7.20 \\
Selected & DINOv3 & OfficeHome & Random & 0.68 & 0.22/0.22/0.23 & 0.15/-0.01/0.53 & 0.47/-0.02/1.09 & 1.69/2.27/2.48 & 2.16 & 1.49 \\
Selected & \mbox{C-RADIOv3-B} & PACS & Mean & 39.90 & 11.92/22.61/5.36 & 12.36/23.44/4.09 & 27.11/36.54/16.03 & 39.56/51.56/30.20 & 48.59 & 8.69 \\
Selected & \mbox{C-RADIOv3-B} & PACS & Second & 41.42 & 12.51/22.97/5.94 & 12.54/23.18/5.70 & 27.52/35.59/23.03 & 38.54/52.81/34.16 & 50.29 & 8.87 \\
Selected & \mbox{C-RADIOv3-B} & PACS & Random & 0.32 & 0.11/0.11/0.11 & 0.12/0.12/0.08 & 0.15/-0.07/0.09 & 1.10/0.92/1.18 & 1.00 & 0.68 \\
Selected & \mbox{C-RADIOv3-B} & OfficeHome & Mean & 23.33 & 9.51/11.49/2.34 & 9.64/12.76/0.94 & 17.78/24.62/-0.93 & 26.30/35.33/10.56 & 30.66 & 7.32 \\
Selected & \mbox{C-RADIOv3-B} & OfficeHome & Second & 23.48 & 9.88/11.99/1.61 & 9.94/12.47/1.07 & 18.55/23.78/2.48 & 25.52/35.58/11.23 & 30.15 & 6.67 \\
Selected & \mbox{C-RADIOv3-B} & OfficeHome & Random & 0.31 & 0.10/0.10/0.10 & 0.14/0.10/0.07 & 0.31/-0.03/-0.03 & 0.94/1.01/1.24 & 1.03 & 0.71 \\
\bottomrule
\end{tabular}}
\end{table}

\begin{table}[pos=!htbp]
\centering
\caption{Retention and component-level reconstruction of fused QKV updates learned by Standard LoRA under norm-weighted aggregation in the three-rate comparison. Each row aggregates blocks 10 and 11 across 12 runs (four targets and three seeds). Shared denotes the learning rate of $0.01$, and Selected denotes source-based selection over $\{0.003,0.01,0.03\}$. Joint score and Indep.\ denote joint reconstruction scores and independent-slice retention, respectively. Gap denotes the fusion coupling penalty $R_{\mathrm{unfused}}-R_{\mathrm{qkv}}$. All quantities are defined in Appendix~\ref{app:diag_qkv}.}
\label{tab:diag_app_qkv_nw}
\small
\setlength{\tabcolsep}{2.5pt}
\resizebox{\linewidth}{!}{%
\begin{tabular}{llllrccccrr}
\toprule
Policy & Backbone & Dataset & Basis & Fused (\%) & OutC Q/K/V (pp) & $R^2$C Q/K/V (pp) & Joint score Q/K/V (\%) & Indep.\ Q/K/V (\%) & Unfused (\%) & Gap (pp) \\
\midrule
Shared 0.01 & DINOv3 & PACS & Mean & 45.18 & 17.47/7.57/20.14 & 17.68/7.12/20.38 & 36.62/66.42/50.04 & 48.97/74.75/53.10 & 53.33 & 8.15 \\
Shared 0.01 & DINOv3 & PACS & Second & 38.45 & 13.21/6.85/18.39 & 13.96/5.84/18.65 & 29.13/54.37/45.50 & 48.28/72.47/51.89 & 52.41 & 13.96 \\
Shared 0.01 & DINOv3 & PACS & Random & 0.85 & 0.29/0.28/0.28 & 0.79/-0.10/0.16 & 1.62/-0.96/0.37 & 3.33/1.83/2.01 & 2.64 & 1.78 \\
Shared 0.01 & DINOv3 & OfficeHome & Mean & 27.56 & 3.66/9.30/14.60 & 3.99/8.88/14.68 & 12.30/44.95/30.54 & 16.28/51.00/32.63 & 31.01 & 3.45 \\
Shared 0.01 & DINOv3 & OfficeHome & Second & 22.88 & 2.76/11.08/9.04 & 3.27/7.87/11.74 & 10.09/39.91/24.44 & 15.60/51.02/30.76 & 29.89 & 7.02 \\
Shared 0.01 & DINOv3 & OfficeHome & Random & 0.69 & 0.23/0.23/0.24 & 0.16/-0.03/0.57 & 0.48/-0.15/1.14 & 1.65/2.27/2.55 & 2.23 & 1.53 \\
Shared 0.01 & \mbox{C-RADIOv3-B} & PACS & Mean & 53.76 & 19.60/27.21/6.95 & 20.22/27.73/5.81 & 49.77/70.54/23.32 & 58.06/77.18/34.09 & 61.45 & 7.69 \\
Shared 0.01 & \mbox{C-RADIOv3-B} & PACS & Second & 57.13 & 20.82/27.54/8.77 & 20.48/27.83/8.83 & 50.70/70.72/37.27 & 57.78/78.72/44.76 & 64.18 & 7.05 \\
Shared 0.01 & \mbox{C-RADIOv3-B} & PACS & Random & 0.29 & 0.10/0.10/0.10 & 0.14/0.10/0.05 & 0.36/0.25/0.20 & 1.01/0.79/1.08 & 0.91 & 0.63 \\
Shared 0.01 & \mbox{C-RADIOv3-B} & OfficeHome & Mean & 46.30 & 23.60/20.06/2.64 & 23.84/21.29/1.17 & 47.05/61.19/7.92 & 53.37/66.05/16.89 & 52.47 & 6.17 \\
Shared 0.01 & \mbox{C-RADIOv3-B} & OfficeHome & Second & 47.82 & 24.71/21.19/1.92 & 24.34/21.77/1.72 & 48.16/62.70/11.59 & 53.62/67.97/19.30 & 53.52 & 5.70 \\
Shared 0.01 & \mbox{C-RADIOv3-B} & OfficeHome & Random & 0.32 & 0.11/0.11/0.11 & 0.19/0.11/0.01 & 0.38/0.31/0.03 & 0.91/0.99/1.19 & 0.99 & 0.67 \\
\midrule
Selected & DINOv3 & PACS & Mean & 36.68 & 9.21/9.65/17.81 & 9.21/9.06/18.41 & 22.83/55.42/41.92 & 33.78/64.53/45.98 & 44.35 & 7.67 \\
Selected & DINOv3 & PACS & Second & 29.96 & 6.75/8.43/14.78 & 7.22/7.41/15.33 & 17.93/46.42/34.79 & 31.93/63.10/43.83 & 42.52 & 12.56 \\
Selected & DINOv3 & PACS & Random & 0.88 & 0.30/0.29/0.29 & 0.61/-0.02/0.30 & 1.51/-0.29/0.67 & 3.26/1.89/2.28 & 2.61 & 1.73 \\
Selected & DINOv3 & OfficeHome & Mean & 25.65 & 3.48/8.53/13.65 & 3.71/8.09/13.85 & 12.10/40.36/28.15 & 16.27/46.55/30.52 & 29.29 & 3.63 \\
Selected & DINOv3 & OfficeHome & Second & 21.18 & 2.71/10.22/8.25 & 3.10/7.13/10.94 & 10.10/35.61/22.20 & 15.44/46.82/28.88 & 28.32 & 7.15 \\
Selected & DINOv3 & OfficeHome & Random & 0.70 & 0.23/0.23/0.24 & 0.14/-0.03/0.59 & 0.47/-0.12/1.16 & 1.68/2.23/2.57 & 2.23 & 1.53 \\
Selected & \mbox{C-RADIOv3-B} & PACS & Mean & 38.83 & 14.37/18.87/5.58 & 14.90/19.46/4.47 & 36.52/51.68/17.81 & 44.39/61.05/27.31 & 47.15 & 8.33 \\
Selected & \mbox{C-RADIOv3-B} & PACS & Second & 40.27 & 14.93/19.15/6.19 & 15.06/19.19/6.01 & 36.91/50.81/24.91 & 43.83/62.58/33.06 & 48.71 & 8.44 \\
Selected & \mbox{C-RADIOv3-B} & PACS & Random & 0.32 & 0.11/0.11/0.11 & 0.16/0.07/0.09 & 0.40/0.21/0.34 & 1.09/0.88/1.17 & 1.02 & 0.69 \\
Selected & \mbox{C-RADIOv3-B} & OfficeHome & Mean & 23.18 & 8.50/12.35/2.32 & 8.56/13.66/0.96 & 20.64/38.98/2.79 & 27.84/46.54/12.00 & 30.67 & 7.49 \\
Selected & \mbox{C-RADIOv3-B} & OfficeHome & Second & 23.60 & 9.04/12.98/1.57 & 9.09/13.42/1.09 & 21.72/37.78/4.66 & 27.20/46.12/12.35 & 30.30 & 6.70 \\
Selected & \mbox{C-RADIOv3-B} & OfficeHome & Random & 0.31 & 0.10/0.10/0.10 & 0.14/0.10/0.07 & 0.32/0.32/0.18 & 0.92/1.00/1.18 & 1.02 & 0.71 \\
\bottomrule
\end{tabular}}
\end{table}

\begin{table}[pos=!htbp]
\centering
\caption{Block-level reconstruction of fused QKV updates and their contributions to retention across all four adapted matrices in the three-rate comparison. \textbf{(a)} Reconstruction of Standard LoRA updates in Mean and Second bases, reported separately for blocks 10 and 11 under equal-matrix aggregation. Joint score and Indep.\ denote joint reconstruction scores and independent-slice retention, respectively; Gap denotes the fusion coupling penalty. \textbf{(b)} Norm-weighted retention in Mean across the four adapted matrices, together with component-wise update energy shares and retention contributions. The contributions from Q, K, V, and \texttt{attn.proj} sum to total retention up to rounding. Each row summarizes 12 runs across four targets and three seeds. Shared denotes the learning rate of $0.01$, and Selected denotes source-based selection over $\{0.003,0.01,0.03\}$. See Appendix~\ref{app:diag_qkv} for metric definitions.}
\label{tab:diag_app_qkv_blocks}
\small
\setlength{\tabcolsep}{2.6pt}

\vspace{4pt}
\textbf{(a) Block-level QKV reconstruction (Mean and Second)}\\[2pt]
\resizebox{\linewidth}{!}{%
\begin{tabular}{llllcrrrcc}
\toprule
Policy & Backbone & Dataset & Basis & Block & Fused (\%) & Unfused (\%) & Gap (pp) & Joint score Q/K/V (\%) & Indep.\ Q/K/V (\%) \\
\midrule
Shared 0.01 & DINOv3 & PACS & Mean & 10 & 44.98 & 49.41 & 4.43 & 38.36 / 47.90 / 46.52 & 47.15 / 57.64 / 48.66 \\
Shared 0.01 & DINOv3 & PACS & Mean & 11 & 45.17 & 56.22 & 11.05 & 36.08 / 81.14 / 54.55 & 48.96 / 89.15 / 61.78 \\
Shared 0.01 & DINOv3 & PACS & Second & 10 & 42.65 & 49.14 & 6.48 & 30.07 / 37.39 / 47.71 & 47.15 / 52.69 / 49.24 \\
Shared 0.01 & DINOv3 & PACS & Second & 11 & 35.25 & 54.67 & 19.42 & 29.02 / 67.20 / 35.80 & 48.07 / 89.28 / 57.21 \\
\addlinespace[2pt]
Shared 0.01 & DINOv3 & OfficeHome & Mean & 10 & 19.93 & 23.34 & 3.41 & 16.96 / 9.86 / 24.83 & 20.06 / 21.33 / 26.13 \\
Shared 0.01 & DINOv3 & OfficeHome & Mean & 11 & 34.25 & 37.88 & 3.63 & 7.77 / 64.78 / 36.27 & 12.71 / 67.68 / 39.57 \\
Shared 0.01 & DINOv3 & OfficeHome & Second & 10 & 17.36 & 22.71 & 5.35 & 12.62 / 9.23 / 22.90 & 20.26 / 22.21 / 24.53 \\
Shared 0.01 & DINOv3 & OfficeHome & Second & 11 & 27.65 & 36.45 & 8.80 & 7.72 / 57.78 / 24.89 & 11.17 / 67.51 / 37.44 \\
\addlinespace[2pt]
Shared 0.01 & \mbox{C-RADIOv3-B} & PACS & Mean & 10 & 42.64 & 50.57 & 7.93 & 53.36 / 17.37 / 23.83 & 59.18 / 42.17 / 32.84 \\
Shared 0.01 & \mbox{C-RADIOv3-B} & PACS & Mean & 11 & 66.45 & 74.24 & 7.79 & 19.04 / 78.64 / 14.55 & 39.54 / 82.55 / 39.88 \\
Shared 0.01 & \mbox{C-RADIOv3-B} & PACS & Second & 10 & 48.41 & 55.08 & 6.68 & 54.40 / 18.85 / 38.42 & 59.40 / 42.13 / 44.86 \\
Shared 0.01 & \mbox{C-RADIOv3-B} & PACS & Second & 11 & 67.34 & 75.19 & 7.85 & 19.86 / 78.66 / 24.93 & 36.42 / 84.32 / 42.26 \\
\addlinespace[2pt]
Shared 0.01 & \mbox{C-RADIOv3-B} & OfficeHome & Mean & 10 & 54.13 & 57.15 & 3.02 & 70.10 / 29.14 / 15.48 & 71.55 / 40.43 / 20.26 \\
Shared 0.01 & \mbox{C-RADIOv3-B} & OfficeHome & Mean & 11 & 39.65 & 48.66 & 9.01 & 10.24 / 64.60 / -12.47 & 25.60 / 68.80 / 9.04 \\
Shared 0.01 & \mbox{C-RADIOv3-B} & OfficeHome & Second & 10 & 54.98 & 58.21 & 3.23 & 70.84 / 30.02 / 16.84 & 72.12 / 42.19 / 22.58 \\
Shared 0.01 & \mbox{C-RADIOv3-B} & OfficeHome & Second & 11 & 41.80 & 49.73 & 7.93 & 13.00 / 66.17 / -2.11 & 25.93 / 70.71 / 11.68 \\
\midrule
Selected & DINOv3 & PACS & Mean & 10 & 31.89 & 37.10 & 5.21 & 22.35 / 33.36 / 35.51 & 32.32 / 43.60 / 37.58 \\
Selected & DINOv3 & PACS & Mean & 11 & 39.46 & 48.81 & 9.34 & 22.82 / 66.47 / 47.24 & 33.72 / 75.52 / 54.29 \\
Selected & DINOv3 & PACS & Second & 10 & 28.32 & 35.34 & 7.02 & 15.91 / 24.89 / 34.23 & 30.93 / 38.58 / 36.39 \\
Selected & DINOv3 & PACS & Second & 11 & 30.88 & 46.90 & 16.02 & 18.52 / 57.46 / 33.41 & 31.67 / 76.05 / 51.30 \\
\addlinespace[2pt]
Selected & DINOv3 & OfficeHome & Mean & 10 & 18.73 & 22.32 & 3.59 & 16.19 / 9.12 / 23.35 & 19.49 / 20.08 / 24.91 \\
Selected & DINOv3 & OfficeHome & Mean & 11 & 31.59 & 35.39 & 3.80 & 8.18 / 59.31 / 32.82 & 13.33 / 62.50 / 36.34 \\
Selected & DINOv3 & OfficeHome & Second & 10 & 16.51 & 21.92 & 5.41 & 12.15 / 8.57 / 21.74 & 19.35 / 21.39 / 23.69 \\
Selected & DINOv3 & OfficeHome & Second & 11 & 25.04 & 34.02 & 8.98 & 8.23 / 52.61 / 21.43 & 11.81 / 62.36 / 34.29 \\
\addlinespace[2pt]
Selected & \mbox{C-RADIOv3-B} & PACS & Mean & 10 & 30.79 & 39.03 & 8.25 & 40.19 / 12.11 / 18.76 & 46.21 / 36.40 / 26.10 \\
Selected & \mbox{C-RADIOv3-B} & PACS & Mean & 11 & 49.01 & 58.14 & 9.13 & 14.03 / 60.97 / 13.30 & 32.91 / 66.72 / 34.31 \\
Selected & \mbox{C-RADIOv3-B} & PACS & Second & 10 & 33.00 & 40.89 & 7.88 & 40.35 / 10.46 / 25.65 & 45.62 / 36.36 / 32.60 \\
Selected & \mbox{C-RADIOv3-B} & PACS & Second & 11 & 49.84 & 59.69 & 9.85 & 14.70 / 60.72 / 20.41 & 31.45 / 69.26 / 35.73 \\
\addlinespace[2pt]
Selected & \mbox{C-RADIOv3-B} & OfficeHome & Mean & 10 & 20.42 & 25.29 & 4.87 & 28.88 / 4.47 / 7.38 & 31.17 / 19.43 / 13.49 \\
Selected & \mbox{C-RADIOv3-B} & OfficeHome & Mean & 11 & 26.25 & 36.02 & 9.77 & 6.68 / 44.77 / -9.24 & 21.43 / 51.23 / 7.64 \\
Selected & \mbox{C-RADIOv3-B} & OfficeHome & Second & 10 & 20.15 & 25.28 & 5.13 & 28.98 / 4.05 / 7.09 & 31.26 / 20.66 / 13.55 \\
Selected & \mbox{C-RADIOv3-B} & OfficeHome & Second & 11 & 26.80 & 35.02 & 8.22 & 8.11 / 43.51 / -2.13 & 19.77 / 50.50 / 8.91 \\
\bottomrule
\end{tabular}}

\vspace{5pt}
\textbf{(b) Four-matrix retention and component contributions (Mean, norm-weighted)}\\[2pt]
\resizebox{\linewidth}{!}{%
\begin{tabular}{lllrcc}
\toprule
Policy & Backbone & Dataset & Total ret.\ (\%) & Update energy share Q/K/V/proj (\%) & Retention contribution Q/K/V/proj (pp) \\
\midrule
Shared 0.01 & DINOv3 & PACS & 47.61 & 45.2 / 9.9 / 37.7 / 7.2 & 16.3 / 7.0 / 18.7 / 5.6 \\
Shared 0.01 & DINOv3 & OfficeHome & 29.68 & 28.2 / 17.0 / 41.9 / 12.9 & 3.2 / 8.2 / 12.8 / 5.4 \\
Shared 0.01 & \mbox{C-RADIOv3-B} & PACS & 59.86 & 28.4 / 28.2 / 16.3 / 27.1 & 14.1 / 20.1 / 5.0 / 20.7 \\
Shared 0.01 & \mbox{C-RADIOv3-B} & OfficeHome & 43.52 & 45.0 / 31.8 / 14.2 / 9.0 & 21.5 / 18.2 / 2.4 / 1.4 \\
\midrule
Selected & DINOv3 & PACS & 46.70 & 29.8 / 12.1 / 33.0 / 25.2 & 7.2 / 7.2 / 13.4 / 18.9 \\
Selected & DINOv3 & OfficeHome & 27.71 & 26.0 / 16.9 / 41.7 / 15.4 & 2.9 / 7.4 / 11.7 / 5.7 \\
Selected & \mbox{C-RADIOv3-B} & PACS & 46.03 & 29.6 / 26.5 / 19.0 / 24.9 & 10.6 / 14.2 / 4.1 / 17.1 \\
Selected & \mbox{C-RADIOv3-B} & OfficeHome & 22.22 & 37.6 / 29.2 / 26.4 / 6.8 & 7.8 / 11.2 / 2.2 / 1.1 \\
\bottomrule
\end{tabular}}
\end{table}

\FloatBarrier
\subsection{Supplementary DINOv3 alignment experiments}
\label{app:update_diagnostic}

We additionally analyze DINOv3 checkpoints from the supplementary fixed-LR ($0.01$) experiments on PACS, OfficeHome, TerraIncognita, and VLCS. These experiments use separate data splits from the three-rate comparison. We project 48 Standard LoRA checkpoints onto Mean, Second, and Random across all 16 target domains. The comparison with \methodweight{} uses only the matched eight-target PACS/OfficeHome subset for which these bases were constructed (Table~\ref{tab:historical_geom_restored}).

Within this subset, equal-matrix and norm-weighted retention are $2.59\%$ and $2.40\%$ for \methodweight{}, compared with $1.25\%$ and $0.83\%$ for Random, $45.25\%$ and $38.13\%$ for Mean, and $41.69\%$ and $33.65\%$ for Second.

\begin{table}[pos=!htbp]
\centering
\caption{Post-hoc checkpoint projection of Standard LoRA update retention (\%) in the supplementary fixed-LR ($0.01$) DINOv3 experiments (48 checkpoints; equal-matrix / norm-weighted). \methodweight{} bases exist only for PACS and OfficeHome (24 runs) and are contrasted strictly within the matched 8-target subset rather than pooled over 16 targets.}
\label{tab:historical_geom_restored}
\scriptsize
\setlength{\tabcolsep}{4pt}
\resizebox{\textwidth}{!}{%
\begin{tabular}{lrcccc}
\toprule
Supplementary DINOv3 subset & Runs & Mean (eq.\ / wt.) & Second (eq.\ / wt.) & Random (eq.\ / wt.) & Weight-SVD (eq.\ / wt.) \\
\midrule
All 16 targets (4 datasets) & 48 & 45.66 / 39.71 & 39.37 / 32.34 & 1.27 / 0.85 & -- \\
Matched 8 targets (PACS+OH) & 24 & 45.25 / 38.13 & 41.69 / 33.65 & 1.25 / 0.83 & 2.59 / 2.40 \\
PACS (4 targets) & 12 & 57.27 / 45.71 & 53.98 / 41.59 & 1.29 / 0.85 & 2.14 / 2.17 \\
OfficeHome (4 targets) & 12 & 33.23 / 30.55 & 29.41 / 25.70 & 1.22 / 0.80 & 3.04 / 2.64 \\
TerraIncognita (4 targets) & 12 & 33.49 / 28.61 & 21.62 / 16.83 & 1.14 / 0.79 & -- \\
VLCS (4 targets) & 12 & 58.65 / 53.97 & 52.46 / 45.24 & 1.42 / 0.93 & -- \\
\bottomrule
\end{tabular}}
\end{table}

\begin{figure}[pos=!htbp]
\centering
\includegraphics[width=0.58\linewidth]{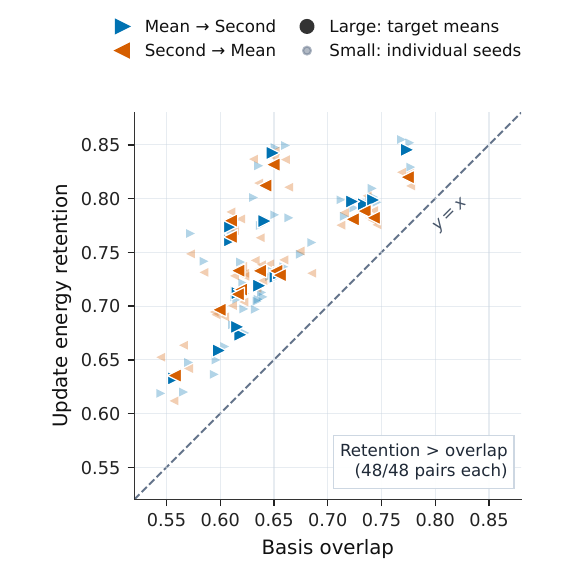}
\caption{Basis overlap and directed update energy retention between Mean and Second in the supplementary fixed-LR ($0.01$) DINOv3 experiments. Large markers represent three-seed means for the 16 targets, and small markers represent the 48 target--seed pairs, using equal-matrix aggregation over the four adapted matrices. Points above the dashed $y=x$ line indicate retention greater than unweighted basis overlap.}
\label{fig:retention_overlap}
\end{figure}

\begin{figure}[pos=!htbp]
\centering
\includegraphics[width=\linewidth]{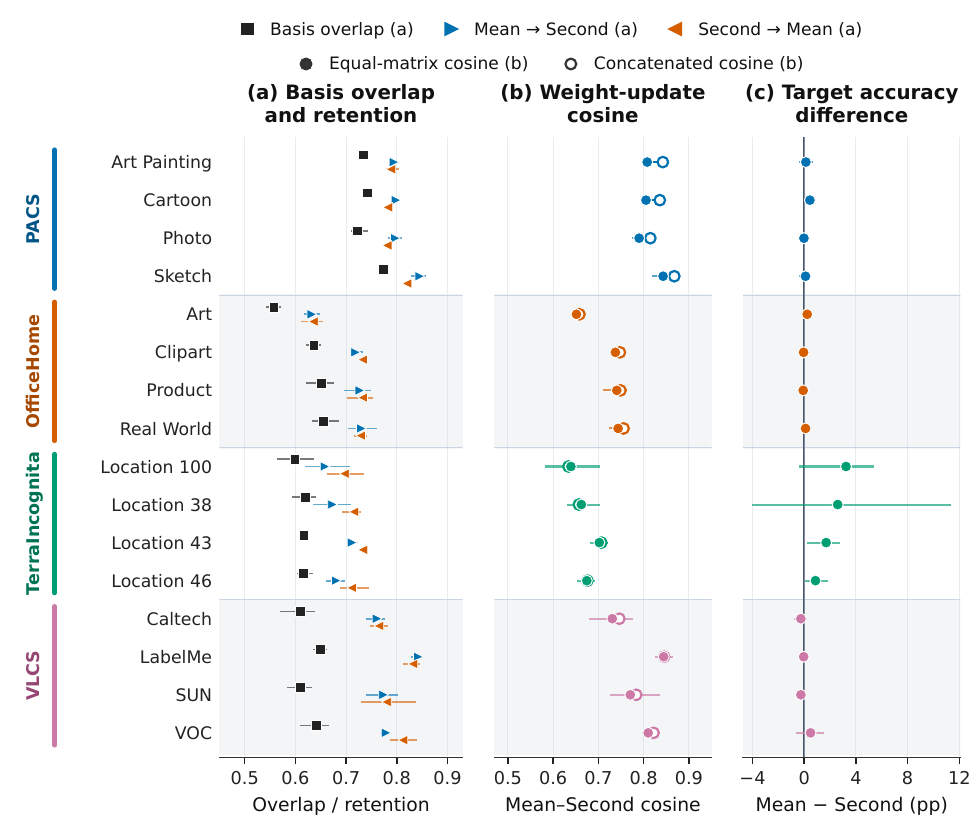}
\caption{Comparison of Mean and Second across 16 targets in the supplementary fixed-LR ($0.01$) DINOv3 experiments. \textbf{(a)} Basis overlap and directed update retention. \textbf{(b)} Learned weight-update cosine similarity under equal-matrix (filled) and concatenated (hollow) aggregation. \textbf{(c)} Held-out target accuracy differences. Points show three-seed target means, and horizontal segments show descriptive seed min--max ranges across panels (for equal-matrix cosine similarity in (b)).}
\label{fig:geometry_updates}
\end{figure}

\paragraph{Similarity between Mean and Second updates}
Figures~\ref{fig:retention_overlap} and~\ref{fig:geometry_updates} compare basis overlap, learned update similarity, and target accuracy differences across the 16 target domains. Unweighted basis overlap averages $0.652$ (range $0.557$--$0.774$), while equal-matrix cosine similarity between learned Mean and Second updates ranges from $0.639$ to $0.844$ across target means.

Directed retention averages $0.745$ for Mean $\to$ Second and $0.753$ for Second $\to$ Mean. It exceeds unweighted basis overlap in all 48 target--seed pairs in both directions, and in 184 of 192 and 191 of 192 individual matrices, respectively. Concatenated update-norm ratios range from $0.814$ to $1.177$ across target means and from $0.620$ to $1.702$ across individual target--seed pairs. Thus, substantial directional similarity can coexist with differences in update magnitude.

\FloatBarrier
\section{Additional Adapter, Rank, and Domain-Criterion Ablations}
\label{app:historical}
\suppressfloats[t]

The supplementary experiments at a shared learning rate of $0.01$ examine alternative adapter parameterizations, additional datasets, adapter rank, output-factor trainability, and domain-aware subspace criteria. These comparisons use different data splits or initialization streams from the main learning-rate and paired IID/OOD experiments and are therefore reported separately.

The PACS/OfficeHome comparison comprises 192 runs (120 reused and 72 additional runs), and the TerraIncognita/VLCS comparison comprises 168 runs, with Mean--PiCa as its originally specified primary contrast. The rank comparison comprises 288 observations, including 96 reused rank-8 runs, and the supplementary \mbox{C-RADIOv3-B} comparison comprises 168 runs. Several comparisons share baseline runs, so these counts overlap.

\paragraph{Additional adapter parameterizations}
\methodweight{} constructs the fixed output basis $U$ in Equation~\ref{eq:fixed_update} from the leading left singular vectors of $W_0$. SBoRA-FB instead uses a seeded subset of distinct standard basis vectors. Both match the trainable coordinate count of Mean and Random. In particular, comparing Mean with \methodweight{} contrasts source-gradient and pretrained-weight output subspaces under the same fixed-output parameterization.

For the trainable gradient-initialization comparison, we initialize $B=U_{\mathrm{second}}$ and $A=0$, and optimize both factors. LoRA-SB parameterizes the update as
$\Delta W=(\alpha/r)U_{\Delta,r}RV_{\Delta,r}^{\top}$,
where the fixed left and right singular vectors are obtained from the simulated first SGD update $-0.01\bar G$, and the trainable core $R\in\mathbb{R}^{r\times r}$ is initialized with the corresponding singular values. Unlike the other adapters, LoRA-SB starts from a nonzero effective update and differs in both input-side restrictions and the number of trainable coordinates.

\subsection{Additional dataset results}
\label{sec:replication}

Tables~\ref{tab:main} and~\ref{tab:replication} report dataset-level averages on PACS, OfficeHome, TerraIncognita, and VLCS. Paired target-level differences are provided in Tables~\ref{tab:paired} and~\ref{tab:replication_effects}, using the statistical conventions in Appendix~\ref{app:statistics}. Tables~\ref{tab:targets} and~\ref{tab:replication_targets} give per-target three-seed means and standard deviations.

Mean achieves positive dataset-level differences over Random but underperforms it on individual targets, including TerraIncognita Location~38 and VLCS Caltech. Mean also outperforms PiCa on seven of the eight TerraIncognita/VLCS targets, although the magnitude of the differences varies substantially across targets and the descriptive intervals are broad.

\begin{table}[pos=!htbp]
\centering
\caption{Supplementary fixed-LR ($0.01$) PACS/OfficeHome comparison on DINOv3: 192 runs at rank eight. Accuracy (\%) is the equal-target macro, mean $\pm$ sample SD over three seed-level macros. Adapter variables exclude the classifier.}
\label{tab:main}
\small
\setlength{\tabcolsep}{8pt}
\begin{tabular}{lrrr}
\toprule
Method & Adapter variables & PACS & OfficeHome \\
\midrule
Standard LoRA & 36,864 & $93.52\pm0.14$ & $78.25\pm0.07$ \\
Random & 12,288 & $91.77\pm0.28$ & $77.29\pm0.04$ \\
Weight-SVD & 12,288 & $91.70\pm0.20$ & $78.05\pm0.21$ \\
SBoRA-FB & 12,288 & $91.84\pm0.10$ & $77.11\pm0.19$ \\
PiCa & 12,288 & $93.39\pm0.19$ & $77.92\pm0.21$ \\
Mean & 12,288 & $93.98\pm0.41$ & $78.35\pm0.14$ \\
Second & 12,288 & $93.81\pm0.47$ & $78.29\pm0.23$ \\
LoRA-SB & 256 & $93.54\pm0.28$ & $77.73\pm0.16$ \\
\bottomrule
\end{tabular}
\end{table}

\begin{table}[pos=!htbp]
\centering
\caption{Supplementary fixed-LR ($0.01$) eight-target paired comparisons of Mean minus each comparator on DINOv3 (PACS and OfficeHome). Effects and intervals are pp; exact sign-flip tests are unadjusted. W/T/L uses a $\pm0.1$ pp descriptive band.}
\label{tab:paired}
\small
\resizebox{\textwidth}{!}{%
\begin{tabular}{lrrrrr}
\toprule
Comparator & Mean diff. & 95\% $t$ interval & Exact $p$ & Hier. bootstrap 95\% & W/T/L \\
\midrule
PiCa & 0.507 & $[0.109, 0.905]$ & 0.0234 & $[0.179, 0.838]$ & 5/3/0 \\
Random fixed & 1.637 & $[0.711, 2.562]$ & 0.0078 & $[0.926, 2.400]$ & 8/0/0 \\
Weight-SVD fixed & 1.286 & $[0.167, 2.406]$ & 0.0234 & $[0.464, 2.215]$ & 6/2/0 \\
Standard LoRA & 0.275 & $[-0.216, 0.766]$ & 0.2578 & $[-0.122, 0.697]$ & 4/3/1 \\
Second fixed & 0.109 & $[-0.032, 0.251]$ & 0.1016 & $[-0.021, 0.248]$ & 5/3/0 \\
LoRA-SB & 0.529 & $[0.045, 1.012]$ & 0.0234 & $[0.168, 0.949]$ & 6/1/1 \\
\bottomrule
\end{tabular}}
\end{table}

\begin{table}[pos=!htbp]
\centering
\caption{Additional-dataset comparison: 168 runs at rank eight, with checkpoints chosen on source data. Accuracy (\%) is the equal-target macro, mean $\pm$ sample SD over three seed-level macros. Adapter variables exclude the classifier.}
\label{tab:replication}
\small
\begin{tabular}{lrrr}
\toprule
Method & Adapter variables & TerraIncognita & VLCS \\
\midrule
Linear Probe & 0 & $47.07\pm0.73$ & $76.58\pm0.42$ \\
Standard LoRA & 36,864 & $46.69\pm0.53$ & $77.94\pm0.57$ \\
Random & 12,288 & $47.94\pm1.59$ & $77.14\pm0.34$ \\
PiCa & 12,288 & $43.05\pm2.05$ & $78.17\pm0.34$ \\
Mean & 12,288 & $48.08\pm1.47$ & $79.66\pm0.52$ \\
Second & 12,288 & $45.98\pm2.40$ & $79.67\pm0.88$ \\
LoRA-SB & 256 & $45.77\pm1.54$ & $79.54\pm0.15$ \\
\bottomrule
\end{tabular}
\end{table}

\begin{table}[pos=!htbp]
\centering
\caption{Additional-dataset paired effects (pp). First four rows: Mean minus comparator; final row: contrast as labeled. Contrasts were specified before evaluation; the $t$ intervals and exact sign-flip tests are post-hoc, unadjusted summaries over eight target means. $+/-$ counts target-effect signs.}
\label{tab:replication_effects}
\small
\begin{tabular}{lrrrr}
\toprule
Comparator / contrast & Mean & 95\% $t$ interval & Exact $p$ & $+/-$ \\
\midrule
PiCa & $+3.263$ & $[-0.557, 7.084]$ & 0.0312 & 7/1 \\
Standard LoRA & $+1.555$ & $[-0.225, 3.335]$ & 0.0547 & 6/2 \\
Second & $+1.044$ & $[-0.075, 2.162]$ & 0.0781 & 5/3 \\
Random & $+1.333$ & $[-2.418, 5.084]$ & 0.4062 & 6/2 \\
Second $-$ PiCa & $+2.219$ & $[-0.981, 5.420]$ & 0.1094 & 6/2 \\
\bottomrule
\end{tabular}
\end{table}

\begin{table}[pos=!htbp]
\centering
\caption{Supplementary fixed-LR ($0.01$) DINOv3 target accuracies (\%) on PACS and OfficeHome, mean $\pm$ sample SD over three seeds.}
\label{tab:targets}
\small
\setlength{\tabcolsep}{5pt}
\begin{tabular}{lrrrr}
\toprule
Method & Target 1 & Target 2 & Target 3 & Target 4 \\
\midrule
\multicolumn{5}{l}{\textbf{PACS}} \\
Method & art\_painting & cartoon & photo & sketch \\
Standard LoRA & 95.31$\,\pm\,$0.55 & 93.10$\,\pm\,$0.62 & 98.96$\,\pm\,$0.30 & 86.71$\,\pm\,$1.09 \\
Random & 94.47$\,\pm\,$0.42 & 91.08$\,\pm\,$0.37 & 95.47$\,\pm\,$1.26 & 86.04$\,\pm\,$1.58 \\
Weight-SVD & 94.51$\,\pm\,$0.55 & 90.70$\,\pm\,$0.60 & 95.29$\,\pm\,$0.70 & 86.31$\,\pm\,$1.43 \\
SBoRA-FB & 94.84$\,\pm\,$0.41 & 90.71$\,\pm\,$0.41 & 95.97$\,\pm\,$0.46 & 85.86$\,\pm\,$1.42 \\
PiCa & 95.95$\,\pm\,$0.15 & 92.46$\,\pm\,$0.49 & 98.12$\,\pm\,$0.24 & 87.05$\,\pm\,$0.98 \\
Mean & 96.71$\,\pm\,$0.16 & 93.19$\,\pm\,$0.51 & 98.92$\,\pm\,$0.06 & 87.09$\,\pm\,$1.40 \\
Second & 96.58$\,\pm\,$0.35 & 92.75$\,\pm\,$0.56 & 98.94$\,\pm\,$0.09 & 86.99$\,\pm\,$1.75 \\
LoRA-SB & 96.66$\,\pm\,$0.18 & 92.24$\,\pm\,$1.08 & 98.52$\,\pm\,$0.27 & 86.73$\,\pm\,$1.14 \\
\multicolumn{5}{l}{\textbf{OfficeHome}} \\
Method & Art & Clipart & Product & Real World \\
Standard LoRA & 79.73$\,\pm\,$0.43 & 64.00$\,\pm\,$0.38 & 83.07$\,\pm\,$0.26 & 86.22$\,\pm\,$0.37 \\
Random & 77.78$\,\pm\,$0.13 & 62.86$\,\pm\,$0.04 & 82.56$\,\pm\,$0.32 & 85.95$\,\pm\,$0.25 \\
Weight-SVD & 79.37$\,\pm\,$0.21 & 63.31$\,\pm\,$0.27 & 83.18$\,\pm\,$0.47 & 86.34$\,\pm\,$0.17 \\
SBoRA-FB & 78.02$\,\pm\,$0.14 & 62.37$\,\pm\,$0.45 & 82.27$\,\pm\,$0.61 & 85.78$\,\pm\,$0.17 \\
PiCa & 78.97$\,\pm\,$0.23 & 63.28$\,\pm\,$0.16 & 83.12$\,\pm\,$0.47 & 86.31$\,\pm\,$0.15 \\
Mean & 80.29$\,\pm\,$0.13 & 63.36$\,\pm\,$0.38 & 83.49$\,\pm\,$0.26 & 86.25$\,\pm\,$0.18 \\
Second & 80.06$\,\pm\,$0.07 & 63.41$\,\pm\,$0.49 & 83.57$\,\pm\,$0.25 & 86.14$\,\pm\,$0.27 \\
LoRA-SB & 78.60$\,\pm\,$0.06 & 63.47$\,\pm\,$0.15 & 82.80$\,\pm\,$0.54 & 86.05$\,\pm\,$0.25 \\
\bottomrule
\end{tabular}
\end{table}

\begin{table}[pos=!htbp]
\centering
\caption{Supplementary fixed-LR ($0.01$) DINOv3 target accuracies (\%) on TerraIncognita and VLCS, mean $\pm$ sample SD over three seeds.}
\label{tab:replication_targets}
\small
\setlength{\tabcolsep}{5pt}
\begin{tabular}{lrrrr}
\toprule
Method & Target 1 & Target 2 & Target 3 & Target 4 \\
\midrule
\multicolumn{5}{l}{\textbf{TerraIncognita}} \\
Method & location\_100 & location\_38 & location\_43 & location\_46 \\
Linear Probe & 62.68$\,\pm\,$1.21 & 35.15$\,\pm\,$2.99 & 48.88$\,\pm\,$0.67 & 41.58$\,\pm\,$0.55 \\
Standard LoRA & 60.96$\,\pm\,$3.28 & 26.35$\,\pm\,$1.54 & 54.42$\,\pm\,$0.86 & 45.04$\,\pm\,$0.86 \\
Random & 60.27$\,\pm\,$1.54 & 38.59$\,\pm\,$5.97 & 50.47$\,\pm\,$0.72 & 42.42$\,\pm\,$0.43 \\
PiCa & 48.86$\,\pm\,$4.73 & 29.65$\,\pm\,$2.52 & 52.76$\,\pm\,$1.19 & 40.92$\,\pm\,$0.58 \\
Mean & 62.52$\,\pm\,$4.33 & 30.57$\,\pm\,$1.08 & 54.70$\,\pm\,$0.57 & 44.54$\,\pm\,$1.60 \\
Second & 59.28$\,\pm\,$5.16 & 27.97$\,\pm\,$7.10 & 53.00$\,\pm\,$1.65 & 43.67$\,\pm\,$1.86 \\
LoRA-SB & 55.81$\,\pm\,$1.33 & 30.12$\,\pm\,$5.87 & 53.34$\,\pm\,$0.17 & 43.82$\,\pm\,$1.24 \\
\multicolumn{5}{l}{\textbf{VLCS}} \\
Method & C & L & S & V \\
Linear Probe & 98.56$\,\pm\,$0.65 & 61.86$\,\pm\,$0.43 & 75.56$\,\pm\,$1.58 & 70.34$\,\pm\,$0.31 \\
Standard LoRA & 96.30$\,\pm\,$0.64 & 66.08$\,\pm\,$0.17 & 77.66$\,\pm\,$2.26 & 71.72$\,\pm\,$1.06 \\
Random & 98.52$\,\pm\,$0.51 & 62.81$\,\pm\,$0.21 & 76.15$\,\pm\,$2.05 & 71.07$\,\pm\,$0.68 \\
PiCa & 97.71$\,\pm\,$1.27 & 64.68$\,\pm\,$1.11 & 77.56$\,\pm\,$1.64 & 72.71$\,\pm\,$1.26 \\
Mean & 96.18$\,\pm\,$0.68 & 66.67$\,\pm\,$0.78 & 78.66$\,\pm\,$0.84 & 77.12$\,\pm\,$1.85 \\
Second & 96.44$\,\pm\,$1.03 & 66.70$\,\pm\,$0.71 & 78.92$\,\pm\,$0.98 & 76.63$\,\pm\,$2.82 \\
LoRA-SB & 97.53$\,\pm\,$0.85 & 65.73$\,\pm\,$1.11 & 77.93$\,\pm\,$1.35 & 76.99$\,\pm\,$1.73 \\
\bottomrule
\end{tabular}
\end{table}

\FloatBarrier
\subsection{Supplementary \mbox{C-RADIOv3-B}, rank, and factor-trainability comparisons}
\label{sec:sensitivity}
\suppressfloats[t]

At the shared learning rate of $0.01$, PiCa achieves the highest target accuracy on both PACS and OfficeHome in the supplementary \mbox{C-RADIOv3-B} comparison, with a linear probe serving as the frozen-feature baseline (Tables~\ref{tab:radio_matched}--\ref{tab:radio_effects}). Per-target accuracies and paired differences are reported in Tables~\ref{tab:radio_targets} and~\ref{tab:radio_target_effects}. The initialization and data-stream configuration differ from those of the main three-rate comparison.

\begin{table}[pos=!htbp]
\centering
\caption{Supplementary fixed-LR ($0.01$) two-backbone comparison: accuracy (\%), averaging three seeds within each of four PACS and four OfficeHome targets. Eight is the equally weighted eight-target mean. DINOv3 results are reused from Table~\ref{tab:main}; the C-RADIOv3-B comparison contains 168 runs. All adapters have rank eight; Linear Probe has no adapter rank.}
\label{tab:radio_matched}
\small
\begin{tabular}{lrrrrrr}
\toprule
& \multicolumn{3}{c}{DINOv3 ViT-S/16} & \multicolumn{3}{c}{C-RADIOv3-B} \\ Method & PACS & OH & Eight & PACS & OH & Eight \\
\midrule
Linear Probe & 91.214 & 76.760 & 83.987 & 96.344 & 87.453 & 91.899 \\
Standard LoRA & 93.523 & 78.254 & 85.889 & 96.483 & 87.654 & 92.068 \\
Random & 91.766 & 77.288 & 84.527 & 96.303 & 87.704 & 92.003 \\
PiCa & 93.395 & 77.918 & 85.657 & 96.976 & 88.103 & 92.540 \\
Mean & 93.978 & 78.350 & 86.164 & 96.145 & 87.502 & 91.823 \\
Second & 93.814 & 78.295 & 86.054 & 96.369 & 87.538 & 91.953 \\
LoRA-SB & 93.538 & 77.731 & 85.635 & 96.257 & 87.473 & 91.865 \\
\bottomrule
\end{tabular}
\end{table}

\begin{table}[pos=!htbp]
\centering
\caption{Matched method-relative effects (pp) in the supplementary fixed-LR ($0.01$) comparison. DINO column: eight-target macro. C-RADIOv3-B intervals are descriptive paired $t$ intervals over eight target means ($df=7$), not significance decisions. RADIO LOTO gives descriptive leave-one-target-out ranges across eight domain units (none flip sign; uncomputed contrasts marked ---). $+$/tie/$-$ uses the descriptive $\pm0.100\pp$ band; no equivalence or non-inferiority test.}
\label{tab:radio_effects}
\scriptsize
\setlength{\tabcolsep}{3.2pt}
\resizebox{\textwidth}{!}{%
\begin{tabular}{@{}lrrrrrrr@{}}
\toprule
Contrast & DINO & RADIO PACS & RADIO OH & RADIO eight & RADIO 95\% ref. & RADIO LOTO & $+$/tie/$-$ \\
\midrule
Mean $-$ Second & $+0.109$ & $-0.224$ & $-0.036$ & $-0.130$ & $[-0.492,0.231]$ & $[-0.237,-0.045]$ & 2/1/5 \\
Mean $-$ PiCa & $+0.507$ & $-0.831$ & $-0.602$ & $-0.716$ & $[-1.369,-0.064]$ & $[-0.827,-0.517]$ & 0/2/6 \\
Mean $-$ Standard LoRA & $+0.275$ & $-0.338$ & $-0.152$ & $-0.245$ & $[-0.881,0.391]$ & $[-0.385,-0.069]$ & 4/0/4 \\
Mean $-$ Random & $+1.637$ & $-0.158$ & $-0.202$ & $-0.180$ & $[-0.578,0.218]$ & --- & 3/0/5 \\
Mean $-$ LoRA-SB & $+0.529$ & $-0.113$ & $+0.029$ & $-0.042$ & $[-0.550,0.466]$ & --- & 3/0/5 \\
Second $-$ PiCa & $+0.398$ & $-0.607$ & $-0.565$ & $-0.586$ & $[-1.076,-0.096]$ & $[-0.684,-0.450]$ & 0/1/7 \\
Second $-$ Standard LoRA & $+0.166$ & $-0.113$ & $-0.116$ & $-0.115$ & $[-0.604,0.374]$ & --- & 2/1/5 \\
\bottomrule
\end{tabular}}
\end{table}

\begin{table}[pos=!htbp]
\centering
\caption{All C-RADIOv3-B target means (\%); three seeds per entry.  Second denotes the raw, uncentered second-moment output basis.}
\label{tab:radio_targets}
\scriptsize
\begin{tabular}{lrrrrrrr}
\toprule
Target & Linear & Standard & Random & PiCa & Mean & Second & SB \\
\midrule
PACS/art\_painting & 95.785 & 95.540 & 95.964 & 96.436 & 96.273 & 96.533 & 95.459 \\
PACS/cartoon & 97.284 & 97.454 & 96.658 & 97.497 & 96.388 & 96.914 & 97.142 \\
PACS/photo & 99.222 & 99.281 & 99.401 & 99.681 & 99.741 & 99.122 & 99.581 \\
PACS/sketch & 93.086 & 93.654 & 93.187 & 94.290 & 92.178 & 92.907 & 92.848 \\
OH/Art & 84.878 & 84.961 & 85.373 & 86.513 & 85.071 & 84.975 & 85.222 \\
OH/Clipart & 81.092 & 81.275 & 81.153 & 81.840 & 81.466 & 81.688 & 80.641 \\
OH/Product & 92.235 & 92.566 & 92.491 & 92.108 & 92.168 & 91.928 & 92.573 \\
OH/Real World & 91.607 & 91.814 & 91.799 & 91.952 & 91.301 & 91.561 & 91.454 \\
\bottomrule
\end{tabular}
\end{table}

\begin{table}[pos=!htbp]
\centering
\caption{All C-RADIOv3-B target effects (pp). M: Mean, S: Second, P: PiCa, L: Standard LoRA, R: Random, B: LoRA-SB. Each difference averages three paired seeds.}
\label{tab:radio_target_effects}
\scriptsize
\begin{tabular}{lrrrrrrr}
\toprule
Target & M$-$S & M$-$P & M$-$L & M$-$R & M$-$B & S$-$P & S$-$L \\
\midrule
PACS/art\_painting & $-0.260$ & $-0.163$ & $+0.732$ & $+0.309$ & $+0.814$ & $+0.098$ & $+0.993$ \\
PACS/cartoon & $-0.526$ & $-1.109$ & $-1.067$ & $-0.270$ & $-0.754$ & $-0.583$ & $-0.540$ \\
PACS/photo & $+0.619$ & $+0.060$ & $+0.459$ & $+0.339$ & $+0.160$ & $-0.559$ & $-0.160$ \\
PACS/sketch & $-0.730$ & $-2.112$ & $-1.476$ & $-1.010$ & $-0.670$ & $-1.383$ & $-0.747$ \\
OH/Art & $+0.096$ & $-1.442$ & $+0.110$ & $-0.302$ & $-0.151$ & $-1.538$ & $+0.014$ \\
OH/Clipart & $-0.221$ & $-0.374$ & $+0.191$ & $+0.313$ & $+0.825$ & $-0.153$ & $+0.412$ \\
OH/Product & $+0.240$ & $+0.060$ & $-0.398$ & $-0.323$ & $-0.405$ & $-0.180$ & $-0.638$ \\
OH/Real World & $-0.260$ & $-0.650$ & $-0.513$ & $-0.497$ & $-0.153$ & $-0.390$ & $-0.252$ \\
\bottomrule
\end{tabular}
\end{table}

\paragraph{Effects of adapter rank}
Tables~\ref{tab:rank_dataset} and~\ref{tab:rank_targets} compare Standard LoRA, PiCa, Mean, and Second at ranks $r\in\{4,8,16\}$, with $\alpha=r$. Results are reported for PACS, OfficeHome, the combined eight-target average, and individual target domains. Since Random is not evaluated at ranks 4 and 16, these comparisons characterize rank sensitivity among the included methods rather than the rank dependence of the Mean--Random difference.

\begin{table}[pos=!htbp]
\centering
\caption{Rank sensitivity on PACS and OfficeHome in the supplementary fixed-LR DINOv3 experiments; accuracy (\%) averages three seeds within each target and four targets per dataset (bottom block: equally weighted eight-target macro). The 288-run matrix includes 96 reused rank-eight runs, with scale fixed by $\alpha=r$. Ranks four and sixteen are sensitivity settings, not target-selected alternatives.}
\label{tab:rank_dataset}
\small
\begin{tabular}{llrrr}
\toprule
Dataset & Method & $r=4$ & $r=8$ (default) & $r=16$ \\
\midrule
PACS & Standard LoRA & 93.488 & 93.523 & 93.703 \\
PACS & PiCa & 93.092 & 93.395 & 93.758 \\
PACS & Mean & 93.337 & 93.978 & 94.048 \\
PACS & Second & 93.223 & 93.814 & 93.907 \\
\midrule
OfficeHome & Standard LoRA & 78.144 & 78.254 & 78.392 \\
OfficeHome & PiCa & 77.736 & 77.918 & 77.968 \\
OfficeHome & Mean & 78.243 & 78.350 & 78.339 \\
OfficeHome & Second & 78.318 & 78.295 & 78.170 \\
\midrule
8-target macro & Standard LoRA & 85.816 & 85.889 & 86.047 \\
8-target macro & PiCa & 85.414 & 85.657 & 85.863 \\
8-target macro & Mean & 85.790 & 86.164 & 86.194 \\
8-target macro & Second & 85.771 & 86.054 & 86.038 \\
\bottomrule
\end{tabular}
\end{table}

\begin{table}[pos=!htbp]
\centering
\caption{All rank target means (\%); three seeds per entry.}
\label{tab:rank_targets}
\scriptsize
\begin{tabular}{llrrrrr}
\toprule
Dataset & Target & Rank & Standard & PiCa & Mean & Second \\
\midrule
PACS & art\_painting & 4 & 95.04 & 95.72 & 96.09 & 96.29 \\
PACS & art\_painting & 8 & 95.31 & 95.95 & 96.71 & 96.58 \\
PACS & art\_painting & 16 & 96.00 & 96.18 & 96.81 & 97.09 \\
PACS & cartoon & 4 & 92.99 & 91.95 & 92.32 & 92.02 \\
PACS & cartoon & 8 & 93.10 & 92.46 & 93.19 & 92.75 \\
PACS & cartoon & 16 & 92.86 & 92.97 & 93.23 & 92.75 \\
PACS & photo & 4 & 98.66 & 97.70 & 98.42 & 98.44 \\
PACS & photo & 8 & 98.96 & 98.12 & 98.92 & 98.94 \\
PACS & photo & 16 & 98.84 & 98.40 & 99.24 & 99.00 \\
PACS & sketch & 4 & 87.27 & 86.99 & 86.51 & 86.14 \\
PACS & sketch & 8 & 86.71 & 87.05 & 87.09 & 86.99 \\
PACS & sketch & 16 & 87.11 & 87.48 & 86.91 & 86.79 \\
OfficeHome & Art & 4 & 79.10 & 78.56 & 79.74 & 79.98 \\
OfficeHome & Art & 8 & 79.73 & 78.97 & 80.29 & 80.06 \\
OfficeHome & Art & 16 & 79.81 & 78.95 & 80.30 & 80.07 \\
OfficeHome & Clipart & 4 & 63.94 & 63.14 & 63.70 & 63.72 \\
OfficeHome & Clipart & 8 & 64.00 & 63.28 & 63.36 & 63.41 \\
OfficeHome & Clipart & 16 & 63.96 & 63.41 & 63.12 & 63.26 \\
OfficeHome & Product & 4 & 83.23 & 83.04 & 83.34 & 83.45 \\
OfficeHome & Product & 8 & 83.07 & 83.12 & 83.49 & 83.57 \\
OfficeHome & Product & 16 & 83.45 & 83.22 & 83.58 & 83.19 \\
OfficeHome & Real World & 4 & 86.31 & 86.21 & 86.19 & 86.13 \\
OfficeHome & Real World & 8 & 86.22 & 86.31 & 86.25 & 86.14 \\
OfficeHome & Real World & 16 & 86.34 & 86.29 & 86.36 & 86.15 \\
\bottomrule
\end{tabular}
\end{table}

\paragraph{Effects of freezing the output factor}
With both adapters initialized from the second-moment basis, the trainable-factor variant exceeds the fixed-output variant by $0.320\pp$ on PACS and is essentially unchanged on OfficeHome ($+0.002\pp$; Table~\ref{tab:fixedness}). Freezing the output factor therefore provides no consistent accuracy advantage under this initialization. The corresponding comparison starting from the Mean basis remains untested.

\begin{table}[pos=!htbp]
\centering
\caption{Second-moment initialization with fixed versus trainable factors. Accuracy is the dataset macro (\%); the trainable-minus-fixed effect has a nominal 95\% $t$ reference interval over four target means ($df=3$). Standard LoRA uses conventional initialization.}
\label{tab:fixedness}
\footnotesize
\setlength{\tabcolsep}{4pt}
\begin{tabular}{lrrrrr}
\toprule
Dataset & Standard & Fixed Second & Trainable Second & Effect (pp) & 95\% ref. \\
\midrule
PACS & 93.523 & 93.814 & 94.134 & $+0.320$ & $[0.240, 0.400]$ \\
OfficeHome & 78.254 & 78.295 & 78.297 & $+0.002$ & $[-0.211, 0.216]$ \\
\bottomrule
\end{tabular}
\end{table}

\FloatBarrier
\subsection{Estimator decomposition and domain-aware subspace criteria}
\label{app:robust}

\paragraph{Estimator decomposition and source-validation alignment}
Tables~\ref{tab:estimators} and~\ref{tab:geometry} compare subspaces constructed from the Mean, Centered, and Second gradient statistics defined in Equation~\ref{eq:moments}. The trace of the mean-gradient Gram matrix $C_M$ accounts for $13.3\%$ and $20.8\%$ of the uncentered second-moment trace on PACS and OfficeHome, respectively. Despite capturing more uncentered second-moment energy, Second does not outperform Mean in target accuracy on either dataset.

\begin{figure}[pos=!htbp]
\centering
\includegraphics[width=\linewidth]{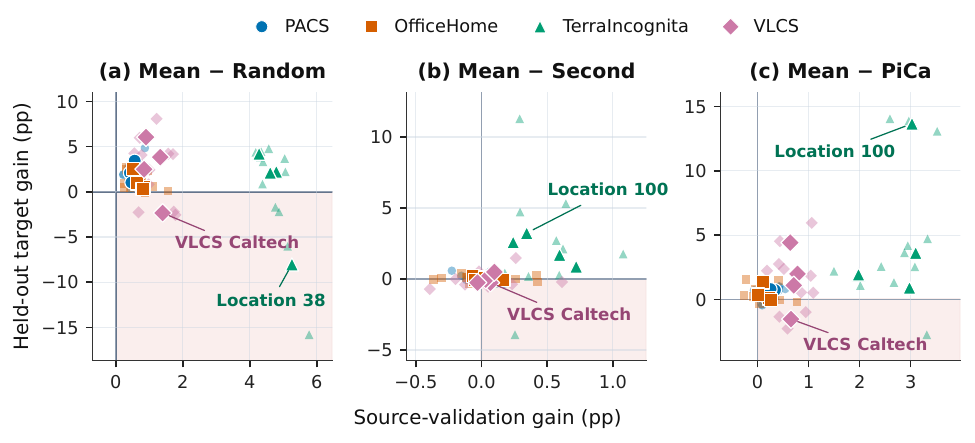}
\caption{Source-validation and held-out target accuracy differences across 16 targets and 48 paired target--seed comparisons in the supplementary fixed-LR ($0.01$) DINOv3 experiments. Large markers represent three-seed target means, and small translucent markers represent individual paired seeds. The shaded lower-right quadrant indicates higher source-validation accuracy but lower target accuracy. Axis ranges differ across contrasts. Source-validation scores come from checkpoint-selection splits rather than independent IID test splits.}
\label{fig:source_target}
\end{figure}

Figure~\ref{fig:source_target} compares source-validation and held-out target accuracy differences across all 16 targets in the supplementary fixed-LR DINOv3 experiments. Positive source-validation differences coexist with negative target differences on TerraIncognita Location~38 and VLCS Caltech. The source-validation scores are obtained from the checkpoint-selection splits, which are distinct from the independent IID test splits used in Appendix~\ref{app:p1a}.

\begin{table}[pos=!htbp]
\centering
\caption{Estimator decomposition. Accuracy (\%) is the mean $\pm$ SD of three seed-level dataset macros. Mean minus Second over eight targets is 0.109 pp (nominal 95\% reference interval $[-0.032, 0.251]$, exact $p=0.1016$).}
\label{tab:estimators}
\small
\begin{tabular}{lrrr}
\toprule
Dataset & Mean & Centered & Second \\
\midrule
PACS & $93.978\pm0.410$ & $93.650\pm0.288$ & $93.814\pm0.468$ \\
OfficeHome & $78.350\pm0.138$ & $78.223\pm0.263$ & $78.295\pm0.227$ \\
\bottomrule
\end{tabular}
\end{table}

\begin{table}[pos=!htbp]
\centering
\caption{Source-only estimator geometry over 48 layer records per dataset.
$M,C,S$ denote mean, centered, and raw second-moment estimators; $d_P$ is
normalized projector distance. Angles average all principal angles; capture is normalized by the optimal rank-eight energy, not total trace.}
\label{tab:geometry}
\small
\resizebox{\textwidth}{!}{%
\begin{tabular}{lrrrrrr}
\toprule
Dataset & Mean trace frac. & $d_P(M,S)$ & Mean angle$(M,S)$ & $M$ captures $S$ & $d_P(C,S)$ & $C$ captures $S$ \\
\midrule
PACS & 0.133 & 0.468 & 27.2$^\circ$ & 0.833 & 0.332 & 0.964 \\
OfficeHome & 0.208 & 0.608 & 35.8$^\circ$ & 0.883 & 0.406 & 0.861 \\
\bottomrule
\end{tabular}}
\end{table}

\paragraph{Domain-averaged gradient statistics}
Let $G_{k,b}$ denote the gradient from source domain $k$ in minibatch $b$, and define the corresponding uncentered output-side second moment as
$C_k=M^{-1}\sum_{b=1}^{M}G_{k,b}G_{k,b}^{\top}$.
We consider two methods of combining these domain-specific statistics.

\emph{Unnorm-DomAvg} uses the leading $r$ eigenvectors of the unnormalized domain average
$C_{\mathrm{avg}}=K^{-1}\sum_{k=1}^{K}C_k$,
which gives greater influence to domains with larger gradient energy.

\emph{TraceNorm-DomAvg} first normalizes each domain statistic,
$\widetilde C_k=C_k/\max\{\operatorname{tr}(C_k),\epsilon\}$,
where $\epsilon=10^{-12}$, and uses the leading $r$ eigenvectors of
$C_{\mathrm{norm}}=K^{-1}\sum_{k=1}^{K}\widetilde C_k$.

Unnorm-DomAvg is not generally equivalent to Second (Equation~\ref{eq:moments}). For a domain-balanced minibatch gradient
$G_b=K^{-1}\sum_{k=1}^{K}G_{k,b}$,
we have
\begin{equation}
    G_bG_b^\top=
    \frac{1}{K^2}\left(
        \sum_{k=1}^{K}G_{k,b}G_{k,b}^{\top}
        +
        \sum_{k\ne j}G_{k,b}G_{j,b}^{\top}
    \right).
\end{equation}
Averaging the individual domain second moments omits the cross-domain terms present in Second. Comparing Unnorm-DomAvg with TraceNorm-DomAvg isolates the change in trace normalization during basis construction, whereas comparing either with Second also changes the underlying gradient statistic.

\paragraph{Maximizing worst-source gradient capture}
The \methodmaxmin{} criterion seeks a subspace with high minimum gradient capture across the source domains. We restrict the optimization to a fixed rank-32 orthonormal candidate basis $Q$ and parameterize the rank-8 output basis as $U=QZ$, where $Z\in\mathbb{R}^{32\times8}$ and $Z^\top Z=I_8$. The trace-normalized capture for domain $k$ is
$c_k(Z)=\operatorname{tr}(Z^\top Q^\top\widetilde C_k QZ)$.

We approximate
$\max_{Z^\top Z=I_8}\min_k c_k(Z)$
using the smooth log-sum-exp surrogate
\begin{equation}
    \phi_\tau(Z)=
    -\tau\log\sum_{k=1}^{K}
    \exp\!\left(-\frac{c_k(Z)}{\tau}\right),
\end{equation}
with scaling by the mean source capture of TraceNorm-DomAvg. Optimization uses Stiefel projected gradients with QR retraction and temperature stages from $0.1$ to $10^{-5}$, with at most 250 iterations per stage, gradient tolerance $10^{-8}$, and objective tolerance $10^{-10}$. Initializations include the TraceNorm-DomAvg basis, a harmonic-mean basis, a Fantope-dual basis, and eight fixed random seeds.

Some OfficeHome optimizations reach the iteration limit, so the resulting bases are approximate solutions to the restricted optimization problem. Table~\ref{tab:domainvariants} compares Second, Unnorm-DomAvg, TraceNorm-DomAvg, and \methodmaxmin{}. Relative to TraceNorm-DomAvg, \methodmaxmin{} improves worst-source gradient capture in 22 of 24 evaluated cases, while changing target accuracy by $-0.194\pp$ on PACS and $+0.052\pp$ on OfficeHome. Greater worst-source gradient capture therefore does not consistently translate into higher target accuracy in these comparisons.

\begin{table}[pos=!htbp]
\centering
\caption{Domain-aware source-criterion sequence and approximate robust-consensus ablation in the supplementary fixed-LR DINOv3 experiments, dataset macro accuracy (\%). Unnorm-DomAvg to TraceNorm-DomAvg is the direct trace-normalization contrast; $\Delta$ acc.\ (pp), $\Delta$ worst capture, positive cells, and correlation compare MaxMin-Robust minus TraceNorm-DomAvg.}
\label{tab:domainvariants}
\small
\setlength{\tabcolsep}{3.2pt}
\resizebox{\textwidth}{!}{%
\begin{tabular}{lrrrrrrrr}
\toprule
Dataset & Second & Unnorm-DomAvg & TraceNorm-DomAvg & MaxMin-Robust & $\Delta$ acc. & $\Delta$ worst capture & Positive cells & Corr.\ with $\Delta$ acc. \\
\midrule
PACS & 93.814 & 93.819 & 93.789 & 93.595 & $-0.194$ & 0.0275 & 12/12 & $-0.007$ \\
OfficeHome & 78.295 & 78.309 & 78.282 & 78.335 & $+0.052$ & 0.0047 & 10/12 & 0.081 \\
\bottomrule
\end{tabular}}
\end{table}

\paragraph{Additional source-only investigations}
Two further criteria are screened using source-gradient statistics. A harmonic-mean criterion changes only 3 of 16 target--layer cases. A shift-stability criterion fails the source task-capture screen in all 48 evaluated layer cases, with a median relative task-gradient capture of $0.157$, compared with $1.000$ for Second and $0.980$ for TraceNorm-DomAvg. These investigations are restricted to source-gradient capture; neither criterion is evaluated on held-out target domains.

\section{Implementation, Resources, Data Splits, and Statistical Conventions}
\label{app:impl_resources}
\suppressfloats[t]

\subsection{Trainable parameters and computational cost}
\label{app:parameters}

\paragraph{Adapter parameters}
The two adapted attention blocks contain four weight matrices: two fused QKV projections of shape $3d\times d$ and two output projections of shape $d\times d$, with $d=384$ on DINOv3 and $d=768$ on \mbox{C-RADIOv3-B}. Fixed-output adapters optimize $4rd$ adapter parameters, compared with $12rd$ for Standard LoRA. The additional $8rd$ frozen basis entries give fixed-output adapters the same total adapter storage as Standard LoRA.

PiCa shares one QKV factor and one output-projection factor across the two blocks, matching the trainable parameter count of fixed-output adapters through an input-side restriction. LoRA-SB instead optimizes four $r\times r$ cores, giving $4r^2$ trainable adapter parameters. A linear classifier with feature dimension $f$ and $c$ classes adds $(f+1)c$ trainable parameters. Tables~\ref{tab:p1parameters}--\ref{tab:cost} provide the resulting parameter counts and resource requirements.

\begin{table}[pos=!htbp]
\centering
\caption{Rank-eight trainable parameters. Fixed applies to Random/Mean/Second. Total includes the linear classifier. Reduction (\%) compares total trainable Fixed with total trainable Standard. Frozen bases and the specified backbone are excluded from both trainable counts.}
\label{tab:p1parameters}
\footnotesize
\setlength{\tabcolsep}{3.5pt}
\begin{tabular}{llrrrrrr}
\toprule
Backbone & Dataset & Head & Fixed & Standard & Total fixed & Total standard & Reduction \\
\midrule
DINOv3 & PACS & 2,695 & 12,288 & 36,864 & 14,983 & 39,559 & 62.1 \\
DINOv3 & OfficeHome & 25,025 & 12,288 & 36,864 & 37,313 & 61,889 & 39.7 \\
DINOv3 & TerraIncognita & 3,850 & 12,288 & 36,864 & 16,138 & 40,714 & 60.4 \\
DINOv3 & VLCS & 1,925 & 12,288 & 36,864 & 14,213 & 38,789 & 63.4 \\
C-RADIOv3-B & PACS & 16,135 & 24,576 & 73,728 & 40,711 & 89,863 & 54.7 \\
C-RADIOv3-B & OfficeHome & 149,825 & 24,576 & 73,728 & 174,401 & 223,553 & 22.0 \\
\bottomrule
\end{tabular}
\end{table}

\begin{table}[pos=!htbp]
\centering
\caption{Rank-eight adapter resource accounting on DINOv3 ViT-S/16 ($d=384$). Frozen storage counts floating-point scalars except for SBoRA-FB row indices. Probe epochs and gradient passes are one-time upfront costs amortized across runs sharing a source split; seed-0 wall-clock time and peak allocated GPU memory measurements appear in Section~\ref{sec:directional} and Table~\ref{tab:diag_app_step1b} (Appendix~\ref{app:diag_scale}).}
\label{tab:cost}
\small
\begin{tabular}{lrrrr}
\toprule
Method & Trainable adapter & Frozen basis & Probe epochs & Gradient passes \\
\midrule
Standard LoRA & 36,864 & 0 & 0 & 0 \\
Random & 12,288 & 24,576 & 0 & 0 \\
Weight-SVD & 12,288 & 24,576 & 0 & 0 \\
SBoRA-FB & 12,288 & 32 indices & 0 & 0 \\
PiCa & 12,288 & 12,288 & 0 & 0 \\
Mean & 12,288 & 24,576 & 3 & 50 \\
Second & 12,288 & 24,576 & 3 & 50 \\
LoRA-SB & 256 & 36,864 & 3 & 50 \\
\bottomrule
\end{tabular}
\end{table}

\paragraph{Basis construction and experimental coverage}
Constructing source-gradient bases requires three epochs of linear probing, gradient collection over 50 domain-balanced minibatches (2,400 image presentations), and eigendecomposition or SVD of the corresponding gradient statistics. The collected statistics can be reused to construct Mean and Second on the same source split, and each basis can be reused across learning-rate sweeps. The two-backbone learning-rate experiments use 48 target--seed source splits when counted separately for each backbone.

The three-rate comparison comprises 720 training runs, with 240 runs selected across the 80 groups. The extended learning-rate search comprises 561 runs (288 reused, 192 additional five-rate runs, and 81 conditional endpoint runs), of which 560 are valid and one encounters numerical failure. The paired IID/OOD evaluation comprises 96 runs.

Wall-clock time and peak allocated GPU memory are measured separately on the seed-0 configurations described in Section~\ref{sec:directional} and Appendix~\ref{app:diag_scale} (Table~\ref{tab:diag_app_step1b}).

\subsection{Protocol and implementation details}
\label{app:protocol}

\paragraph{Image preprocessing and adapted layers}
For DINOv3 training, we use random resized crops to $224\times224$ (scale $[0.7,1.0]$), random horizontal flipping ($p=0.5$), color jitter ($0.3$ for brightness, contrast, saturation, and hue), random grayscale ($p=0.1$), and ImageNet normalization. Source-validation and target images are resized to 256 pixels and center-cropped to $224\times224$.

For \mbox{C-RADIOv3-B}, training uses the same random resized crop, flip, color jitter, and grayscale augmentations at $256\times256$. Source-validation and target images are resized directly to $256\times256$ without center-cropping. In both training and evaluation, images are scaled to $[0,1]$ in \texttt{float32} without external ImageNet normalization, allowing the model's internal pixel conditioner to apply its native normalization.

On both backbones, adapters are applied to the fused QKV and output projections (\texttt{attn.qkv} and \texttt{attn.proj}) in zero-indexed blocks 10 and 11. The frozen backbone remains in evaluation mode.

\paragraph{Basis extraction and initialization}
For gradient-informed methods, we train a linear-probe classifier on the frozen backbone for three epochs using SGD with learning rate $0.01$, momentum $0.9$, zero weight decay, and batch size 48. The learning rate follows an epoch-level cosine schedule with $T_{\max}=3$ and $\eta_{\min}=0$, without warmup. The probe checkpoint is selected using source-validation domain-macro accuracy.

We then freeze the probe classifier and collect gradients with respect to the dense pretrained weights over 50 domain-balanced minibatches (48 images per batch, 2,400 image presentations), without optimizer steps. The sufficient statistics in Equation~\ref{eq:moments} are accumulated on CPU in \texttt{float64}.

Mean bases are extracted by thin SVD of $\bar G$, and Second bases by symmetric eigendecomposition (\texttt{eigh}) of $\tfrac{1}{2}(C_S+C_S^\top)$, both in \texttt{float64}. Near-degenerate rank-8 spectral cutoffs are rejected at relative tolerance $10^{-10}$, and the resulting bases are stored in \texttt{float32}.

Adapter construction checks $U^\top U\approx I_r$ elementwise in \texttt{float32}, with \texttt{atol} $=$ \texttt{rtol} $=10^{-4}$. For the post-training geometric analyses, stored bases are checked in \texttt{float64} for $\|U^\top U-I_r\|_F<10^{-5}$ before reduced-QR orthonormalization. The observed \texttt{float64} basis-construction errors are at most $9.89\times10^{-15}$.

Unless otherwise specified, the probe classifier is discarded and replaced by a newly initialized linear classifier, with initialization matched across methods. The LP-FT comparison in Appendix~\ref{app:diag_opt_head} retains the source-trained probe classifier instead. All default-rank adapters except LoRA-SB start from a zero effective weight update ($\Delta W_{\mathrm{init}}=0$). LoRA-SB retains its nonzero rank-8 SVD approximation of $-0.01\bar G$ (Appendix~\ref{app:historical}).

\paragraph{Optimization, precision, and randomness control}
All training and gradient-collection passes use full \texttt{float32} precision without automatic mixed precision. TF32 matrix multiplication and cuDNN autotuning are disabled. During adapter training, \texttt{CosineAnnealingLR} is stepped once per epoch, with $T_{\max}=50$, $\eta_{\min}=0$, and no warmup.

The AdamW experiments in Section~\ref{sec:directional} and Appendix~\ref{app:diag_opt_head} use $\beta_1=0.9$, $\beta_2=0.999$, $\epsilon=10^{-8}$, zero weight decay, classifier learning rate $10^{-3}$, and the same epoch-level cosine schedule.

Each run seed $s\in\{0,1,2\}$ controls the Python, NumPy, and PyTorch CPU/CUDA random-number generators used for stratified source splits and Gaussian QR draws for Random bases. Separate offset streams are used for probe training ($10000+s$), gradient collection ($20000+s$), model and adapter initialization ($30000+s$), matched classifier initialization ($40000+s$, using a forked RNG), and epoch-indexed dataloader and augmentation streams ($50000+s$).

\paragraph{Domain-balanced batch sampling}
Each training and gradient-collection minibatch contains $k=16$ images from each of the three source domains, giving a total batch size of 48. For source-domain sample counts $n_d$, an uncapped epoch contains
$B_{\mathrm{epoch}}=\lceil\max_d n_d/k\rceil$
batches.

Samples from each domain are traversed in a randomly permuted order without replacement, with reshuffling and cycling upon exhaustion. The final batch of the largest source domain is filled to preserve the batch size. Every source training example therefore appears at least once in an uncapped epoch, while examples from smaller source domains may appear in multiple cycles. Within-batch duplication is avoided whenever $n_d\geq k$ and is required only when $n_d<k$.

\subsection{Data splits and pretrained checkpoints}
\label{app:provenance_limits}

\paragraph{Paired IID and OOD evaluation}
For each source domain and class, samples are partitioned into approximately 70\% training, 15\% validation, and 15\% IID testing. The 48 fixed split definitions use the following rules for small subsets and duplicate samples:
\begin{itemize}
    \item In two TerraIncognita domain--class subsets containing only three samples, one sample is assigned to each of the training, validation, and IID test splits.
    \item Four groups of TerraIncognita samples with duplicate content and conflicting labels are assigned exclusively to the training split whenever their domains serve as sources.
    \item Nine groups of VLCS samples with duplicate content are grouped before splitting.
\end{itemize}

The source training, validation, and IID test splits are disjoint by sample identity and by content hash where available. For the Arrow-backed PACS and OfficeHome datasets, disjointness is enforced using row identifiers without perceptual near-duplicate filtering.

\paragraph{Learning-rate experiments and checkpoints}
The main learning-rate experiments use shared 80/20 source training and validation splits. The 24 split definitions are reused across backbones, methods, and learning rates. Held-out target domains are excluded from basis extraction, training, and learning-rate and checkpoint selection.

{\sloppy Pretrained checkpoints are DINOv3 ViT-S/16 (\nolinkurl{dinov3_vits16_pretrain_lvd1689m.pth}) and \mbox{C-RADIOv3-B} (Hugging Face revision \nolinkurl{44653a0482cf460bb4f12595fc3cc3dfecc403d1}).\par}

Post-training geometric analyses use saved checkpoints and are performed on CPU in \texttt{float64}. The NLL-based selection analysis uses the recorded training logs. The reported numerical results in the tables and figures are derived from the saved checkpoints and experimental logs.

\subsection{Statistical reporting conventions}
\label{app:statistics}

\paragraph{Paired differences and descriptive intervals}
For the supplementary comparisons in Appendix~\ref{app:historical} (Tables~\ref{tab:paired}, \ref{tab:replication_effects}, and~\ref{tab:radio_effects}), let $a_{tms}$ denote the target accuracy for target $t$, method $m$, and seed $s$. For methods $m$ and $m'$, the seed-averaged paired difference is
$d_t=\frac{1}{3}\sum_{s=0}^{2}(a_{tms}-a_{tm's})$,
and the equal-target average over $n$ targets is
$\bar d=n^{-1}\sum_{t=1}^{n}d_t$.
The descriptive Student-$t$ reference interval is
$\bar d\pm t_{0.975,n-1}s_d/\sqrt{n}$,
where $s_d$ is the sample standard deviation of the target-level differences $\{d_t\}$.

Because leave-one-domain-out folds share source training data, these intervals summarize variability across the evaluated targets rather than population-level uncertainty (Section~\ref{sec:framework_stats}).

\paragraph{Sign-flipping, hierarchical bootstrap, and win/tie/loss counts}
The two-sided sign-flipping calculation enumerates all $2^n$ sign assignments $\sigma_t\in\{-1,+1\}$ for $t=1,\ldots,n$, using a numerical tolerance of $10^{-12}\pp$. This procedure is exact with respect to the enumerated assignments, but formal test validity requires sign-invariance of the joint null distribution, which is not guaranteed for overlapping source folds.

The PACS/OfficeHome hierarchical bootstrap uses $100{,}000$ target-then-seed resamples. Win/tie/loss counts use a descriptive $\pm0.1\pp$ tie band for the PACS/OfficeHome and \mbox{C-RADIOv3-B} comparisons, and exact signs for the TerraIncognita/VLCS comparisons. The reported intervals, unadjusted $p$-values, and win/tie/loss counts are exploratory summaries of the evaluated benchmarks rather than confirmatory tests or formal equivalence assessments.

\end{document}